%% file: main_camera_ready_final.tex
\PassOptionsToPackage{table}{xcolor} %
\documentclass{article} %
\usepackage{iclr2027_conference,times}

\input{math_commands.tex}

\usepackage{hyperref}
\usepackage{url}
\usepackage{booktabs}
\usepackage{graphicx}
\usepackage[table]{xcolor}
\usepackage{multirow}
\usepackage{tabularx}
\definecolor{tableband}{gray}{0.90}
\definecolor{tablereference}{gray}{0.96}
\definecolor{tableours}{RGB}{235,243,249}
\definecolor{ansightaccent}{RGB}{142,68,173}

\definecolor{effgood}{RGB}{21,101,192}
\definecolor{effbad}{RGB}{183,28,28}

\DeclareRobustCommand{\capkey}[3]{{\setlength{\fboxsep}{1pt}\colorbox{#1}{\textbf{\textcolor{#2}{#3}}}}}

\usepackage{placeins}

\usepackage{float}
\usepackage{makecell}
\usepackage{adjustbox}
\usepackage{threeparttable}
\usepackage{arydshln}  %
\definecolor{oursbg}{RGB}{225,239,255}
\definecolor{winbg}{RGB}{220,245,224}
\definecolor{sectionbg}{RGB}{235,235,235}
\definecolor{pctgray}{RGB}{95,95,95}
\definecolor{wingreen}{RGB}{20,105,45}
\newcommand{\score}[2]{#1}
\newcommand{\bestscore}[2]{\cellcolor{winbg}\textbf{\textcolor{wingreen}{#1}}}
\definecolor{secbg}{RGB}{255,243,207}
\definecolor{secfg}{RGB}{150,90,0}
\newcommand{\secondscore}[2]{\cellcolor{secbg}\textbf{\textcolor{secfg}{#1}}}
\newcommand{\mname}[2]{#1~{\tiny\ttfamily\color{pctgray}(#2)}}

\usepackage[table]{xcolor}

\definecolor{tblBlue}{HTML}{CEE3F5}
\definecolor{tblLightBlue}{HTML}{E5F0FA}
\definecolor{tblNeutral}{HTML}{F0F1F3}
\definecolor{tblLightRed}{HTML}{FBE9E7}
\definecolor{tblRed}{HTML}{F5D2CF}
\definecolor{tblReference}{HTML}{F5F5F5}

\newcommand{\tblBest}[1]{\cellcolor{tblBlue}\textbf{#1}}
\newcommand{\tblGood}[1]{\cellcolor{tblLightBlue}#1}
\newcommand{\tblMid}[1]{\cellcolor{tblNeutral}#1}
\newcommand{\tblPoor}[1]{\cellcolor{tblLightRed}#1}
\newcommand{\tblWorst}[1]{\cellcolor{tblRed}#1}

\definecolor{qBest}{HTML}{A9DBB2}
\definecolor{qGood}{HTML}{C8E8CE}
\definecolor{qMid}{HTML}{DDF1E0}
\definecolor{qPoor}{HTML}{EDF7EF}
\newcommand{\qBest}[1]{\cellcolor{qBest}\textbf{#1}}
\newcommand{\qGood}[1]{\cellcolor{qGood}#1}
\newcommand{\qMid}[1]{\cellcolor{qMid}#1}
\newcommand{\qPoor}[1]{\cellcolor{qPoor}#1}
\title{Ansight: Answer-Sensitive, Spatially Diverse Visual Token Pruning}

\newcommand{\affil}[1]{{\small #1}}
\author{Peyman Gholami \\
\affil{University of British Columbia} \\
\affil{Vector Institute for AI} \\
\affil{\texttt{peymang@cs.ubc.ca}}
\And
Robert Xiao \\
\affil{University of British Columbia} \\
\affil{\texttt{brx@cs.ubc.ca}}
\And
Leonid Sigal \\
\affil{University of British Columbia} \\
\affil{Vector Institute for AI} \\
\affil{CIFAR AI Chair} \\
\affil{\texttt{lsigal@cs.ubc.ca}}
}

\iclrfinalcopy %
\begin{document}

\maketitle

\vspace{-0.3in}
\begin{center}
\url{https://peymoon.github.io/ansight/}
\end{center}
\vspace{0.1in}

\begin{abstract}

Modern vision-language models process hundreds to thousands of visual tokens for
every query, making inference expensive in both computation and memory. Token
pruning methods aim to reduce this cost, but the proxies they commonly use for
token importance are not {\em explicitly} designed to capture the visual representations that
actually matter for the model's answer. We show that the sensitivity of a VLM's
answer to each visual representation can provide effective supervision for token
selection. We identify Gradient $\times$ Activation as an effective answer-label-free signal
derived from the frozen model's own generated answer, and distill it into
\emph{Ansight}, a lightweight question-conditioned selector that operates before
the language model. However, relevance alone can spend a small token budget on a single
spatial region or on redundant evidence. We therefore combine \emph{Ansight} with regional spatial coverage and global feature diversity, retaining
visual evidence that is compact but complementary. Extensive experiments across
several backbones, benchmarks, and retention budgets show that \emph{Ansight}
achieves the highest average relative performance in 13 of 15 backbone--budget
settings, reducing the performance loss of the strongest prior method by 26\%. On LLaVA-NeXT-7B, it retains
94.9\% of full-model performance with only 5\% of visual tokens, while cutting
computation by 8.6$\times$, reducing KV-cache memory by 94\%, and accelerating
end-to-end inference by 2.7$\times$. We further show that \emph{Ansight} transfers
to long-video question answering without video-specific retraining and extends
to multi-turn dialog over a fixed image.

\end{abstract}

\vspace{-10 pt}
\section{Introduction}

Vision-language models (VLMs) encode images/videos into hundreds or thousands of visual tokens before passing them to a language model. The cost of processing these tokens makes efficient inference challenging, particularly when computational resources are limited or visual context is long. At the same time, many questions require only a small fraction of the full visual context, suggesting that processing the entire sequence is often unnecessary~\citep{fastv}. Visual-token pruning aims to reduce this cost by retaining a smaller subset of tokens. The central challenge is to determine which tokens can be removed without changing the frozen model's answer.

\begin{figure}[t]
\centering
\vspace{-5 pt}
\includegraphics[width=\linewidth]{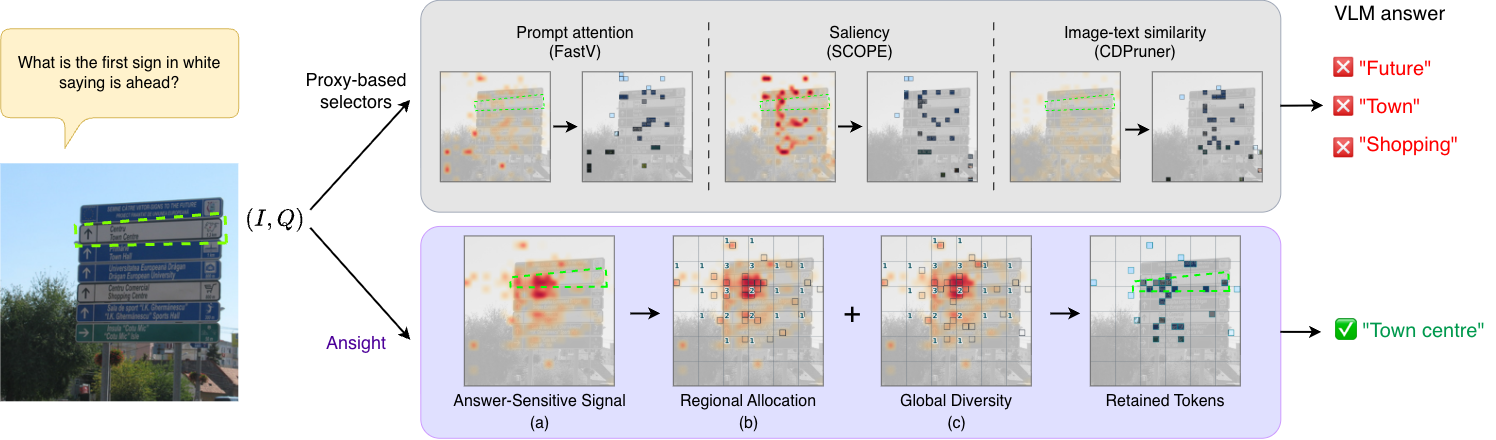}

\caption{
\textbf{Answer-sensitive visual-token selection.}
Proxy-based selectors retain evidence that can miss the queried content.
Ansight combines (a) answer-sensitive relevance with (b) regional allocation, with numbers indicating the tokens
assigned to each spatial region, and (c) global feature diversity to retain compact, complementary evidence needed for the answer.
}
\label{fig:teaser}
\end{figure}

Existing visual-token pruning methods use proxy signals such as attention~\citep{fastv}, text-guided relevance~\citep{sparsevlm}, saliency~\citep{scope}, or feature redundancy~\citep{prunesid} to guide token retention. These signals can indicate visual importance, but they are not directly tied to the effect of pruning on the model's answer. Recent work has shown that explanation-derived relevance scores can also be distilled into lightweight input-stage token selectors~\citep{explainability_token_compression}. We therefore study which supervision signal best identifies the visual tokens needed to preserve the frozen model's answer.

We investigate answer attributions as a supervision signal for visual-token pruning. We assign each visual token a score based on the sensitivity of the frozen model's answer log-probability to its representation, measured by Gradient $\times$ Activation; 
this allows one teacher-forced
backward pass to score every token at once. We distill
this scoring into \emph{Ansight}
(\textcolor{ansightaccent}{\textbf{Ans}}wer + hind\textcolor{ansightaccent}{\textbf{sight}}),
a small question-conditioned network that predicts relevance before the language
model. Further, we show that the model's own full-image
answers produce targets that closely match those from ground truth (GT) answers, removing
the need for answer labels in target generation. At inference, Ansight requires neither
gradients nor additional VLM evaluations.

Predicted relevance (Fig.~\ref{fig:teaser}(a)) ranks the tokens but, by itself, is not a sufficient signal, especially for low-budget regimes.   
Retaining the highest-scoring tokens can concentrate a small budget on a single spatial region or redundant evidence. 
We
therefore introduce two selection rules. %
\emph{Regional Allocation} (RA) partitions the token grid into fixed cells and gives
each cell a share of the budget proportional to the predicted relevance mass it
holds (Fig.~\ref{fig:teaser}(b)), spreading the budget spatially without adding learned parameters.
\emph{Region-Constrained Global Diversity} (RCGD) keeps those per-cell counts and
replaces independent ranking within each cell by one global greedy selection (Fig.~\ref{fig:teaser}(c)),
admitting a token only when it is both relevant and far from the tokens already
selected. The first rule decides where the budget is spent and the second what
within it is redundant. An extensive set of ablations illustrates that relevance, region,
and diversity are distinct and useful signals.

Across five backbones, six benchmarks, and three retention budgets, Ansight ranks first or second in 79 of 90 matched settings and achieves the highest per-backbone, per-budget average in 13 of 15 comparisons, improving over the strongest comparator by up to 5.4 pp.
Ansight also transfers beyond single-image question answering. In multi-turn dialog, 25\% of the retained token budget can be reused across questions while matching fully question-conditioned selection.
Without retraining, Ansight also compresses long-video context by more than $20\times$ while preserving 81.8\% of full-context answers.
These reductions translate into substantial efficiency gains. At 5\% retention, physical token compaction reduces counted per-query computation by $7.3$--$8.6\times$ on the LLaVA backbones and $1.9$--$2.8\times$ on the Qwen backbones, and KV-cache memory by 86--94\%.
End-to-end speedups reach $2.81\times$ on high-resolution inputs, and per-question speedups reach $4.34\times$ at 128 frames with cached video features. We make three main contributions:

\begin{itemize}
    \item \textbf{Answer-attribution supervision with answer-label-free targets.}
    We formulate visual-token selection based on the principle of preserving the frozen VLM's
    full-image answer and use Gradient $\times$ Activation of the answer
    log-probability as token-level supervision. Constructing targets from
    the model's own predictions removes the need for human answer labels, while
    distillation yields a lightweight question-conditioned feed-forward scorer used in inference. 

    \item \textbf{Region-aware, diversity-constrained selection.}
    We introduce Regional Allocation to distribute a fixed token budget across
    spatial regions according to predicted answer-relevance mass, and
    region-constrained global diversity to select complementary evidence while
    preserving those regional budgets exactly. This separates where the token
    budget is allocated from which tokens are redundant within that allocation.

    \item \textbf{Transfer and reuse across visual contexts.}
We show that our selector can be transferred to broader applications such as
long-video question answering without video-specific retraining, and, within a multi-turn dialog, can speed up each turn while preserving and reusing shared visual context
across questions.

\end{itemize}

\section{Related Work}

\paragraph{Visual-token reduction.}
Visual-token reduction methods differ in both their selection signal and pruning
stage. FastV~\citep{fastv} uses early language-model attention, while
SparseVLM~\citep{sparsevlm} combines text-guided sparsification with token
recycling. Other methods reduce redundancy through token pruning, merging, or
clustering~\citep{llava_prumerge,visionzip,pact,vispruner}. TopV~\citep{topv}
avoids materialized language-model attention maps, QuietPrune~\citep{quietprune}
introduces query guidance within the vision encoder, and
ZOO-Prune~\citep{zooprune} combines projection-stage zeroth-order sensitivity
with feature diversity. Adaptive-budget methods additionally determine how many
tokens to retain~\citep{atp_llava,glimpseprune,occamtoken,stepwise_token_selection};
we instead use fixed budgets to isolate the quality of the selected subset.

\vspace{-0.1in}
\paragraph{Learned token selection.}
Learned selectors either distill token-relevance signals or optimize selection
through a downstream objective. \citet{explainability_token_compression} distill
response-conditioned relevance derived from gradient-weighted attention
propagation into a predictor that reads the language model's first-layer attention, while MAP~\citep{map_token_pruning} distills question-responsive
middle-layer attention into a pre-language-model predictor.
VisionSelector~\citep{visionselector} and AutoSelect~\citep{autoselect} instead
learn selection through differentiable mechanisms tied to the frozen VLM.
Ansight differs by distilling Gradient $\times$ Activation of the full-answer
log-probability and predicting relevance entirely from pre-language-model
features, without language-model attention maps or gradients at inference.
Using the model's own prediction to construct these targets is related to
distillation and pseudo-labeling~\citep{knowledge_distillation,noisy_student}.

\vspace{-0.1in}
\paragraph{Diversity and spatial coverage.}
Independent token ranking can retain redundant evidence under small budgets.
DivPrune~\citep{divprune} and CDPruner~\citep{cdpruner} explicitly promote
diversity, while SCOPE~\citep{scope}, CoIn~\citep{coin},
SCoRe~\citep{score}, TOPS~\citep{tops}, and MMTok~\citep{mmtok} combine
relevance or informativeness with coverage. HoloV~\citep{holov} distributes
the pruning budget across spatial crops to preserve holistic visual context,
while PruneSID~\citep{prunesid} organizes visual tokens into semantic groups before suppressing redundancy, and RoRA~\citep{rora} divides a fixed budget among a semantic core, its context, and fine detail.
PosPrune~\citep{posprune} prunes by region in the vision encoder, and then selects relevant and diverse tokens inside the language model.
Our approach
instead combines answer-sensitive relevance with explicit spatial allocation
and enforces the resulting regional budgets during global diversity selection.

\vspace{-0.1in}
\paragraph{Repeated queries and long visual contexts.}
Visual-token reduction is particularly valuable when visual context is reused
across queries or grows over long videos. MetaCompress~\citep{metacompress}
learns prompt-agnostic compression for future questions in multi-turn VQA,
while SparseVILA~\citep{sparsevila} uses query-aware visual sparsity to support
multi-turn and long-context inference. For long video, FLoC~\citep{floc}
selects representative and diverse tokens through query-agnostic
facility-location optimization, whereas KVTP~\citep{kvtp} adapts pruning
according to query-relevant frames. VLCache~\citep{vlcache} and Kamera~\citep{kamera}
instead reuse visual computation or multimodal KV state across queries. We
study whether an answer-sensitive selector trained on images can transfer
directly to long video and whether part of the selected visual evidence can be
reused across questions about the same image.

\section{Method}
\label{sec:method}

\begin{figure}[t]
\centering
\includegraphics[width=\linewidth]{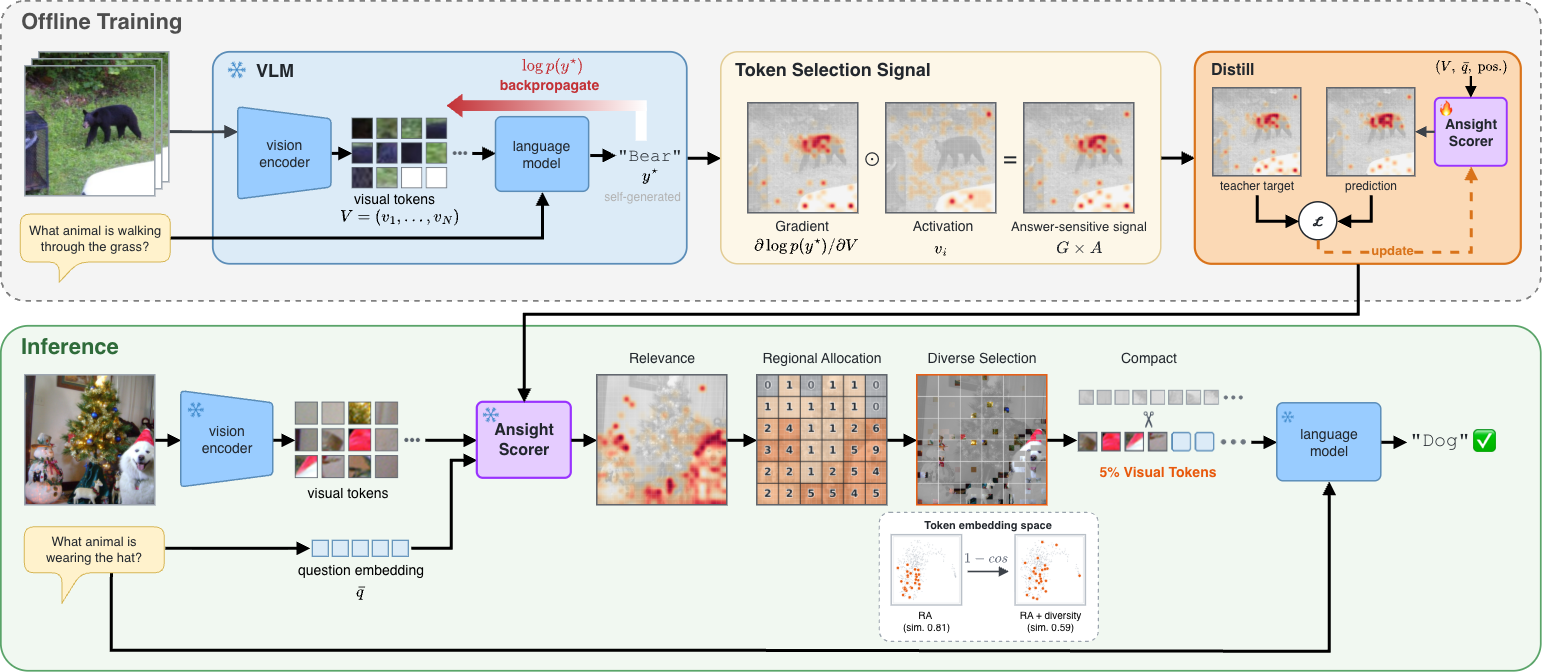}

\caption{
\textbf{Ansight training and inference.}
Offline (top), the frozen VLM generates an answer, and a
teacher-forced backward pass produces Gradient $\times$
Activation targets for distilling the lightweight scorer.
At inference (bottom), Ansight predicts token relevance
before the language model, RA allocates the token budget
across spatial regions, and RCGD selects complementary
tokens subject to those regional budgets. The retained
tokens are then compacted before answer generation.
}

\label{fig:method-overview}
\end{figure}

We train a lightweight question-conditioned selector to preserve a frozen
VLM's full-image answer. Offline, we construct answer-attribution
targets from self-generated answers. At inference, Ansight predicts token
relevance before the language model, regional allocation assigns regional
budgets, and region-constrained global diversity selects complementary tokens
subject to those budgets before token compaction.
Figure~\ref{fig:method-overview} summarizes the offline and inference paths.

\subsection{Problem Formulation}
\label{sec:problem}

Given an image $I$ and question $q$, a VLM with parameters $\theta$
produces visual representations $V=(v_1,\ldots,v_N)$, with
$v_i\in\mathbb{R}^d$ in the language model's embedding space. Its full-image
answer is $y^\star=\operatorname{Decode}_{\theta}(V,q)$. For a budget $k<N$,
we seek a subset $S\subseteq\{1,\ldots,N\}$ with $|S|=k$ such that
    $\operatorname{Match}\!\left(\operatorname{Decode}_{\theta}(V_S,q),y^\star\right)= 1.$
Here, $V_S$ contains only the retained subset of visual tokens, and $\operatorname{Match}$
is the evaluation-specific answer-matching rule
(Section~\ref{sec:exp-setup}). Preservation measures agreement with the
frozen model, not correctness against a human answer. Direct subset
optimization requires repeated VLM evaluations, so we instead distill
per-token answer-attribution targets into a one-pass selector.

\subsection{Answer-Sensitive Supervision and Distillation}
\label{sec:teacher}
\label{sec:self}
\label{sec:student}

Ansight is trained offline to imitate an attribution signal that measures how
strongly the frozen model's own answer depends on each visual token. For an
answer $y=(y_1,\ldots,y_T)$, let
$\mathcal{J}(y;V,q)=\sum_{t=1}^{T}\log p_{\theta}(y_t\mid V,q,y_{<t})$ be its
teacher-forced log-probability, summed over completion tokens only. We score
each token by Gradient $\times$ Activation ($G\times A$):
\begin{equation}
    a_i
    = \left\|v_i\odot
      \frac{\partial\mathcal{J}(y;V,q)}{\partial v_i}\right\|_1 ,
    \label{eq:gxa}
\end{equation}
where $\odot$ is elementwise multiplication. 
Gradient $\times$ Activation weights the answer's sensitivity to each feature dimension by that dimension's value, while the $\ell_1$ norm aggregates
these contributions irrespective of sign.
The score $a_i$ thus measures how much a small relative change of token $i$ can change the answer.
For a change $\delta v_i=v_i\odot\eta$ with $\|\eta\|_\infty\le\varepsilon$, a first-order expansion gives $\Delta\mathcal{J}\approx(v_i\odot\partial\mathcal{J}/\partial v_i)^{\top}\eta$, and the largest magnitude this can reach is $\varepsilon a_i$.
The same expansion underlies the Taylor criterion for pruning convolutional networks~\citep{molchanov2017pruning}.

\vspace{-0.1in}
\paragraph{Self-generated answers as targets.}
We decode the full-image answer $y^\star$ and teacher-force it to evaluate
Eq.~\ref{eq:gxa} with $y=y^\star$, keeping all parameters frozen
(backbone-specific differentiation paths are in
Appendix~\ref{app:attribution}). This aligns supervision with exactly the
answer that pruning must preserve and requires no human answer labels.
One backward pass gives relevance targets for all $N$ tokens.

\vspace{-0.1in}
\paragraph{Scorer and distillation objective.}
We train a lightweight MLP, shared across visual tokens, to
predict their answer relevance before the first language-model
layer. For token $i$, the scorer produces
$s_i=g_\phi(x_i)$ from the input
\[
    x_i =
    [v_i,\;\bar q,\;
    \operatorname{LN}(v_i)\odot\operatorname{LN}(\bar q),\;
    \psi(p_i)],
\]
where $\bar q$ is the mean input embedding of the question's
non-special tokens, supplying task context;
$\operatorname{LN}$ is feature-wise layer normalization,
enabling the interaction term to relate the question
to each visual token; and $\psi(p_i)$ is a fixed Fourier
encoding that supplies spatial layout. Together with the
visual token's image content, these features are available
before the first language-model layer, without requiring
hidden states or attention maps.
Because raw attribution magnitudes vary across examples,
we supervise relative importance within each example.
With $u_i=\log(1+a_i)$ and
$\pi_i=u_i/(\sum_j u_j+\epsilon)$, the objective is
\begin{equation}
    \mathcal L
    =\underbrace{-\sum_i\pi_i\log
    \frac{\exp(s_i)}{\sum_j\exp(s_j)}}_{\mathcal L_{\mathrm{rank}}}
    +\lambda\operatorname{SmoothL1}
    \!\left(z(s),z(u)\right),
    \label{eq:distill-loss}
\end{equation}
where $z(\cdot)$ standardizes scores over the example's
valid visual tokens, $\lambda=0.25$, and
$\epsilon=10^{-6}$. The cross-entropy term prioritizes
high-attribution tokens for global top-$k$ selection,
while the Smooth-L1 term preserves relative score
magnitudes used by regional allocation
(Section~\ref{sec:regional-allocation}). Architecture,
normalization, and loss safeguards are detailed in
Appendix~\ref{app:selector-details}, with ablations in
Appendix~\ref{app:supervision-results}. At inference, Ansight scores all visual tokens in one pass
and retains the $k$ tokens with the highest predicted relevance.

\subsection{Region-Aware Diverse Selection}
\label{sec:regional-allocation}
\label{sec:compaction}

\paragraph{Regional Allocation (RA).}
Global top-$k$ can concentrate a small budget on redundant evidence in one
region while omitting complementary evidence elsewhere. Regional Allocation
uses aggregate relevance within spatial regions to distribute the token budget
before selecting tokens. We partition the visual-token grid into fixed,
non-overlapping $4\times4$ spatial cells and define
\[
    m_i=\frac{\exp(s_i/\tau)}{\sum_j\exp(s_j/\tau)},\qquad
    M_c=\sum_{i\in c}m_i,\qquad
    \tilde{k}_c=kM_c,
\]
with $\tau=1$. We initialize each cell's allocation as
$k_c=\min(|c|,\lfloor\tilde{k}_c\rfloor)$, where $|c|$ is its token count,
then distribute the remaining slots in rounds to cells with available capacity
and the largest allocation deficits $\tilde{k}_c-k_c$, until
$\sum_c k_c=k$. Within each cell, the RA variant retains the
$k_c$ highest-scoring tokens. Exact redistribution is given
in Appendix~\ref{app:compaction-details}.

Unlike uniform allocation, RA adapts the spatial budget to
the image and question, and low-relevance cells may receive no tokens. It
requires only predicted relevance scores and token coordinates, with no
additional learned parameters, VLM evaluations, or pairwise feature
comparisons.

\paragraph{Region-Constrained Global Diversity (RCGD).}
RA determines how many tokens each cell contributes, but
independent within-cell ranking can still retain mutually redundant tokens.
We therefore keep the regional budgets fixed while selecting tokens jointly
across all cells. Let $w_i$ denote the min--max-normalized Ansight relevance
and $z_i$ the corresponding visual representation in the language model's
embedding space. We define the distance from token $i$ to the current selected
set $S$ as
\[
d(i,S)=
\begin{cases}
1, & S=\emptyset,\\
\displaystyle \min_{j\in S}\left(1-\cos(z_i,z_j)\right),
& \text{otherwise}.
\end{cases}
\]
Starting from $S=\emptyset$, we repeatedly select
\begin{equation}
    i^\star=
    \operatorname*{arg\,max}_{i\notin S,\;|S\cap c(i)|<k_{c(i)}}
    w_i\,d(i,S).
    \label{eq:region-constrained-global-diversity}
\end{equation}
The first step selects the most relevant token, while subsequent steps balance
Ansight relevance with distance from the selected set. Once a cell reaches its
allocated budget, its remaining tokens become ineligible. Selection is
therefore global and set-aware while satisfying every regional count exactly.
RCGD is thus a region-constrained relevance--diversity selection.
This capacity constraint distinguishes it from unconstrained
relevance--diversity selection, including ZOO-Prune~\citep{zooprune}.
While spatial allocation and diversity are shared with prior work~\citep{holov,divprune,posprune}, in RCGD the relevance predicted for the current question sets both the budget of each region and the weight of each token.
For all selection rules, we physically compact the retained
visual tokens before the language model. Backbone-specific
details are given in Appendix~\ref{app:compaction-details}.

\section{Experiments}
\label{sec:experiments}

We compare Ansight with existing pruning methods at matched budgets
(Section~\ref{sec:exp-main}), test it on multi-turn dialog, long video,
and high-resolution documents (Section~\ref{sec:exp-applications}), measure its
speed and memory savings (Section~\ref{sec:exp-systems}), and ablate the
supervision target and selection methods (Section~\ref{sec:exp-ablations}).

\subsection{Experimental Setup}
\label{sec:exp-setup}

\paragraph{Models and training.}
We evaluate Ansight on five frozen VLMs: LLaVA-1.5-7B~\citep{llava15},
Qwen3-VL-2B~\citep{qwen3vl}, Qwen2.5-VL-7B~\citep{qwen25vl},
LLaVA-NeXT-7B~\citep{llavanext}, and
LLaVA-OneVision-7B~\citep{llavaonevision}. The Qwen models use native
dynamic resolution, while LLaVA-NeXT and OneVision provide high-resolution
inputs. We train one selector per backbone on DeFacto~\citep{xu2025defacto}
image--question pairs using attributions from the backbone's own full-image
answers, without benchmark answer labels.
We use GT answers and annotated supporting regions only to choose the training pairs, and never to compute the targets (Appendix~\ref{app:selector-details}).
These annotations are not required.
On Qwen3-VL and LLaVA-OneVision, selectors trained on unfiltered pairs perform on par with the default ones (Appendix~\ref{app:training-data}).
Each selector is evaluated at
5\%, 11\%, and 22\% visual-token retention using global top-$k$, RA, and RCGD.

\paragraph{Evaluation.}
Our main comparison covers six benchmarks:
MMBench~\citep{mmbench}, POPE~\citep{pope}, GQA~\citep{gqa},
MME~\citep{mme}, ScienceQA-IMG~\citep{scienceqa}, and
TextVQA~\citep{textvqa}. We compare against random selection and nine
published pruning methods: FastV~\citep{fastv},
SparseVLM~\citep{sparsevlm}, VisionZip~\citep{visionzip},
PruneSID~\citep{prunesid}, DivPrune~\citep{divprune},
CDPruner~\citep{cdpruner}, MMTok~\citep{mmtok},
SCOPE~\citep{scope}, and ZOO-Prune~\citep{zooprune}.
We report benchmark scores along with answer preservation (the fraction of
pruned answers matching the frozen model's full-token answer).
Efficiency measurements include counted
FLOPs, KV-cache memory, end-to-end speedup, and selector time.
Additional evaluations cover Video-MME~\citep{videomme},
Visual Dialog~\citep{visdial}, and DocVQA~\citep{docvqa}.
Detailed protocols and paired 95\% bootstrap procedures are given in
Appendix~\ref{app:experimental-protocol}.

\subsection{Main Results}
\label{sec:exp-main}
\label{sec:exp-overall}

Across five VLM backbones and six benchmarks, Ansight shows strong
relative performance under aggressive visual-token compression. At 5\% retention, Ansight + RCGD
exceeds the strongest competing methods by 5.4 and 4.5 pp in
average relative benchmark performance on Qwen3-VL and Qwen2.5-VL,
respectively, while Ansight + RA outperforms SCOPE by 3.0 pp
on LLaVA-OneVision. The margins narrow as retention
budget increases. Answer-preservation results follow a similar trend.
Inside the released code of the baselines, Ansight + RCGD is better than or within 0.9 pp of each one at 5\% retention (Table~\ref{tab:released-code}).
Table~\ref{tab:backbone-llava-ov-main} provides the per-benchmark
breakdown for LLaVA-OneVision, with corresponding results for the
other four backbones in Appendix~\ref{app:detailed-benchmarks} (Tables~\ref{tab:ext-bench-llava}--\ref{tab:backbone-llava-next}) and the overall performance summary in Table~\ref{tab:main-summary}.

\begin{figure}[t]
\centering
\vspace{-5 pt}
\includegraphics[width=0.9\linewidth]{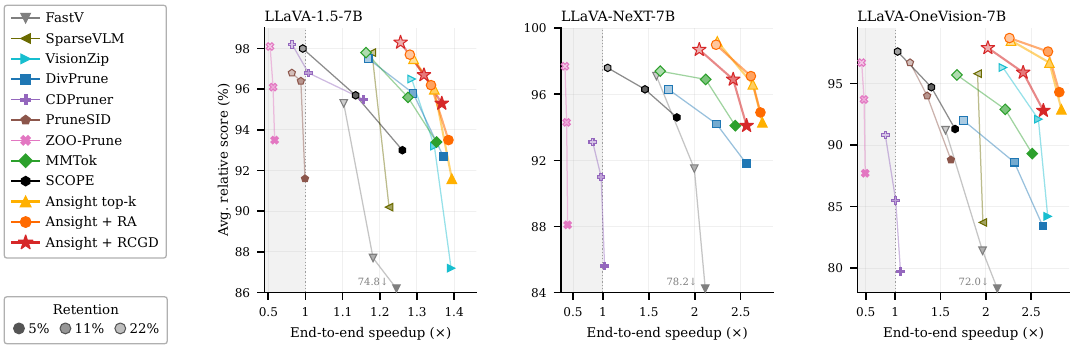}

\vspace{-10 pt}
\caption{
\textbf{Quality--efficiency trade-off on LLaVA-family backbones.}
Each point shows the mean relative score across six benchmarks
versus end-to-end speedup, including token-selection overhead.
Connected points represent 5\%, 11\%, and 22\% retention,
from darkest to lightest. The vertical dotted line marks
full-model latency ($1\times$ speedup).
}
\vspace{-10 pt}
\label{fig:quality-cost}
\end{figure}

\begin{table*}[t]
\centering
\vspace{-10 pt}

\caption{
\textbf{Quality and inference efficiency on LLaVA-OneVision-7B.}
Benchmark cells report raw scores; Avg.\ rel.\ is the mean of the six
benchmark scores normalized by their corresponding full-model
scores.
\capkey{winbg}{wingreen}{Best} and
\capkey{secbg}{secfg}{second-best} pruned quality scores
are highlighted. Efficiency cells are shaded from
\capkey{tblBlue}{black}{most} to
\capkey{tblRed}{black}{least} efficient within each
retention block.
}
\label{tab:backbone-llava-ov-main}
\begin{threeparttable}
\setlength{\tabcolsep}{2.6pt}
\renewcommand{\arraystretch}{1.18}
\scriptsize
\begin{adjustbox}{max width=\textwidth}
\begin{tabular}{lccccccc;{2pt/2pt}cc}
\toprule
\textbf{Method} & \textbf{MMB $\uparrow$} & \textbf{POPE F1 $\uparrow$} & \textbf{GQA $\uparrow$} & \textbf{MME $\uparrow$} & \makecell{\textbf{SQA-IMG}\\$\uparrow$} & \makecell{\textbf{TextVQA}\\$\uparrow$} & \makecell{\textbf{Avg. rel.}\\\textbf{(\%)} $\uparrow$} & \makecell{\textbf{E2E speed}\\\textbf{($\times$)} $\uparrow$} & \makecell{\textbf{Selector}\\\textbf{(ms)} $\downarrow$} \\
\midrule
\textbf{Full} & \score{\textbf{85.54}}{100.0} & \score{\textbf{88.38}}{100.0} & \score{\textbf{64.13}}{100.0} & \score{\textbf{1965.9}}{100.0} & \score{\textbf{95.93}}{100.0} & \score{\textbf{73.71}}{100.0} & \textbf{100.0} & 1.000 & -- \\
\midrule
\rowcolor{sectionbg}\multicolumn{10}{l}{\textbf{5\% retention} \quad (median 135 of 2,709 visual tokens)} \\
Random & \score{80.83}{94.5} & \score{80.72}{91.3} & \score{58.63}{91.4} & \score{1626.3}{82.7} & \score{83.99}{87.5} & \score{50.61}{68.7} & 86.0 & -- & -- \\
\mname{FastV}{ECCV'24} & \score{72.72}{85.0} & \score{57.67}{65.3} & \score{48.88}{76.2} & \score{1275.3}{64.9} & \score{78.19}{81.5} & \score{43.40}{58.9} & 72.0 & \tblMid{2.127} & \tblMid{15.90} \\
\mname{DivPrune}{CVPR'25} & \score{77.89}{91.1} & \score{81.68}{92.4} & \score{54.87}{85.6} & \score{1511.1}{76.9} & \score{81.66}{85.1} & \score{50.97}{69.1} & 83.4 & \tblMid{2.629} & \tblMid{10.53} \\
\mname{CDPruner}{NeurIPS'25} & \score{77.27}{90.3} & \score{75.56}{85.5} & \score{53.37}{83.2} & \score{1271.6}{64.7} & \score{81.31}{84.8} & \score{51.41}{69.8} & 79.7 & \tblPoor{1.059} & \tblPoor{197.29} \\
\mname{PruneSID}{ICLR'26} & \score{81.98}{95.8} & \score{82.86}{93.8} & \score{57.50}{89.7} & \score{1718.3}{87.4} & \score{86.76}{90.4} & \score{55.83}{75.7} & 88.8 & \tblPoor{1.615} & \tblPoor{36.06} \\
\mname{ZOO-Prune}{CVPR'26} & \score{81.15}{94.9} & \score{82.52}{93.4} & \score{58.50}{91.2} & \score{1631.4}{83.0} & \score{85.32}{88.9} & \score{55.31}{75.0} & 87.7 & \tblWorst{0.492} & \tblWorst{533.15} \\
\mname{MMTok}{ICLR'26} & \secondscore{82.61}{96.6} & \score{83.78}{94.8} & \score{61.00}{95.1} & \score{1653.5}{84.1} & \score{84.98}{88.6} & \score{56.28}{76.4} & 89.3 & \tblMid{2.512} & \tblMid{16.34} \\
\mname{SCOPE}{NeurIPS'25} & \score{82.54}{96.5} & \score{84.09}{95.1} & \secondscore{61.38}{95.7} & \score{1761.6}{89.6} & \score{87.26}{91.0} & \score{58.90}{79.9} & 91.3 & \tblPoor{1.661} & \tblPoor{30.99} \\
\mname{VisionZip}{CVPR'25} & \score{78.63}{91.9} & \score{78.32}{88.6} & \score{56.13}{87.5} & \score{1601.5}{81.5} & \score{83.54}{87.1} & \score{50.52}{68.5} & 84.2 & \tblGood{2.683} & \tblGood{8.84} \\
\cmidrule[0.6pt](lr){1-10}
Ansight top-$k$ & \score{82.56}{96.5} & \score{86.02}{97.3} & \score{59.75}{93.2} & \score{1762.5}{89.7} & \secondscore{88.65}{92.4} & \bestscore{64.94}{88.1} & \cellcolor{secbg}\textbf{\textcolor{secfg}{92.9}} & \tblBest{2.834} & \tblBest{2.57} \\
Ansight + RA & \bestscore{83.92}{98.1} & \secondscore{86.51}{97.9} & \bestscore{62.88}{98.1} & \bestscore{1809.5}{92.0} & \bestscore{88.89}{92.7} & \secondscore{64.24}{87.1} & \cellcolor{winbg}\textbf{\textcolor{wingreen}{94.3}} & \tblGood{2.811} & \tblGood{3.49} \\
Ansight + RCGD & \score{82.44}{96.4} & \bestscore{87.51}{99.0} & \score{60.25}{93.9} & \secondscore{1778.8}{90.5} & \score{88.50}{92.2} & \score{62.40}{84.7} & 92.8 & \tblGood{2.635} & \tblGood{9.13} \\
\midrule
\rowcolor{sectionbg}\multicolumn{10}{l}{\textbf{11\% retention} \quad(median 298 of 2,709)} \\
Random & \score{83.39}{97.5} & \score{84.59}{95.7} & \score{60.50}{94.3} & \score{1748.7}{89.0} & \score{87.36}{91.1} & \score{58.42}{79.3} & 91.1 & -- & -- \\
\mname{FastV}{ECCV'24} & \score{78.45}{91.7} & \score{71.41}{80.8} & \score{52.63}{82.1} & \score{1559.3}{79.3} & \score{81.76}{85.2} & \score{50.86}{69.0} & 81.4 & \tblPoor{1.964} & \tblMid{16.11} \\
\mname{SparseVLM}{ICML'25} & \score{79.76}{93.2} & \score{71.66}{81.1} & \score{52.50}{81.9} & \score{1653.0}{84.1} & \score{83.49}{87.0} & \score{55.36}{75.1} & 83.7 & \tblMid{1.968} & \tblPoor{30.52} \\
\mname{DivPrune}{CVPR'25} & \score{81.68}{95.5} & \score{85.11}{96.3} & \score{58.50}{91.2} & \score{1635.3}{83.2} & \score{85.18}{88.8} & \score{56.28}{76.3} & 88.6 & \tblMid{2.314} & \tblMid{21.52} \\
\mname{CDPruner}{NeurIPS'25} & \score{81.47}{95.2} & \score{81.91}{92.7} & \score{56.13}{87.5} & \score{1443.4}{73.4} & \score{83.39}{86.9} & \score{56.77}{77.0} & 85.5 & \tblPoor{1.006} & \tblPoor{209.33} \\
\mname{PruneSID}{ICLR'26} & \score{83.76}{97.9} & \score{86.79}{98.2} & \score{61.38}{95.7} & \score{1881.5}{95.7} & \score{87.80}{91.5} & \score{62.79}{85.2} & 94.0 & \tblPoor{1.353} & \tblPoor{67.63} \\
\mname{ZOO-Prune}{CVPR'26} & \score{83.92}{98.1} & \secondscore{88.45}{100.1} & \score{62.13}{96.9} & \score{1755.9}{89.3} & \score{89.04}{92.8} & \score{62.49}{84.8} & 93.7 & \tblWorst{0.472} & \tblWorst{558.23} \\
\mname{MMTok}{ICLR'26} & \secondscore{84.15}{98.4} & \score{87.22}{98.7} & \score{62.00}{96.7} & \score{1746.5}{88.8} & \score{87.95}{91.7} & \score{61.46}{83.4} & 92.9 & \tblMid{2.214} & \tblMid{28.14} \\
\mname{SCOPE}{NeurIPS'25} & \score{83.88}{98.1} & \score{86.70}{98.1} & \score{61.63}{96.1} & \score{1866.1}{94.9} & \score{88.84}{92.6} & \score{65.38}{88.7} & 94.7 & \tblPoor{1.399} & \tblPoor{60.51} \\
\mname{VisionZip}{CVPR'25} & \score{82.74}{96.7} & \score{84.44}{95.5} & \score{61.25}{95.5} & \score{1778.5}{90.5} & \score{87.85}{91.6} & \score{60.81}{82.5} & 92.1 & \tblGood{2.580} & \tblGood{8.59} \\
\cmidrule[0.6pt](lr){1-10}
Ansight top-$k$ & \score{84.11}{98.3} & \score{88.22}{99.8} & \secondscore{63.00}{98.2} & \secondscore{1897.1}{96.5} & \score{90.43}{94.3} & \bestscore{68.65}{93.1} & \cellcolor{secbg}\textbf{\textcolor{secfg}{96.7}} & \tblBest{2.702} & \tblBest{2.55} \\
Ansight + RA & \bestscore{84.22}{98.5} & \secondscore{88.45}{100.1} & \bestscore{64.50}{100.6} & \bestscore{1928.8}{98.1} & \bestscore{91.52}{95.4} & \secondscore{68.60}{93.1} & \cellcolor{winbg}\textbf{\textcolor{wingreen}{97.6}} & \tblGood{2.686} & \tblGood{3.44} \\
Ansight + RCGD & \score{84.06}{98.3} & \bestscore{89.16}{100.9} & \score{62.88}{98.1} & \score{1827.7}{93.0} & \secondscore{91.08}{94.9} & \score{66.41}{90.1} & 95.9 & \tblGood{2.412} & \tblGood{11.48} \\
\midrule
\rowcolor{sectionbg}\multicolumn{10}{l}{\textbf{22\% retention} \quad(median 596 of 2,709)} \\
Random & \score{84.66}{99.0} & \score{86.90}{98.3} & \score{62.38}{97.3} & \score{1823.7}{92.8} & \score{89.69}{93.5} & \score{64.18}{87.1} & 94.7 & -- & -- \\
\mname{FastV}{ECCV'24} & \score{82.10}{96.0} & \score{80.66}{91.3} & \score{58.88}{91.8} & \score{1845.8}{93.9} & \score{86.96}{90.6} & \score{61.65}{83.6} & 91.2 & \tblPoor{1.556} & \tblMid{16.14} \\
\mname{SparseVLM}{ICML'25} & \score{84.78}{99.1} & \score{85.16}{96.4} & \score{59.88}{93.4} & \score{1907.9}{97.1} & \score{90.18}{94.0} & \score{69.84}{94.8} & 95.8 & \tblMid{1.909} & \tblMid{16.12} \\
\mname{DivPrune}{CVPR'25} & \score{83.71}{97.9} & \score{87.47}{99.0} & \score{58.88}{91.8} & \score{1746.4}{88.8} & \score{87.85}{91.6} & \score{61.34}{83.2} & 92.0 & \tblMid{1.754} & \tblMid{42.42} \\
\mname{CDPruner}{NeurIPS'25} & \score{82.47}{96.4} & \score{86.19}{97.5} & \score{58.50}{91.2} & \score{1643.0}{83.6} & \score{87.65}{91.4} & \score{62.49}{84.8} & 90.8 & \tblPoor{0.833} & \tblPoor{257.54} \\
\mname{PruneSID}{ICLR'26} & \score{84.11}{98.3} & \score{88.16}{99.8} & \score{62.75}{97.8} & \score{1929.1}{98.1} & \score{91.03}{94.9} & \score{67.22}{91.2} & 96.7 & \tblPoor{1.164} & \tblPoor{87.27} \\
\mname{ZOO-Prune}{CVPR'26} & \score{84.66}{99.0} & \secondscore{89.37}{101.1} & \score{63.25}{98.6} & \score{1864.5}{94.8} & \score{92.22}{96.1} & \score{66.66}{90.4} & 96.7 & \tblWorst{0.432} & \tblWorst{599.00} \\
\mname{MMTok}{ICLR'26} & \score{84.75}{99.1} & \score{87.95}{99.5} & \score{63.25}{98.6} & \score{1873.3}{95.3} & \score{89.69}{93.5} & \score{65.23}{88.5} & 95.7 & \tblMid{1.681} & \tblPoor{51.34} \\
\mname{SCOPE}{NeurIPS'25} & \score{84.64}{98.9} & \score{88.79}{100.5} & \secondscore{64.13}{100.0} & \score{1930.6}{98.2} & \score{91.52}{95.4} & \score{68.16}{92.5} & 97.6 & \tblPoor{1.027} & \tblPoor{117.04} \\
\mname{VisionZip}{CVPR'25} & \score{84.43}{98.7} & \score{87.47}{99.0} & \score{62.63}{97.7} & \score{1931.1}{98.2} & \score{90.23}{94.1} & \score{66.62}{90.4} & 96.3 & \tblGood{2.189} & \tblGood{8.65} \\
\cmidrule[0.6pt](lr){1-10}
Ansight top-$k$ & \secondscore{85.05}{99.4} & \score{89.14}{100.9} & \score{64.00}{99.8} & \secondscore{1933.3}{98.3} & \score{92.46}{96.4} & \bestscore{71.00}{96.3} & \cellcolor{secbg}\textbf{\textcolor{secfg}{98.5}} & \tblBest{2.278} & \tblBest{2.57} \\
Ansight + RA & \bestscore{85.17}{99.6} & \score{89.05}{100.8} & \score{63.88}{99.6} & \bestscore{1950.6}{99.2} & \secondscore{92.76}{96.7} & \secondscore{70.98}{96.3} & \cellcolor{winbg}\textbf{\textcolor{wingreen}{98.7}} & \tblGood{2.261} & \tblGood{3.48} \\
Ansight + RCGD & \score{84.66}{99.0} & \bestscore{89.54}{101.3} & \bestscore{64.25}{100.2} & \score{1880.7}{95.7} & \bestscore{92.96}{96.9} & \score{69.61}{94.4} & 97.9 & \tblGood{2.023} & \tblGood{15.22} \\
\bottomrule
\end{tabular}
\end{adjustbox}
\end{threeparttable}
\vspace{-15 pt}
\end{table*}

Ansight combines strong performance with efficient
inference on high-resolution backbones. On LLaVA-NeXT, it achieves
both the highest average relative performance and the fastest
end-to-end inference at all three retention budgets. On
LLaVA-OneVision, it achieves the highest average relative performance
while accelerating inference by up to $2.81\times$
(Figure~\ref{fig:quality-cost}).

\subsection{Inference Efficiency}
\label{sec:exp-systems}

\paragraph{Memory and computation savings.}
Physical token compaction shortens the sequence processed by the
language model, reducing computation and KV-cache memory. At 5\%
retention, Ansight cuts counted per-query FLOPs by 86--88\% on the
three LLaVA backbones and 48--64\% on the two Qwen backbones, which
have shorter visual sequences (Appendix
Tables~\ref{tab:ext-bench-llava}--\ref{tab:backbone-llava-next}).
Across all five backbones, KV-cache memory falls by 86--94\% and
incremental peak memory by 51--82\% (Appendix
Table~\ref{tab:systems-full-timings}). The smaller memory footprint also
improves batch capacity and throughput. At 11\% retention, Ansight increases LLaVA-1.5's batch
capacity by at least $2.17\times$ on an H100 (118 to
256), and improves batch-32 throughput by $1.65\times$
on H100 and $2.39\times$ on L40S
(Appendix Table~\ref{tab:capacity}).

\begin{table*}[t]
\centering
\vspace{-10 pt}

\caption{
\textbf{Quality and inference efficiency at 5\% retention.}
Results on LLaVA-NeXT-7B and Qwen2.5-VL-7B.
Avg.\ rel.\ is the six-benchmark mean relative to the full model, shaded in \capkey{qBest}{black}{green} by rank within each backbone, darker is better. 
Efficiency is measured on POPE using an L40S GPU, with cells
shaded from \capkey{tblBlue}{black}{most} to
\capkey{tblRed}{black}{least} efficient within each backbone
and metric. TTFT is time to first token; speedups are paired
ratios and latencies are marginal medians.
Table~\ref{tab:released-code} compares with the released code of each baseline.
}
\label{tab:efficiency-combined}

\scriptsize
\setlength{\tabcolsep}{2pt}
\renewcommand{\arraystretch}{1.12}

\begin{tabular*}{\textwidth}{
@{\extracolsep{\fill}}
l
*{12}{r}
@{}
}
\toprule

\multirow{2}{*}{\textbf{Method}}
& \multicolumn{2}{c}{\textbf{Avg.\ rel.\ (\%)}$\uparrow$}
& \multicolumn{2}{c}{\textbf{Selector (ms)}$\downarrow$}
& \multicolumn{2}{c}{\textbf{E2E (ms)}$\downarrow$}
& \multicolumn{2}{c}{\textbf{TTFT (ms)}$\downarrow$}
& \multicolumn{2}{c}{\textbf{Speedup ($\times$)}$\uparrow$}
& \multicolumn{2}{c}{\textbf{Peak (MB)}$\downarrow$} \\

\cmidrule(lr){2-3}
\cmidrule(lr){4-5}
\cmidrule(lr){6-7}
\cmidrule(lr){8-9}
\cmidrule(lr){10-11}
\cmidrule(lr){12-13}

& \textbf{NeXT} & \textbf{Qwen2.5}
& \textbf{NeXT} & \textbf{Qwen2.5}
& \textbf{NeXT} & \textbf{Qwen2.5}
& \textbf{NeXT} & \textbf{Qwen2.5}
& \textbf{NeXT} & \textbf{Qwen2.5}
& \textbf{NeXT} & \textbf{Qwen2.5} \\

\midrule

Full model
& 100.0 & 100.0
& -- & --
& 249.5 & 130.8
& 222.5 & 105.8
& 1.000 & 1.000
& 1,566 & 140 \\

\midrule

DivPrune
& \qMid{91.8} & \qMid{81.0}
& \tblGood{8.5} & \tblBest{\textbf{1.5}}
& \tblGood{93.3} & \tblMid{\textbf{124.4}}
& \tblGood{69.8} & \tblMid{\textbf{99.6}}
& \tblGood{2.563} & \tblMid{\textbf{1.070}}
& \tblGood{295} & \tblBest{\textbf{68}} \\

CDPruner
& \qPoor{85.6} & \qPoor{74.7}
& \tblWorst{156.1} & \tblMid{36.5}
& \tblMid{240.1} & \tblPoor{159.9}
& \tblMid{216.6} & \tblPoor{135.0}
& \tblMid{1.019} & \tblPoor{0.822}
& \tblBest{\textbf{268}} & \tblBest{\textbf{68}} \\

ZOO-Prune
& \qPoor{88.1} & \qMid{81.0}
& \tblWorst{513.4} & \tblWorst{124.3}
& \tblWorst{602.3} & \tblWorst{250.0}
& \tblWorst{578.6} & \tblWorst{225.1}
& \tblWorst{0.411} & \tblWorst{0.546}
& \tblPoor{1,821} & \tblWorst{366} \\

MMTok
& \qGood{94.1} & \qPoor{80.5}
& \tblMid{13.5} & \tblGood{3.4}
& \tblGood{97.9} & \tblMid{126.4}
& \tblGood{74.6} & \tblMid{101.6}
& \tblGood{2.442} & \tblMid{1.054}
& \tblBest{\textbf{268}} & \tblBest{\textbf{68}} \\

SCOPE
& \qGood{94.6} & \qMid{81.3}
& \tblMid{24.7} & \tblGood{5.4}
& \tblGood{134.0} & \tblMid{128.5}
& \tblGood{110.5} & \tblMid{103.6}
& \tblGood{1.806} & \tblMid{1.036}
& \tblMid{1,593} & \tblGood{109} \\

VisionZip
& \qMid{90.5} & \qPoor{79.4}
& \tblGood{6.8} & \tblGood{2.3}
& \tblGood{91.5} & \tblMid{125.3}
& \tblGood{68.0} & \tblMid{100.4}
& \tblGood{2.613} & \tblMid{1.062}
& \tblGood{286} & \tblPoor{155} \\

\midrule

Ansight top-$k$
& \qGood{94.3} & \qPoor{76.4}
& \tblBest{\textbf{2.4}} & \tblGood{1.7}
& \tblBest{\textbf{87.1}} & \tblMid{124.8}
& \tblBest{\textbf{63.6}} & \tblMid{100.0}
& \tblBest{\textbf{2.737}} & \tblMid{1.067}
& \tblGood{312} & \tblBest{\textbf{68}} \\

Ansight + RA
& \qBest{\textbf{94.9}} & \qMid{82.0}
& \tblGood{3.2} & \tblGood{2.2}
& \tblGood{87.9} & \tblMid{125.2}
& \tblGood{64.4} & \tblMid{100.3}
& \tblGood{2.716} & \tblMid{1.063}
& \tblGood{312} & \tblBest{\textbf{68}} \\

Ansight + RCGD
& \qGood{94.1} & \qBest{\textbf{85.8}}
& \tblGood{7.8} & \tblGood{2.7}
& \tblGood{92.8} & \tblMid{125.7}
& \tblGood{69.3} & \tblMid{100.9}
& \tblGood{2.565} & \tblMid{1.059}
& \tblGood{322} & \tblBest{\textbf{68}} \\

\bottomrule
\end{tabular*}
\end{table*}

\vspace{-0.1in}
\paragraph{End-to-end latency.}
Memory reduction alone does not guarantee faster inference, as vision
encoding and decoding remain largely unchanged while selection
adds overhead. On LLaVA-1.5 and the two Qwen backbones, prefill
accounts for only 26.0--42.2\% of full-query latency
(Appendix Table~\ref{tab:phase-decomposition}), limiting the
benefit of shorter visual sequences. At 5\% retention on an L40S,
LLaVA-1.5 achieves $1.37\times$ speedup and Qwen2.5-VL $1.06\times$, while
Qwen3-VL incurs a slight slowdown ($0.98\times$). For the longer visual
sequences of LLaVA-NeXT and LLaVA-OneVision, Ansight achieves
end-to-end speedups of $2.72\times$ and $2.81\times$,
respectively, including selection overhead.

\vspace{-0.1in}
\paragraph{Selection cost and context length.}
Table~\ref{tab:efficiency-combined} compares retained quality
and end-to-end efficiency at matched token budgets. Ansight + RA
combines high retained quality with low selection cost on both
backbones. On LLaVA-NeXT, it achieves 94.9\%
average relative performance and a $2.716\times$ speedup with
a 3.2\,ms selector, compared with 94.6\%, $1.806\times$, and
24.7\,ms for SCOPE. Top-$k$ offers marginally greater speedup
at lower quality, whereas the more expensive selectors of
CDPruner and ZOO-Prune make both methods slower than the
full model.

\begin{figure}[t]
\centering
\includegraphics[width=\linewidth]{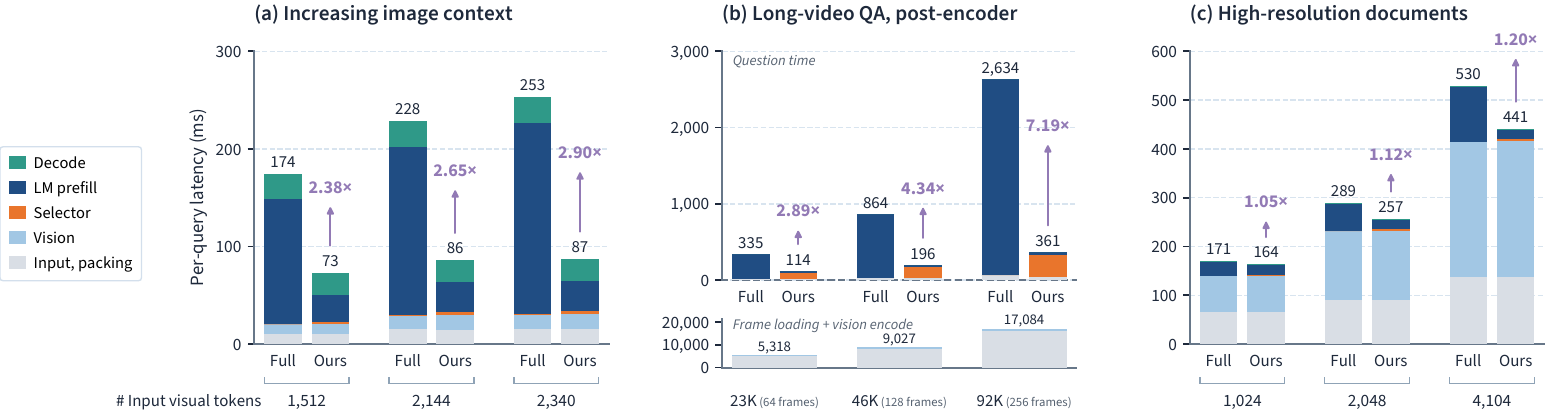}

\caption{
\textbf{Per-query latency as visual context grows.}
Full-model and Ansight latency on
\textbf{(a)} LLaVA-NeXT images (5\% retention),
\textbf{(b)} Qwen3-VL long videos (2,048 tokens retained), and
\textbf{(c)} Qwen2.5-VL documents (512 tokens retained).
Bar labels show median ms; purple annotations
show speedups computed from medians in (a) and (c) and as paired per-question ratios in (b).
In (b), frame loading
and vision encoding are shown separately (bottom) and excluded
from question time.
}
\label{fig:regime}
\end{figure}

Figure~\ref{fig:regime} shows how the advantage of compaction
grows with visual context length. On LLaVA-NeXT, speedup
increases from $2.38\times$ to $2.90\times$ as the median
visual sequence grows from 1,512 to 2,340 tokens. The
cached-video setting in panel (b) uses a narrower per-question
timing boundary, illustrating the additional savings possible
when video encoding is reused across questions. At high
resolution, Ansight achieves a 70\% larger speedup and nearly
twice the KV-cache reduction of the low-resolution setting
while retaining 89.5\% of full-model quality
(Appendix~\ref{app:highres-fixedb}).

\subsection{Ablation Studies}
\label{sec:exp-ablations}

\paragraph{Supervision signal.}
\label{sec:exp-supervision}
We compare relevance targets while holding the selector
architecture, training pairs, and selection rule fixed
(Table~\ref{tab:teacher-summary}). On LLaVA-1.5 GQA,
answer-gradient targets generally preserve more full-model
answers than attention- and perturbation-based targets.
At 5\% retention, $G\times A$ achieves 74.92\% answer
preservation, compared with 71.71\% for attention rollout
and 66.25\% for local occlusion. The consistently strong performance of gradient-based targets
supports answer-sensitive supervision across attribution variants.
Ansight also outperforms the full method of \citet{explainability_token_compression} on average over the six benchmarks (Appendix~\ref{app:supervision-results}).
Additional teacher comparisons and backbone-dependent outcomes are
reported in Appendix~\ref{app:supervision-results}.

\begin{table*}[t]
\centering
\footnotesize
\setlength{\tabcolsep}{3pt}
\renewcommand{\arraystretch}{0.92}
\vspace{-10 pt}
\caption{
\textbf{Supervision-signal ablation.}
Mean answer preservation / relative accuracy (\%) on GQA over three seeds,
using top-$k$ selection without RA or diversity.
Relative accuracy is normalized by the full model's accuracy.
See Appendix~\ref{app:supervision-results} for definitions, full set of signals and results.
}
\label{tab:teacher-summary}

\begin{adjustbox}{max width=0.94\textwidth}
\begin{tabular}{@{}llccc@{}}
\toprule
\textbf{Kind} &
\textbf{Supervision signal} &
\textbf{5\%} &
\textbf{11\%} &
\textbf{22\%} \\
\midrule

\multirow{2}{*}{Answer gradient}
& $G\times A$ (self)
& \textbf{74.92} / \textbf{89.30}
& \textbf{78.46} / \textbf{93.43}
& 82.25 / 95.93 \\

& $G\times A$ (GT)
& 71.17 / 85.84
& 78.33 / 92.75
& \textbf{82.50 }/ \textbf{96.47} \\

\midrule

\multirow{2}{*}{Attention}
& Attention rollout {\scriptsize (Lei et al.)}
& 71.71 / 86.52
& 76.42 / 90.18
& 82.00 / 94.99 \\

& Prompt attention {\scriptsize (FastV, SparseVLM)}
& 61.33 / 78.18
& 70.29 / 85.71
& 76.96 / 92.41 \\

\midrule

Perturbation
& Local $2\times2$ occlusion {\scriptsize (ZOO-Prune)}
& 66.25 / 80.49
& 70.12 / 84.62
& 75.29 / 88.89 \\

\midrule

Feature magnitude
& Activation norm
& 50.67 / 67.35
& 50.83 / 67.76
& 57.46 / 75.27 \\

\midrule

Similarity
& CLIP question similarity {\scriptsize (CDPruner)}
& 71.67 / 87.93
& 76.42 / 93.02
& 80.25 / 95.33 \\

\bottomrule
\end{tabular}
\end{adjustbox}
\vspace{-0.1in}
\end{table*}

\vspace{-0.1in}
\paragraph{Answer source.}
We test whether supervision requires GT answers by training
selectors with $G\times A$ targets derived from either the frozen
model's own answers or GT answers. The $G\times A$ (self) and
$G\times A$ (GT) rows in Table~\ref{tab:teacher-summary} show
similar preservation across budgets (74.92\% vs.\ 71.17\% at
5\% retention), with mean Spearman
correlation 0.92 on their attribution maps (Appendix~\ref{app:supervision-results}).
We can thus generate the targets for Ansight
without human-provided answer labels.

\vspace{-0.1in}
\paragraph{Role of the question.}
Two questions about the same image can need different visual tokens.
To test whether the selector follows the question, we build pairs of questions that share an image but ask about different objects, for example about the colors of two different objects.
We then compare our selector with an identical one trained without the question features.
Over 400 such pairs from GQA, the question features raise answer preservation from 62.96\% to 75.46\% at 5\% retention on LLaVA-1.5 (Appendix~\ref{app:supervision-results}).
The selector thus follows the object that the question asks about.

\vspace{-0.1in}
\paragraph{Token selection rule.}
\label{sec:exp-selection-design}
\label{sec:exp-selector-features}

We fix the predicted relevance scores and vary only the
selection rule to assess regional allocation and diversity
(Table~\ref{tab:region-constrained-global-diversity-ablation}).
At 5\% retention, RA improves answer preservation over
global top-$k$ on all five backbones. Adding diversity
within the regional quotas further improves preservation
only on LLaVA-1.5 and Qwen2.5-VL. RA thus provides a consistent gain in this
comparison, while RCGD can recover further gains when spatially
distributed tokens remain redundant in feature space.
DivPrune also selects diverse tokens, but without using relevance.
Replacing RCGD with its selection rule lowers answer preservation on all five backbones, by 1.9 to 8.9 pp at 5\% retention (Appendix~\ref{app:allocation-results}).
Sensitivity to cell size and allocation
temperature is examined in
Appendix~\ref{app:ra-sensitivity}.

\begin{table*}[t]
\centering
\footnotesize
\setlength{\tabcolsep}{3pt}
\renewcommand{\arraystretch}{0.90}

\caption{
\textbf{Selection-rule ablation on MMBench.}
Full-answer preservation (\%) at 5\% retention using identical predicted relevance scores.
Full results are in Appendix Table~\ref{tab:region-constrained-global-diversity-ablation-appendix}.
}
\label{tab:region-constrained-global-diversity-ablation}

\resizebox{0.94\textwidth}{!}{%
\begin{tabular}{@{}lcc*{5}{c}@{}}
\toprule
\textbf{Selection method} &
\textbf{Region} &
\textbf{Diversity} &
\textbf{LLaVA-1.5} &
\textbf{Qwen3-VL} &
\textbf{Qwen2.5-VL} &
\textbf{LLaVA-NeXT} &
\textbf{LLaVA-OneVision} \\
\midrule

Global top-$k$
& -- & --
& 80.55 & 79.26 & 72.14 & 87.62 & 89.51 \\

RA
& Yes & --
& 83.90 & \textbf{81.89} & 75.79
& \textbf{89.91} & \textbf{91.38} \\

Global Diversity
& -- & Yes
& 85.03 & 81.59 & 80.71 & 89.77 & 88.91 \\

RCGD
& Yes & Yes
& \textbf{85.08} & 81.03 & \textbf{81.34}
& 89.56 & 90.37 \\

\bottomrule
\end{tabular}%
}
\vspace{-0.06in}
\end{table*}

\subsection{Broader Applications}
\label{sec:exp-applications}

\paragraph{Repeated-image queries.}
\label{sec:exp-dialog}
When several questions refer to the same image, some selected
tokens can be reused. On 200 held-out Visual Dialog dialogs
(2,000 turns), selecting tokens for the current question
preserves 6.75, 4.25, and 3.35 pp more answers than
image-only selection at 5\%, 11\%, and 22\% retention.
We therefore reuse an image-dependent core for 25\% of the
token budget and select the remaining tokens for each question.
This preserves 86.80\%, 89.10\%, and 91.05\% of full-model
answers, within the tested one-point non-inferiority margin
of fully question-conditioned selection at every budget
(Table~\ref{tab:dialog}). All settings use the same dialog
history; only visual-token selection is reused, not the
language model's KV cache.

\vspace{-0.1in}
\paragraph{Long-video question answering.}
\label{sec:exp-video}
We also apply the image-trained Qwen3-VL selector to long
videos without retraining. On 900 Video-MME questions,
it reduces an average of 42,565 visual tokens to 2,048
and preserves 81.78\% of full-context answers.
Accuracy is 48.78\%, compared with 51.22\% for the
full model. Preservation is 6.00 pp higher than
uniform temporal selection and 6.67--9.22 pp
higher than the CDPruner, FastV, and ZOO-Prune ports;
the difference from DivPrune is inconclusive
(Table~\ref{tab:video-quality}). Fixed-query selection is equally good, so the gain comes
from the learned relevance rather than from conditioning
on the current question.

\vspace{-0.1in}
\paragraph{Video inference cost.}
Longer videos also offer larger savings when their visual
features are reused across questions. On a separate set of
64 videos, retaining 2,048 tokens cuts per-question latency
from 864.1 to 196.2\,ms at 128 frames
($4.34\times$), while reducing the KV cache from
5.00 to 0.30\,GB. Speedup increases from $2.89\times$
at 64 frames to $7.19\times$ at 256 frames
(Table~\ref{tab:video-session})\footnote{These measurements
start from cached video features and generate one answer
token; they are not end-to-end video-processing times.}.

\vspace{-0.1in}
\paragraph{High-resolution documents.}
At higher resolution, a fixed budget buys more speed but
drops more answers. Growing the Qwen2.5-VL DocVQA input
from 1,024 to 4,104 visual tokens while keeping 512 raises
the speedup of RA from $1.30\times$ to
$4.22\times$, but lowers preservation from 78.9\% to
58.6\%. RCGD recovers 7.0--14.0 pp of preservation
over RA, at a $3.25\times$ speedup %
(Appendix~\ref{app:highres-fixedb}).

\vspace{-0.05in}
\section{Conclusion}
\vspace{-0.06in}
We introduced Ansight, a visual-token selector distilled from
$G\times A$ attributions of the frozen model's own answers, together
with two selection rules that spread the token budget over the image (RA) and
remove redundant evidence within it (RCGD). Across five backbones, six
benchmarks, and three budgets, Ansight is the best or second-best pruning
method in 79 of 90 settings, with the largest gains at 5\% retention, and it
transfers without retraining to long video and extends to multi-turn dialog.

\subsubsection*{Acknowledgments}

This work was funded, in part, by the Vector Institute for AI, Canada CIFAR AI Chair, NSERC Canada Research Chair (CRC), and NSERC Discovery Grant RGPIN-2019-05624.
Resources used in preparing this research were provided, in part, by the Province of Ontario, the Government of Canada through CIFAR, the Digital Research Alliance of Canada, companies\footnote{\url{https://vectorinstitute.ai/\#partners}} sponsoring the Vector Institute, and Advanced Research Computing at the University of British Columbia.

\subsection*{AI use statement}

We used large language model (LLM) assistants to edit the manuscript, to find and summarize related work, and to write and debug experiment, analysis, and plotting code.
We checked every cited work against its original source, reviewed and tested all AI-assisted code, and verified all reported numbers against the experiment logs.
We take full responsibility for the content of this paper.

\subsection*{Reproducibility statement}

Section~\ref{sec:method} defines the attribution target, the selector, its training objective, and both selection rules.
Appendix~\ref{app:implementation} gives the implementation details, and Appendix~\ref{app:experimental-protocol} describes the benchmarks, baselines, timing protocol, and statistics.
All backbones, training data, and benchmarks are public.
The code, trained selectors, and evaluation scripts are available at \url{https://peymoon.github.io/ansight/}.

\newpage
\bibliography{iclr2027_conference}
\bibliographystyle{iclr2027_conference}

\appendix

\makeatletter
\setlength{\@fptop}{0pt}
\setlength{\@fpsep}{\floatsep}
\setlength{\@fpbot}{0pt plus 1fil}
\makeatother

\section{Implementation Details}
\label{app:implementation}

\subsection{Attribution Targets}
\label{app:attribution}

We differentiate the answer log-probability with respect to the visual tokens
that enter the frozen language model, detached from the vision encoder. For
LLaVA-1.5 these are the projected penultimate-layer features without the class
token, and for the Qwen models they are the outputs of the visual merger.
Qwen3-VL also injects intermediate visual features $D^{(\ell)}$ into early
language-model layers. To include these paths, we differentiate with respect
to a copy $V'$ and substitute $V\mapsto V'$ and
$D^{(\ell)}\mapsto D^{(\ell)}+(V'-V)$. The forward pass is unchanged at
$V'=V$, but the gradient now reflects both the input embeddings and the
injected features. The activation factor in Eq.~\ref{eq:gxa} remains $v_i$.

\subsection{Selector Architecture and Training}
\label{app:selector-details}

The scorer applies an affine LayerNorm to $x_i$, followed by an MLP with
hidden widths 512 and 128, GELU activations, and a scalar output. The
question feature $\bar q$ averages the frozen input embeddings of the
question's non-special tokens, and the interaction term uses non-affine
LayerNorm. The 64-dimensional position encoding $\psi(p_i)$ applies sine
and cosine features at frequencies $2^r\pi$ ($r=0,\ldots,9$) to the
coordinates $(t,y,x)$, each normalized by its maximum, and pads the 60
resulting features with four zeros. In Eq.~\ref{eq:distill-loss},
Smooth-L1 uses $\beta=1$, both terms are averaged per example and then over
the minibatch, and standardization divides by the sample standard deviation
plus $\epsilon$. If an example has zero attribution mass, only the
Smooth-L1 term is used.

We train on DeFacto~\citep{xu2025defacto} image--question pairs with
annotated supporting regions. The common pool of 855 pairs has one question
per image and keeps only pairs for which LLaVA-1.5 answers correctly,
changes its answer when the supporting region is masked, and keeps it when a
control region is masked. The filter uses the GT answer and the annotated region only to choose
pairs, and each backbone computes its targets from its own answers. Selectors
trained without the filter perform as well (Appendix~\ref{app:training-data}). We split the pool 80/20 into training and validation, train for 40
epochs with AdamW (learning rate $10^{-4}$, weight decay 0.01), and use the
final checkpoint.

\subsection{Regional Allocation, RCGD, and Compaction}
\label{app:compaction-details}
\label{app:region-constrained-global-diversity}

Tokens are assigned to $4\times4$ cells by floor division of their spatial
coordinates. Each cell first receives $k_c=\min(|c|,\lfloor kM_c\rfloor)$
tokens. The remaining slots go, one per cell per round, to cells that still
have capacity and have the largest deficit $kM_c-k_c$, until exactly $k$
tokens are allocated.

RCGD computes cosine distances and runs the greedy rule of
Eq.~\ref{eq:region-constrained-global-diversity} exactly. Its cost is
reported in Appendix~\ref{app:systems-results}.

Dropped visual tokens are removed before the language model, and kept tokens
stay in their original order. LLaVA assigns consecutive position IDs to the
shortened sequence. The Qwen models keep the original multi-axis rotary
positions of all remaining tokens, and generation continues from the largest
retained position. For Qwen3-VL, the injected intermediate features are
compacted with the same indices.

\subsection{High-Resolution Backbones}
\label{app:llava-next}
\label{app:llava-ov}

LLaVA-NeXT (\texttt{llava-v1.6-vicuna-7b}) and LLaVA-OneVision
(\texttt{llava-onevision-qwen2-7b-ov}) pack a base grid, a higher-resolution
detail grid, and one newline token per detail row into a single visual span,
and OneVision also downsamples large detail grids. This gives 674--2,928
visual tokens per image on LLaVA-NeXT and 869--8,765 on OneVision. All packed
tokens, including newline tokens, are candidates, and the budget is set per
image as $k=\operatorname{round}(rN)$. We rebuild each token's position from
the packing geometry, placing base tokens on plane $t=0$ and detail and
newline tokens on $t=1$. Base coordinates are rescaled to the detail grid so
that a $4\times4$ cell covers the same image region at both scales. Keeping
all tokens through this path reproduces the native answers.

\section{Experimental Protocol}
\label{app:experimental-protocol}

\paragraph{Benchmarks and metrics.}
MMBench uses 4,329 questions, POPE 9,000 questions over 500 images, and GQA
a fixed subset of 800 questions over 201 images. Relative performance divides
each pruned score by the full model's score on the same benchmark. Answer
preservation is the fraction of pruned answers that match the full model's
answer after the benchmark's answer normalization.

\paragraph{Baselines.}
On LLaVA-1.5, every baseline runs from its official implementation, which
uses FP16 and its own preprocessing. We rescale each baseline score by the
ratio of our full-model score to the full-model score of that implementation.
This rescaling cancels in the relative scores, so the average relative scores of the baselines are those of their official code.
We also ran Ansight + RCGD inside each released implementation without any rescaling (Table~\ref{tab:released-code}).
On Qwen2.5-VL we use the released MMTok and VisionZip code. All other
baselines are ports that keep the published selection signal and change only
the interface. Backbones without a CLIP~\citep{radford2021clip} text encoder take CDPruner's question
relevance from the language model's input embeddings. On OneVision, whose
SigLIP encoder has no class token, SCOPE's class-to-patch saliency is replaced
by the mean attention each patch receives. FastV and SparseVLM prune inside
the language model. SparseVLM's budget follows a published per-layer schedule
whose smallest configuration retains 64 tokens, so its 5\% cells are left
unevaluated rather than obtained by redesigning that schedule.

\paragraph{Timing.}
Main-paper timings use one L40S GPU, and the appendix adds an H100. Each
query covers
input preparation, vision encoding, selection, packing, language-model
prefill, and one decode step, with batch size one and two forced output
tokens. All methods for a backbone run in one process on the same 64 POPE
images with five randomized, paired repeats. Speedup is the paired ratio of
full-model to pruned-model time. Selector time covers feature construction,
scoring, and selection, and includes the pre-pruning language-model layers
for FastV and SparseVLM. FLOPs are counted over the same phases. KV memory is
the stored key/value cache, and peak memory is measured above the loaded
model.

\paragraph{Statistics.}
Intervals are paired 95\% percentile bootstrap intervals. We resample images
when an image has several questions, and dialogs or videos for the
applications. Intervals are unadjusted unless a Holm correction is stated.

\section{Additional Benchmark Results}
\label{app:detailed-benchmarks}

Table~\ref{tab:main-summary} summarizes quality and speed across backbones,
and Tables~\ref{tab:ext-bench-llava}--\ref{tab:backbone-llava-next} give the
per-benchmark results for the four backbones not shown in
Table~\ref{tab:backbone-llava-ov-main}. Table~\ref{tab:main-summary} shows the
best Ansight variant in each setting. With one rule fixed for every backbone
and budget, Ansight + RCGD has the highest average relative score in 11 of the
15 settings and ties in one, and Ansight + RA in 10. Summed over the 15 settings, Ansight's loss relative to the full model is 26\% smaller than that of the best baseline in each setting.

Preservation counts agreement with the full model whether its answer is right
or wrong. On Qwen3-VL with RCGD at 5\% retention, averaged over the six
benchmarks, 85.0\% of the full model's correct answers stay correct and
19.9\% of its wrong answers become correct (a TextVQA answer counts as correct
at VQA accuracy of at least 0.5). Correct answers are preserved more often than
wrong ones (83.3 vs.\ 62.1\%). SQA-IMG depends least on the image, and on LLaVA-1.5 random selection even
exceeds the full model. Averaging over the other five benchmarks, Ansight is
best in 14 of the 15 settings, and Ansight + RCGD alone in 12.

\begin{table*}[!htbp]
\centering
\caption{\textbf{Cross-backbone summary.} Avg.\ rel.\ is the mean relative score over six benchmarks, Pres.\ is the mean answer preservation, and E2E is the paired end-to-end speedup on one L40S. Ours is the best Ansight variant in each setting, shown with two strong baselines per backbone. Bold marks the best value in each setting.}
\label{tab:main-summary}

\scriptsize
\setlength{\tabcolsep}{3pt}
\renewcommand{\arraystretch}{1.12}

\begin{tabular*}{\textwidth}{
@{\extracolsep{\fill}}
ll
rrr
rrr
rrr
}

\toprule
& &
\multicolumn{3}{c}{\textbf{5\% retention}} &
\multicolumn{3}{c}{\textbf{11\% retention}} &
\multicolumn{3}{c}{\textbf{22\% retention}} \\

\cmidrule(lr){3-5}
\cmidrule(lr){6-8}
\cmidrule(lr){9-11}

\textbf{Backbone} &
\textbf{Method} &
\makecell{\textbf{Avg. rel.}\\(\%) $\uparrow$} &
\makecell{\textbf{Pres.}\\(\%) $\uparrow$} &
\makecell{\textbf{E2E}\\($\times$) $\uparrow$} &
\makecell{\textbf{Avg. rel.}\\(\%) $\uparrow$} &
\makecell{\textbf{Pres.}\\(\%) $\uparrow$} &
\makecell{\textbf{E2E}\\($\times$) $\uparrow$} &
\makecell{\textbf{Avg. rel.}\\(\%) $\uparrow$} &
\makecell{\textbf{Pres.}\\(\%) $\uparrow$} &
\makecell{\textbf{E2E}\\($\times$) $\uparrow$} \\

\midrule

\multirow{3}{*}{LLaVA-1.5-7B}
& CDPruner
& \textbf{95.5} & 84.2 & 1.156
& \textbf{96.8} & 87.0 & 1.008
& 98.2 & 88.4 & 0.821 \\

& ZOO-Prune
& 93.5 & 83.4 & 0.585
& 96.1 & \textbf{87.5} & 0.564
& 98.1 & \textbf{90.1} & 0.524 \\

& \textbf{Ours}
& 95.3 & \textbf{84.9} & \textbf{1.367}
& 96.7 & 87.4 & \textbf{1.319}
& \textbf{98.3} & 89.2 & \textbf{1.256} \\

\midrule

\multirow{3}{*}{Qwen3-VL-2B}
& DivPrune
& 81.1 & 74.5 & \textbf{0.992}
& 90.1 & 83.6 & \textbf{0.982}
& 95.5 & 89.6 & 0.965 \\

& ZOO-Prune
& 82.7 & 78.2 & 0.680
& 91.5 & 86.3 & 0.654
& 96.2 & 90.9 & 0.638 \\

& \textbf{Ours}
& \textbf{88.1} & \textbf{81.8} & 0.978
& \textbf{94.2} & \textbf{88.0} & 0.978
& \textbf{97.9} & \textbf{92.3} & \textbf{0.978} \\

\midrule

\multirow{3}{*}{Qwen2.5-VL-7B}
& SCOPE
& 81.3 & 75.5 & 1.036
& 90.3 & 83.8 & 1.009
& 95.9 & 89.8 & 0.954 \\

& MMTok
& 80.5 & 75.1 & 1.054
& 89.4 & 83.8 & 1.044
& 94.8 & 89.2 & 1.018 \\

& \textbf{Ours}
& \textbf{85.8} & \textbf{79.4} & \textbf{1.059}
& \textbf{92.4} & \textbf{85.7} & \textbf{1.061}
& \textbf{96.3} & \textbf{90.1} & \textbf{1.055} \\

\midrule

\multirow{3}{*}{LLaVA-NeXT-7B}
& MMTok
& 94.1 & 87.7 & 2.442
& 96.9 & 88.7 & 2.120
& 97.4 & 89.8 & 1.625 \\

& SCOPE
& 94.6 & 87.2 & 1.806
& 96.3 & 88.5 & 1.459
& 97.6 & 89.7 & 1.053 \\

& \textbf{Ours}
& \textbf{94.9} & \textbf{88.0} & \textbf{2.716}
& \textbf{97.1} & \textbf{89.3} & \textbf{2.612}
& \textbf{99.2} & \textbf{91.5} & \textbf{2.246} \\

\midrule

\multirow{3}{*}{LLaVA-OneVision-7B}
& ZOO-Prune
& 87.7 & 83.6 & 0.492
& 93.7 & 89.9 & 0.472
& 96.7 & 92.4 & 0.432 \\

& SCOPE
& 91.3 & 87.6 & 1.661
& 94.7 & 90.9 & 1.399
& 97.6 & \textbf{92.8} & 1.027 \\

& \textbf{Ours}
& \textbf{94.3} & \textbf{88.9} & \textbf{2.811}
& \textbf{97.6} & \textbf{91.1} & \textbf{2.686}
& \textbf{98.7} & 92.6 & \textbf{2.261} \\

\bottomrule

\end{tabular*}
\end{table*}

At 5\% retention, RA preserves significantly more answers than global top-$k$
on MMBench and POPE for all five backbones, and on GQA for all but LLaVA-1.5.
RCGD is significantly better than RA in 12 of 45 backbone--benchmark--budget
cells and significantly worse in 4, three of them on OneVision. The largest
gains are on Qwen2.5-VL at 5\%, where RCGD adds 5.5, 3.7, and 4.3 pp of
preservation on MMBench, POPE, and GQA.

Because DeFacto and the benchmarks draw on public image collections, we
repeated the analysis after removing every benchmark image that resembles a
DeFacto training image, which leaves 4,246 MMBench and 8,946 POPE questions.
On LLaVA-1.5 and both Qwen models, the 5\% gains of RA over top-$k$ change by
at most 0.1 pp.

\begin{table*}[!htbp]
\centering
\caption{\textbf{LLaVA-1.5-7B results.} Raw scores at 5\%, 11\%, and 22\% retention; Avg.\ rel.\ is the mean score relative to the full model. Baseline scores come from each method's official implementation, rescaled by the ratio of our full-model score to that of its own stack (Appendix~\ref{app:experimental-protocol}). \textcolor{wingreen}{\textbf{Green}} and \textcolor{secfg}{\textbf{amber}} mark the best and second-best pruned scores. Speed and selector time are measured on one L40S and shaded from \capkey{tblBlue}{black}{best} to \capkey{tblRed}{black}{worst} within each budget.}
\label{tab:ext-bench-llava}
\begin{threeparttable}
\setlength{\tabcolsep}{2.6pt}
\renewcommand{\arraystretch}{1.18}
\scriptsize
\begin{adjustbox}{max width=\textwidth}
\begin{tabular}{lccccccc;{2pt/2pt}ccc}
\toprule
\textbf{Method} & \textbf{MMB $\uparrow$} & \textbf{POPE F1 $\uparrow$} & \textbf{GQA $\uparrow$} & \textbf{MME $\uparrow$} & \makecell{\textbf{SQA-IMG}\\$\uparrow$} & \makecell{\textbf{TextVQA}\\$\uparrow$} & \makecell{\textbf{Avg. rel.}\\\textbf{(\%)} $\uparrow$} & \makecell{\textbf{FLOPs}\\\textbf{(T)} $\downarrow$} & \makecell{\textbf{E2E speed}\\\textbf{($\times$)} $\uparrow$} & \makecell{\textbf{Selector}\\\textbf{(ms)} $\downarrow$} \\
\midrule
\textbf{Full} & \score{\textbf{73.48}}{100.0} & \score{\textbf{84.62}}{100.0} & \score{\textbf{61.50}}{100.0} & \score{\textbf{1771.9}}{100.0} & \score{\textbf{65.74}}{100.0} & \score{\textbf{57.87}}{100.0} & \textbf{100.0} & 8.59 & 1.000 & -- \\
\midrule
\rowcolor{sectionbg}\multicolumn{11}{l}{\textbf{5\% retention} (29 of 576 visual tokens)} \\
Random & \score{66.39}{90.4} & \score{71.55}{84.6} & \score{53.00}{86.2} & \score{1390.3}{78.5} & \secondscore{67.28}{102.3} & \score{46.81}{80.9} & 87.1 & 1.17 & -- & -- \\
\mname{FastV}{ECCV'24} & \score{58.43}{79.5} & \score{30.82}{36.4} & \score{46.25}{75.2} & \score{1234.1}{69.6} & \score{65.44}{99.5} & \score{51.32}{88.7} & 74.8 & 2.92 & \tblPoor{1.245} & \tblMid{4.43} \\
\mname{VisionZip}{CVPR'25} & \score{67.03}{91.2} & \score{68.01}{80.4} & \score{49.50}{80.5} & \score{1428.1}{80.6} & \score{65.12}{99.1} & \score{52.85}{91.3} & 87.2 & 1.18 & \tblGood{1.392} & \tblGood{1.43} \\
\mname{DivPrune}{CVPR'25} & \score{68.73}{93.5} & \score{81.02}{95.7} & \score{55.88}{90.9} & \score{1523.1}{86.0} & \score{64.74}{98.5} & \score{53.00}{91.6} & 92.7 & 1.18 & \tblGood{1.371} & \tblGood{2.30} \\
\mname{CDPruner}{NeurIPS'25} & \score{70.09}{95.4} & \bestscore{86.43}{102.1} & \bestscore{57.73}{93.9} & \score{1531.9}{86.5} & \bestscore{67.48}{102.6} & \score{53.45}{92.4} & \cellcolor{winbg}\textbf{\textcolor{wingreen}{95.5}} & 1.19 & \tblPoor{1.156} & \tblPoor{15.84} \\
\mname{PruneSID}{ICLR'26} & \score{68.93}{93.8} & \score{79.26}{93.7} & \score{54.25}{88.2} & \score{1485.3}{83.8} & \score{66.29}{100.8} & \score{51.70}{89.3} & 91.6 & 1.18 & \tblPoor{0.994} & \tblPoor{28.37} \\
\mname{ZOO-Prune}{CVPR'26} & \score{69.60}{94.7} & \score{82.31}{97.3} & \score{55.88}{90.9} & \score{1506.1}{85.0} & \score{65.36}{99.4} & \bestscore{54.08}{93.5} & 93.5 & 4.27 & \tblWorst{0.585} & \tblWorst{97.05} \\
\mname{MMTok}{ICLR'26} & \score{69.68}{94.8} & \score{82.91}{98.0} & \score{54.73}{89.0} & \score{1533.9}{86.6} & \score{65.37}{99.4} & \score{53.52}{92.5} & 93.4 & 1.17 & \tblMid{1.353} & \tblMid{3.26} \\
\mname{SCOPE}{NeurIPS'25} & \secondscore{70.45}{95.9} & \score{79.85}{94.4} & \score{54.13}{88.0} & \score{1539.2}{86.9} & \score{65.46}{99.6} & \secondscore{53.92}{93.2} & 93.0 & 1.17 & \tblMid{1.261} & \tblPoor{6.18} \\
\cmidrule[0.6pt](lr){1-11}
Ansight top-$k$ & \score{67.29}{91.6} & \score{80.60}{95.2} & \score{55.75}{90.7} & \score{1448.2}{81.7} & \score{65.74}{100.0} & \score{52.16}{90.1} & 91.6 & 1.18 & \tblBest{1.394} & \tblBest{1.19} \\
Ansight + RA & \score{70.02}{95.3} & \score{82.50}{97.5} & \score{55.50}{90.2} & \secondscore{1561.5}{88.1} & \score{65.94}{100.3} & \score{51.73}{89.4} & 93.5 & 1.18 & \tblGood{1.385} & \tblGood{1.73} \\
\textbf{Ansight + RCGD} & \bestscore{70.52}{96.0} & \secondscore{84.78}{100.2} & \secondscore{57.12}{92.9} & \bestscore{1568.1}{88.5} & \score{66.68}{101.4} & \score{53.67}{92.8} & \cellcolor{secbg}\textbf{\textcolor{secfg}{95.3}} & 1.18 & \tblMid{1.367} & \tblMid{2.49} \\
\midrule
\rowcolor{sectionbg}\multicolumn{11}{l}{\textbf{11\% retention} (63 of 576 visual tokens)} \\
Random & \score{69.05}{94.0} & \score{78.31}{92.5} & \score{55.88}{90.9} & \score{1518.0}{85.7} & \secondscore{67.38}{102.5} & \score{49.18}{85.0} & 91.8 & 1.63 & -- & -- \\
\mname{FastV}{ECCV'24} & \score{68.78}{93.6} & \score{56.80}{67.1} & \score{52.12}{84.7} & \score{1498.6}{84.6} & \score{66.34}{100.9} & \score{55.33}{95.6} & 87.7 & 3.77 & \tblPoor{1.182} & \tblMid{4.39} \\
\mname{SparseVLM}{ICML'25} & \score{68.52}{93.2} & \score{75.91}{89.7} & \score{52.38}{85.2} & \score{1495.9}{84.4} & \score{64.12}{97.5} & \score{52.81}{91.3} & 90.2 & 1.93 & \tblMid{1.225} & \tblPoor{6.97} \\
\mname{VisionZip}{CVPR'25} & \score{70.38}{95.8} & \score{76.13}{90.0} & \score{54.87}{89.2} & \score{1557.8}{87.9} & \score{65.36}{99.4} & \score{55.92}{96.6} & 93.2 & 1.63 & \tblBest{1.347} & \tblGood{1.39} \\
\mname{DivPrune}{CVPR'25} & \score{70.54}{96.0} & \score{84.53}{99.9} & \score{56.25}{91.5} & \secondscore{1629.2}{91.9} & \score{65.36}{99.4} & \score{55.56}{96.0} & 95.8 & 1.63 & \tblMid{1.290} & \tblMid{4.65} \\
\mname{CDPruner}{NeurIPS'25} & \score{70.90}{96.5} & \bestscore{86.85}{102.6} & \bestscore{58.74}{95.5} & \score{1565.1}{88.3} & \score{67.03}{102.0} & \score{55.63}{96.1} & \cellcolor{winbg}\textbf{\textcolor{wingreen}{96.8}} & 1.64 & \tblPoor{1.008} & \tblPoor{25.74} \\
\mname{PruneSID}{ICLR'26} & \score{70.94}{96.5} & \score{84.49}{99.8} & \score{56.38}{91.7} & \bestscore{1640.6}{92.6} & \bestscore{67.97}{103.4} & \score{54.51}{94.2} & 96.4 & 1.63 & \tblPoor{0.938} & \tblPoor{33.27} \\
\mname{ZOO-Prune}{CVPR'26} & \score{71.12}{96.8} & \score{85.33}{100.8} & \score{57.25}{93.1} & \score{1589.1}{89.7} & \score{65.27}{99.3} & \secondscore{56.27}{97.2} & 96.1 & 4.72 & \tblWorst{0.564} & \tblWorst{101.13} \\
\mname{MMTok}{ICLR'26} & \score{71.16}{96.8} & \score{84.80}{100.2} & \score{57.16}{92.9} & \score{1577.1}{89.0} & \score{65.09}{99.0} & \score{55.31}{95.6} & 95.6 & 1.63 & \tblMid{1.276} & \tblMid{5.48} \\
\mname{SCOPE}{NeurIPS'25} & \bestscore{71.98}{98.0} & \score{83.56}{98.7} & \score{56.19}{91.4} & \score{1607.9}{90.7} & \score{64.71}{98.4} & \score{56.17}{97.1} & 95.7 & 1.63 & \tblPoor{1.135} & \tblPoor{12.52} \\
\cmidrule[0.6pt](lr){1-11}
Ansight top-$k$ & \secondscore{71.19}{96.9} & \score{83.97}{99.2} & \secondscore{58.00}{94.3} & \score{1587.4}{89.6} & \score{66.09}{100.5} & \score{55.39}{95.7} & 96.0 & 1.63 & \tblBest{1.347} & \tblBest{1.19} \\
Ansight + RA & \score{71.17}{96.9} & \score{84.89}{100.3} & \score{56.88}{92.5} & \score{1615.7}{91.2} & \score{66.34}{100.9} & \score{55.28}{95.5} & 96.2 & 1.63 & \tblGood{1.338} & \tblGood{1.70} \\
\textbf{Ansight + RCGD} & \score{70.85}{96.4} & \secondscore{86.68}{102.4} & \score{57.50}{93.5} & \score{1584.8}{89.4} & \score{66.48}{101.1} & \bestscore{56.39}{97.5} & \cellcolor{secbg}\textbf{\textcolor{secfg}{96.7}} & 1.64 & \tblGood{1.319} & \tblGood{2.79} \\
\midrule
\rowcolor{sectionbg}\multicolumn{11}{l}{\textbf{22\% retention} (127 of 576 visual tokens)} \\
Random & \score{71.17}{96.9} & \score{81.95}{96.8} & \score{58.13}{94.5} & \score{1594.6}{90.0} & \bestscore{68.07}{103.5} & \score{51.52}{89.0} & 95.1 & 2.48 & -- & -- \\
\mname{FastV}{ECCV'24} & \score{71.82}{97.7} & \score{73.52}{86.9} & \score{57.38}{93.3} & \secondscore{1685.9}{95.1} & \score{66.19}{100.7} & \score{56.81}{98.2} & 95.3 & 5.37 & \tblPoor{1.103} & \tblMid{4.39} \\
\mname{SparseVLM}{ICML'25} & \secondscore{72.77}{99.0} & \score{83.68}{98.9} & \score{59.13}{96.1} & \bestscore{1697.3}{95.8} & \score{65.17}{99.1} & \score{56.74}{98.1} & 97.8 & 2.79 & \tblMid{1.179} & \tblMid{6.93} \\
\mname{VisionZip}{CVPR'25} & \score{72.01}{98.0} & \score{81.65}{96.5} & \score{57.12}{92.9} & \score{1660.3}{93.7} & \score{65.41}{99.5} & \score{56.94}{98.4} & 96.5 & 2.49 & \tblGood{1.286} & \tblGood{1.41} \\
\mname{DivPrune}{CVPR'25} & \score{71.59}{97.4} & \score{85.69}{101.3} & \score{59.13}{96.1} & \score{1645.3}{92.9} & \score{65.69}{99.9} & \score{56.51}{97.7} & 97.5 & 2.48 & \tblMid{1.169} & \tblMid{9.15} \\
\mname{CDPruner}{NeurIPS'25} & \score{71.92}{97.9} & \bestscore{86.96}{102.8} & \secondscore{59.86}{97.3} & \score{1620.6}{91.5} & \score{66.58}{101.3} & \score{56.88}{98.3} & \cellcolor{secbg}\textbf{\textcolor{secfg}{98.2}} & 2.50 & \tblPoor{0.821} & \tblPoor{44.72} \\
\mname{PruneSID}{ICLR'26} & \score{72.03}{98.0} & \score{84.32}{99.6} & \score{58.50}{95.1} & \score{1672.3}{94.4} & \score{65.59}{99.8} & \score{54.49}{94.2} & 96.8 & 2.48 & \tblPoor{0.817} & \tblPoor{40.11} \\
\mname{ZOO-Prune}{CVPR'26} & \score{72.24}{98.3} & \score{86.00}{101.6} & \bestscore{60.38}{98.2} & \score{1640.3}{92.6} & \score{65.93}{100.3} & \score{56.43}{97.5} & 98.1 & 5.58 & \tblWorst{0.524} & \tblWorst{109.46} \\
\mname{MMTok}{ICLR'26} & \score{72.58}{98.8} & \score{85.51}{101.1} & \score{59.20}{96.3} & \score{1647.3}{93.0} & \score{65.51}{99.6} & \score{56.66}{97.9} & 97.8 & 2.48 & \tblMid{1.163} & \tblPoor{9.73} \\
\mname{SCOPE}{NeurIPS'25} & \bestscore{72.84}{99.1} & \score{85.02}{100.5} & \score{59.08}{96.1} & \score{1672.1}{94.4} & \score{64.94}{98.8} & \bestscore{57.29}{99.0} & 98.0 & 2.48 & \tblPoor{0.964} & \tblPoor{24.67} \\
\cmidrule[0.6pt](lr){1-11}
Ansight top-$k$ & \score{72.03}{98.0} & \score{85.22}{100.7} & \score{57.63}{93.7} & \score{1669.9}{94.2} & \score{65.64}{99.8} & \score{56.89}{98.3} & 97.5 & 2.49 & \tblBest{1.291} & \tblBest{1.20} \\
Ansight + RA & \score{71.91}{97.9} & \score{85.64}{101.2} & \score{58.13}{94.5} & \score{1678.3}{94.7} & \score{65.89}{100.2} & \score{56.67}{97.9} & 97.7 & 2.49 & \tblGood{1.281} & \tblGood{1.71} \\
\textbf{Ansight + RCGD} & \score{71.84}{97.8} & \secondscore{86.58}{102.3} & \score{59.00}{95.9} & \score{1651.5}{93.2} & \secondscore{67.13}{102.1} & \secondscore{57.15}{98.8} & \cellcolor{winbg}\textbf{\textcolor{wingreen}{98.3}} & 2.49 & \tblGood{1.256} & \tblGood{3.25} \\
\bottomrule
\end{tabular}
\end{adjustbox}
\end{threeparttable}
\end{table*}

\begin{table*}[!htbp]
\centering
\caption{\textbf{Qwen3-VL-2B results}, in the format of Table~\ref{tab:ext-bench-llava}. All baselines are our ports, and SparseVLM has no 5\% schedule.}
\label{tab:backbone-qwen3}
\begin{threeparttable}
\setlength{\tabcolsep}{2.6pt}
\renewcommand{\arraystretch}{1.18}
\scriptsize
\begin{adjustbox}{max width=\textwidth}
\begin{tabular}{lccccccc;{2pt/2pt}ccc}
\toprule
\textbf{Method} & \textbf{MMB $\uparrow$} & \textbf{POPE F1 $\uparrow$} & \textbf{GQA $\uparrow$} & \textbf{MME $\uparrow$} & \makecell{\textbf{SQA-IMG}\\$\uparrow$} & \makecell{\textbf{TextVQA}\\$\uparrow$} & \makecell{\textbf{Avg. rel.}\\\textbf{(\%)} $\uparrow$} & \makecell{\textbf{FLOPs}\\\textbf{(T)} $\downarrow$} & \makecell{\textbf{E2E speed}\\\textbf{($\times$)} $\uparrow$} & \makecell{\textbf{Selector}\\\textbf{(ms)} $\downarrow$} \\
\midrule
\textbf{Full} & \score{\textbf{85.15}}{100.0} & \score{\textbf{89.13}}{100.0} & \score{\textbf{64.00}}{100.0} & \score{\textbf{1987.4}}{100.0} & \score{\textbf{87.11}}{100.0} & \score{\textbf{77.65}}{100.0} & \textbf{100.0} & 1.79 & 1.000 & -- \\
\midrule
\rowcolor{sectionbg}\multicolumn{11}{l}{\textbf{5\% retention} (median 13 of 260 visual tokens)} \\
Random & \score{67.50}{79.3} & \score{63.76}{71.5} & \score{45.75}{71.5} & \score{1463.3}{73.6} & \score{74.22}{85.2} & \score{42.86}{55.2} & 72.7 & 0.92 & -- & -- \\
\mname{FastV}{ECCV'24} & \score{46.50}{54.6} & \score{11.28}{12.7} & \score{38.88}{60.8} & \score{1110.5}{55.9} & \score{69.91}{80.3} & \score{37.71}{48.6} & 52.1 & 1.16 & \tblGood{0.984} & \tblMid{4.45} \\
\mname{SparseVLM}{ICML'25} & -- & -- & -- & -- & -- & -- & -- & -- & -- & -- \\
\mname{DivPrune}{CVPR'25} & \score{71.89}{84.4} & \score{70.32}{78.9} & \score{49.62}{77.5} & \score{1621.7}{81.6} & \score{79.38}{91.1} & \score{56.67}{73.0} & 81.1 & 0.92 & \tblBest{0.992} & \tblBest{1.34} \\
\mname{CDPruner}{NeurIPS'25} & \score{64.91}{76.2} & \score{45.29}{50.8} & \score{42.12}{65.8} & \score{1402.1}{70.6} & \score{74.96}{86.1} & \score{45.43}{58.5} & 68.0 & 0.95 & \tblPoor{0.743} & \tblPoor{35.52} \\
\mname{ZOO-Prune}{CVPR'26} & \score{74.17}{87.1} & \score{79.10}{88.7} & \score{51.12}{79.9} & \score{1620.0}{81.5} & \score{79.92}{91.7} & \score{52.10}{67.1} & 82.7 & 2.60 & \tblWorst{0.680} & \tblWorst{50.26} \\
\mname{MMTok}{ICLR'26} & \score{72.60}{85.3} & \score{77.20}{86.6} & \score{51.63}{80.7} & \score{1587.0}{79.9} & \score{78.58}{90.2} & \score{52.76}{67.9} & 81.8 & 0.92 & \tblMid{0.977} & \tblGood{3.02} \\
\mname{SCOPE}{NeurIPS'25} & \score{69.85}{82.0} & \score{64.25}{72.1} & \score{46.75}{73.0} & \score{1528.6}{76.9} & \score{76.05}{87.3} & \score{52.40}{67.5} & 76.5 & 0.93 & \tblPoor{0.962} & \tblPoor{4.57} \\
\mname{VisionZip}{CVPR'25} & \score{60.98}{71.6} & \score{42.64}{47.8} & \score{44.50}{69.5} & \score{1387.3}{69.8} & \score{72.73}{83.5} & \score{41.00}{52.8} & 65.8 & 0.93 & \tblMid{0.976} & \tblMid{3.13} \\
\cmidrule[0.6pt](lr){1-11}
Ansight top-$k$ & \score{73.62}{86.5} & \score{75.62}{84.8} & \score{52.00}{81.3} & \score{1603.0}{80.7} & \bestscore{80.42}{92.3} & \bestscore{62.65}{80.7} & 84.4 & 0.93 & \tblGood{0.987} & \tblGood{1.98} \\
Ansight + RA & \bestscore{76.09}{89.4} & \secondscore{80.68}{90.5} & \bestscore{54.62}{85.3} & \secondscore{1690.1}{85.0} & \score{79.77}{91.6} & \score{59.89}{77.1} & \cellcolor{secbg}\textbf{\textcolor{secfg}{86.5}} & 0.93 & \tblGood{0.983} & \tblGood{2.50} \\
\textbf{Ansight + RCGD} & \secondscore{75.38}{88.5} & \bestscore{84.23}{94.5} & \secondscore{54.25}{84.8} & \bestscore{1760.7}{88.6} & \secondscore{80.17}{92.0} & \secondscore{62.15}{80.0} & \cellcolor{winbg}\textbf{\textcolor{wingreen}{88.1}} & 0.93 & \tblMid{0.978} & \tblMid{3.07} \\
\midrule
\rowcolor{sectionbg}\multicolumn{11}{l}{\textbf{11\% retention} (median 29 of 260)} \\
Random & \score{75.49}{88.7} & \score{75.25}{84.4} & \score{51.12}{79.9} & \score{1584.9}{79.7} & \score{77.39}{88.8} & \score{50.75}{65.4} & 81.2 & 0.98 & -- & -- \\
\mname{FastV}{ECCV'24} & \score{60.78}{71.4} & \score{47.59}{53.4} & \score{42.88}{67.0} & \score{1336.2}{67.2} & \score{71.19}{81.7} & \score{51.28}{66.0} & 67.8 & 1.27 & \tblGood{0.986} & \tblMid{4.14} \\
\mname{SparseVLM}{ICML'25} & \score{78.15}{91.8} & \score{86.45}{97.0} & \score{56.00}{87.5} & \score{1687.8}{84.9} & \score{81.31}{93.3} & \score{59.30}{76.4} & 88.5 & 1.01 & \tblPoor{0.922} & \tblPoor{7.82} \\
\mname{DivPrune}{CVPR'25} & \score{78.79}{92.5} & \score{84.18}{94.4} & \score{53.87}{84.2} & \score{1797.0}{90.4} & \score{81.85}{94.0} & \score{65.86}{84.8} & 90.1 & 0.98 & \tblGood{0.982} & \tblGood{2.42} \\
\mname{CDPruner}{NeurIPS'25} & \score{73.97}{86.9} & \score{59.98}{67.3} & \score{46.62}{72.8} & \score{1600.8}{80.5} & \score{78.04}{89.6} & \score{54.03}{69.6} & 77.8 & 1.01 & \tblPoor{0.738} & \tblPoor{35.13} \\
\mname{ZOO-Prune}{CVPR'26} & \score{80.25}{94.2} & \secondscore{87.13}{97.8} & \score{56.38}{88.1} & \score{1807.4}{90.9} & \bestscore{83.69}{96.1} & \score{63.54}{81.8} & 91.5 & 2.66 & \tblWorst{0.654} & \tblWorst{54.13} \\
\mname{MMTok}{ICLR'26} & \score{78.68}{92.4} & \score{84.45}{94.7} & \score{56.38}{88.1} & \score{1808.8}{91.0} & \score{80.07}{91.9} & \score{64.39}{82.9} & 90.2 & 0.98 & \tblMid{0.967} & \tblMid{4.12} \\
\mname{SCOPE}{NeurIPS'25} & \score{78.10}{91.7} & \score{80.18}{90.0} & \score{54.87}{85.7} & \score{1744.6}{87.8} & \score{80.71}{92.7} & \score{64.07}{82.5} & 88.4 & 0.99 & \tblPoor{0.937} & \tblPoor{7.53} \\
\mname{VisionZip}{CVPR'25} & \score{72.42}{85.0} & \score{67.79}{76.1} & \score{52.13}{81.5} & \score{1527.4}{76.9} & \score{76.65}{88.0} & \score{46.82}{60.3} & 77.9 & 0.99 & \tblMid{0.978} & \tblMid{2.82} \\
\cmidrule[0.6pt](lr){1-11}
Ansight top-$k$ & \score{80.02}{94.0} & \score{86.58}{97.1} & \score{56.62}{88.5} & \score{1805.6}{90.9} & \secondscore{82.94}{95.2} & \secondscore{70.79}{91.2} & 92.8 & 0.98 & \tblBest{0.990} & \tblBest{1.69} \\
Ansight + RA & \secondscore{80.90}{95.0} & \score{86.90}{97.5} & \bestscore{58.13}{90.8} & \secondscore{1866.0}{93.9} & \secondscore{82.94}{95.2} & \score{69.44}{89.4} & \cellcolor{secbg}\textbf{\textcolor{secfg}{93.6}} & 0.98 & \tblGood{0.986} & \tblGood{2.16} \\
\textbf{Ansight + RCGD} & \bestscore{81.27}{95.4} & \bestscore{87.98}{98.7} & \secondscore{57.38}{89.7} & \bestscore{1883.9}{94.8} & \score{82.60}{94.8} & \bestscore{71.09}{91.5} & \cellcolor{winbg}\textbf{\textcolor{wingreen}{94.2}} & 0.98 & \tblMid{0.978} & \tblGood{2.77} \\
\midrule
\rowcolor{sectionbg}\multicolumn{11}{l}{\textbf{22\% retention} (median 57 of 260)} \\
Random & \score{80.30}{94.3} & \score{82.64}{92.7} & \score{57.38}{89.7} & \score{1746.9}{87.9} & \score{80.96}{92.9} & \score{59.95}{77.2} & 89.1 & 1.08 & -- & -- \\
\mname{FastV}{ECCV'24} & \score{72.77}{85.5} & \score{73.16}{82.1} & \score{51.12}{79.9} & \score{1532.4}{77.1} & \score{75.01}{86.1} & \score{67.84}{87.4} & 83.0 & 1.45 & \tblGood{0.988} & \tblMid{4.13} \\
\mname{SparseVLM}{ICML'25} & \score{82.28}{96.6} & \bestscore{89.12}{100.0} & \secondscore{61.50}{96.1} & \score{1897.8}{95.5} & \score{83.44}{95.8} & \score{70.56}{90.9} & 95.8 & 1.11 & \tblPoor{0.920} & \tblPoor{7.94} \\
\mname{DivPrune}{CVPR'25} & \bestscore{83.32}{97.9} & \score{88.10}{98.8} & \score{59.00}{92.2} & \score{1894.9}{95.3} & \score{84.38}{96.9} & \score{71.25}{91.8} & 95.5 & 1.08 & \tblMid{0.965} & \tblMid{4.51} \\
\mname{CDPruner}{NeurIPS'25} & \score{78.98}{92.8} & \score{72.48}{81.3} & \score{50.50}{78.9} & \score{1727.2}{86.9} & \score{81.51}{93.6} & \score{62.93}{81.0} & 85.7 & 1.11 & \tblPoor{0.729} & \tblPoor{37.14} \\
\mname{ZOO-Prune}{CVPR'26} & \score{83.02}{97.5} & \score{88.91}{99.8} & \bestscore{61.88}{96.7} & \score{1864.3}{93.8} & \secondscore{85.18}{97.8} & \score{71.29}{91.8} & 96.2 & 2.75 & \tblWorst{0.638} & \tblWorst{57.92} \\
\mname{MMTok}{ICLR'26} & \score{82.03}{96.3} & \score{86.91}{97.5} & \score{58.63}{91.6} & \score{1866.2}{93.9} & \score{84.23}{96.7} & \score{70.20}{90.4} & 94.4 & 1.08 & \tblMid{0.947} & \tblMid{6.43} \\
\mname{SCOPE}{NeurIPS'25} & \score{81.94}{96.2} & \score{86.39}{96.9} & \score{60.50}{94.5} & \score{1899.1}{95.6} & \score{84.28}{96.8} & \score{71.65}{92.3} & 95.4 & 1.09 & \tblPoor{0.890} & \tblPoor{13.15} \\
\mname{VisionZip}{CVPR'25} & \score{78.31}{92.0} & \score{82.89}{93.0} & \score{57.75}{90.2} & \score{1735.5}{87.3} & \score{81.76}{93.9} & \score{60.52}{77.9} & 89.1 & 1.09 & \tblGood{0.980} & \tblGood{2.82} \\
\cmidrule[0.6pt](lr){1-11}
Ansight top-$k$ & \score{82.93}{97.4} & \score{88.90}{99.7} & \score{60.38}{94.3} & \score{1945.1}{97.9} & \score{84.18}{96.6} & \secondscore{75.30}{97.0} & 97.2 & 1.08 & \tblBest{0.990} & \tblBest{1.69} \\
Ansight + RA & \score{83.02}{97.5} & \score{88.73}{99.6} & \score{60.75}{94.9} & \bestscore{1973.2}{99.3} & \bestscore{85.28}{97.9} & \score{75.01}{96.6} & \cellcolor{secbg}\textbf{\textcolor{secfg}{97.6}} & 1.08 & \tblGood{0.986} & \tblGood{2.16} \\
\textbf{Ansight + RCGD} & \secondscore{83.25}{97.8} & \secondscore{89.02}{99.9} & \bestscore{61.88}{96.7} & \secondscore{1958.7}{98.6} & \score{84.88}{97.4} & \bestscore{75.58}{97.3} & \cellcolor{winbg}\textbf{\textcolor{wingreen}{97.9}} & 1.08 & \tblMid{0.978} & \tblGood{2.97} \\
\bottomrule
\end{tabular}
\end{adjustbox}
\end{threeparttable}
\end{table*}

\begin{table*}[!htbp]
\centering
\caption{\textbf{Qwen2.5-VL-7B results}, in the format of Table~\ref{tab:ext-bench-llava}. MMTok and VisionZip use their released Qwen2.5-VL code, and the other baselines are our ports. SparseVLM has no 5\% schedule.}
\label{tab:backbone-qwen25}
\begin{threeparttable}
\setlength{\tabcolsep}{2.6pt}
\renewcommand{\arraystretch}{1.18}
\scriptsize
\begin{adjustbox}{max width=\textwidth}
\begin{tabular}{lccccccc;{2pt/2pt}ccc}
\toprule
\textbf{Method} & \textbf{MMB $\uparrow$} & \textbf{POPE F1 $\uparrow$} & \textbf{GQA $\uparrow$} & \textbf{MME $\uparrow$} & \makecell{\textbf{SQA-IMG}\\$\uparrow$} & \makecell{\textbf{TextVQA}\\$\uparrow$} & \makecell{\textbf{Avg. rel.}\\\textbf{(\%)} $\uparrow$} & \makecell{\textbf{FLOPs}\\\textbf{(T)} $\downarrow$} & \makecell{\textbf{E2E speed}\\\textbf{($\times$)} $\uparrow$} & \makecell{\textbf{Selector}\\\textbf{(ms)} $\downarrow$} \\
\midrule
\textbf{Full} & \score{\textbf{87.53}}{100.0} & \score{\textbf{86.43}}{100.0} & \score{\textbf{61.50}}{100.0} & \score{\textbf{2316.4}}{100.0} & \score{\textbf{88.45}}{100.0} & \score{\textbf{78.34}}{100.0} & \textbf{100.0} & 7.28 & 1.000 & -- \\
\midrule
\rowcolor{sectionbg}\multicolumn{11}{l}{\textbf{5\% retention} (median 17 of 345 visual tokens)} \\
Random & \score{75.47}{86.2} & \score{67.09}{77.6} & \score{50.75}{82.5} & \score{1721.8}{74.3} & \score{75.90}{85.8} & \score{49.54}{63.2} & 78.3 & 2.59 & -- & -- \\
\mname{FastV}{ECCV'24} & \score{54.59}{62.4} & \score{35.02}{40.5} & \score{43.50}{70.7} & \score{1357.3}{58.6} & \score{74.27}{84.0} & \score{60.21}{76.9} & 65.5 & 3.98 & \tblPoor{1.011} & \tblMid{4.29} \\
\mname{SparseVLM}{ICML'25} & -- & -- & -- & -- & -- & -- & -- & -- & -- & -- \\
\mname{DivPrune}{CVPR'25} & \score{74.96}{85.6} & \score{70.11}{81.1} & \score{50.50}{82.1} & \secondscore{1765.6}{76.2} & \score{78.24}{88.5} & \score{56.55}{72.2} & 81.0 & 2.59 & \tblBest{1.070} & \tblBest{1.46} \\
\mname{CDPruner}{NeurIPS'25} & \score{72.56}{82.9} & \score{63.45}{73.4} & \score{44.88}{73.0} & \score{1619.1}{69.9} & \score{76.20}{86.2} & \score{49.05}{62.6} & 74.7 & 2.70 & \tblPoor{0.822} & \tblPoor{36.54} \\
\mname{ZOO-Prune}{CVPR'26} & \score{74.01}{84.6} & \bestscore{75.08}{86.9} & \bestscore{55.38}{90.0} & \score{1727.5}{74.6} & \score{78.88}{89.2} & \score{47.40}{60.5} & 81.0 & 6.53 & \tblWorst{0.546} & \tblWorst{124.33} \\
\mname{MMTok}{ICLR'26} & \secondscore{75.58}{86.3} & \score{68.56}{79.3} & \score{50.38}{81.9} & \score{1693.3}{73.1} & \score{78.04}{88.2} & \score{58.24}{74.3} & 80.5 & 2.59 & \tblMid{1.054} & \tblMid{3.38} \\
\mname{SCOPE}{NeurIPS'25} & \score{73.71}{84.2} & \score{72.67}{84.1} & \score{52.25}{85.0} & \score{1676.7}{72.4} & \score{80.22}{90.7} & \score{56.22}{71.8} & 81.3 & 2.61 & \tblMid{1.036} & \tblPoor{5.38} \\
\mname{VisionZip}{CVPR'25} & \score{73.69}{84.2} & \score{69.46}{80.4} & \score{50.43}{82.0} & \score{1623.7}{70.1} & \score{78.33}{88.6} & \score{55.68}{71.1} & 79.4 & 2.61 & \tblGood{1.062} & \tblGood{2.34} \\
\cmidrule[0.6pt](lr){1-11}
Ansight top-$k$ & \score{69.21}{79.1} & \score{57.37}{66.4} & \score{48.00}{78.0} & \score{1461.0}{63.1} & \score{79.67}{90.1} & \bestscore{64.27}{82.0} & 76.4 & 2.59 & \tblGood{1.067} & \tblGood{1.72} \\
Ansight + RA & \score{73.30}{83.7} & \score{69.02}{79.9} & \score{52.75}{85.8} & \score{1690.2}{73.0} & \secondscore{80.32}{90.8} & \score{61.55}{78.6} & \cellcolor{secbg}\textbf{\textcolor{secfg}{82.0}} & 2.59 & \tblGood{1.063} & \tblGood{2.19} \\
\textbf{Ansight + RCGD} & \bestscore{77.80}{88.9} & \secondscore{74.60}{86.3} & \secondscore{53.87}{87.6} & \bestscore{1845.7}{79.7} & \bestscore{81.16}{91.8} & \secondscore{63.33}{80.8} & \cellcolor{winbg}\textbf{\textcolor{wingreen}{85.8}} & 2.59 & \tblMid{1.059} & \tblMid{2.72} \\
\midrule
\rowcolor{sectionbg}\multicolumn{11}{l}{\textbf{11\% retention} (median 38 of 345)} \\
Random & \score{80.69}{92.2} & \score{75.22}{87.0} & \score{52.88}{86.0} & \score{1926.0}{83.1} & \score{80.52}{91.0} & \score{57.25}{73.1} & 85.4 & 2.89 & -- & -- \\
\mname{FastV}{ECCV'24} & \score{67.06}{76.6} & \score{70.02}{81.0} & \score{50.62}{82.3} & \score{1712.0}{73.9} & \score{78.38}{88.6} & \secondscore{72.54}{92.6} & 82.5 & 4.54 & \tblMid{1.015} & \tblMid{4.28} \\
\mname{SparseVLM}{ICML'25} & \score{76.00}{86.8} & \score{64.72}{74.9} & \score{45.88}{74.6} & \score{1810.3}{78.2} & \score{79.42}{89.8} & \score{69.02}{88.1} & 82.1 & 3.10 & \tblPoor{1.014} & \tblPoor{7.39} \\
\mname{DivPrune}{CVPR'25} & \secondscore{80.71}{92.2} & \score{79.16}{91.6} & \score{55.50}{90.2} & \score{1928.9}{83.3} & \score{82.20}{92.9} & \score{66.00}{84.2} & 89.1 & 2.89 & \tblMid{1.060} & \tblMid{2.96} \\
\mname{CDPruner}{NeurIPS'25} & \score{79.81}{91.2} & \score{73.20}{84.7} & \score{52.00}{84.6} & \score{1841.5}{79.5} & \score{78.63}{88.9} & \score{57.84}{73.8} & 83.8 & 3.00 & \tblPoor{0.817} & \tblPoor{38.04} \\
\mname{ZOO-Prune}{CVPR'26} & \score{79.88}{91.3} & \bestscore{82.03}{94.9} & \secondscore{58.25}{94.7} & \score{1832.3}{79.1} & \score{82.60}{93.4} & \score{53.96}{68.9} & 87.0 & 6.82 & \tblWorst{0.540} & \tblWorst{128.42} \\
\mname{MMTok}{ICLR'26} & \score{80.27}{91.7} & \score{78.84}{91.2} & \score{57.88}{94.1} & \secondscore{1933.0}{83.5} & \score{80.96}{91.5} & \score{66.11}{84.4} & 89.4 & 2.89 & \tblMid{1.044} & \tblMid{4.99} \\
\mname{SCOPE}{NeurIPS'25} & \score{79.70}{91.1} & \secondscore{81.61}{94.4} & \score{57.00}{92.7} & \score{1867.0}{80.6} & \bestscore{83.74}{94.7} & \score{69.12}{88.2} & \cellcolor{secbg}\textbf{\textcolor{secfg}{90.3}} & 2.91 & \tblPoor{1.009} & \tblPoor{9.44} \\
\mname{VisionZip}{CVPR'25} & \score{80.15}{91.6} & \score{79.24}{91.7} & \score{57.74}{93.9} & \score{1769.6}{76.4} & \secondscore{83.39}{94.3} & \score{66.11}{84.4} & 88.7 & 2.91 & \tblGood{1.065} & \tblGood{2.33} \\
\cmidrule[0.6pt](lr){1-11}
Ansight top-$k$ & \score{77.80}{88.9} & \score{76.80}{88.9} & \score{54.75}{89.0} & \score{1811.1}{78.2} & \score{82.80}{93.6} & \bestscore{73.07}{93.3} & 88.6 & 2.89 & \tblBest{1.072} & \tblBest{1.67} \\
Ansight + RA & \score{79.30}{90.6} & \score{78.00}{90.2} & \score{55.75}{90.7} & \score{1881.6}{81.2} & \score{82.55}{93.3} & \score{70.29}{89.7} & 89.3 & 2.89 & \tblGood{1.067} & \tblGood{2.14} \\
\textbf{Ansight + RCGD} & \bestscore{82.56}{94.3} & \score{80.94}{93.6} & \bestscore{58.88}{95.7} & \bestscore{1977.0}{85.3} & \score{83.24}{94.1} & \score{71.55}{91.3} & \cellcolor{winbg}\textbf{\textcolor{wingreen}{92.4}} & 2.89 & \tblGood{1.061} & \tblGood{2.87} \\
\midrule
\rowcolor{sectionbg}\multicolumn{11}{l}{\textbf{22\% retention} (median 76 of 345)} \\
Random & \score{83.39}{95.3} & \score{81.01}{93.7} & \score{58.00}{94.3} & \score{2060.6}{89.0} & \score{82.99}{93.8} & \score{66.67}{85.1} & 91.9 & 3.43 & -- & -- \\
\mname{FastV}{ECCV'24} & \score{81.22}{92.8} & \score{80.16}{92.7} & \score{57.38}{93.3} & \score{2030.8}{87.7} & \score{83.34}{94.2} & \bestscore{76.60}{97.8} & 93.1 & 5.55 & \tblMid{1.008} & \tblMid{4.29} \\
\mname{SparseVLM}{ICML'25} & \score{84.52}{96.6} & \score{79.60}{92.1} & \score{55.00}{89.4} & \score{2099.0}{90.6} & \score{82.25}{93.0} & \score{75.26}{96.1} & 93.0 & 3.66 & \tblPoor{1.006} & \tblMid{7.47} \\
\mname{DivPrune}{CVPR'25} & \score{84.01}{96.0} & \score{83.55}{96.7} & \score{60.25}{98.0} & \score{2067.7}{89.3} & \score{83.29}{94.2} & \score{72.08}{92.0} & 94.3 & 3.43 & \tblMid{1.035} & \tblMid{5.65} \\
\mname{CDPruner}{NeurIPS'25} & \score{83.07}{94.9} & \score{78.80}{91.2} & \score{55.12}{89.6} & \score{2082.7}{89.9} & \score{81.31}{91.9} & \score{65.00}{83.0} & 90.1 & 3.54 & \tblPoor{0.804} & \tblPoor{40.56} \\
\mname{ZOO-Prune}{CVPR'26} & \score{82.79}{94.6} & \bestscore{84.84}{98.2} & \score{60.00}{97.6} & \score{1932.2}{83.4} & \score{84.38}{95.4} & \score{60.80}{77.6} & 91.1 & 7.36 & \tblWorst{0.531} & \tblWorst{133.05} \\
\mname{MMTok}{ICLR'26} & \secondscore{84.57}{96.6} & \score{83.85}{97.0} & \secondscore{60.50}{98.4} & \score{2096.3}{90.5} & \score{83.14}{94.0} & \score{72.08}{92.0} & 94.8 & 3.43 & \tblMid{1.018} & \tblPoor{7.98} \\
\mname{SCOPE}{NeurIPS'25} & \score{83.85}{95.8} & \secondscore{84.31}{97.5} & \bestscore{61.25}{99.6} & \secondscore{2104.7}{90.9} & \score{84.33}{95.3} & \score{75.39}{96.2} & \cellcolor{secbg}\textbf{\textcolor{secfg}{95.9}} & 3.45 & \tblPoor{0.954} & \tblPoor{16.83} \\
\mname{VisionZip}{CVPR'25} & \score{83.64}{95.6} & \score{83.77}{96.9} & \score{59.50}{96.7} & \score{2026.8}{87.5} & \score{83.74}{94.7} & \score{72.98}{93.2} & 94.1 & 3.45 & \tblGood{1.061} & \tblGood{2.33} \\
\cmidrule[0.6pt](lr){1-11}
Ansight top-$k$ & \score{83.23}{95.1} & \score{82.79}{95.8} & \score{57.38}{93.3} & \score{2005.6}{86.6} & \bestscore{85.77}{97.0} & \secondscore{76.35}{97.5} & 94.2 & 3.43 & \tblBest{1.067} & \tblBest{1.67} \\
Ansight + RA & \secondscore{84.57}{96.6} & \score{82.89}{95.9} & \score{58.25}{94.7} & \score{2017.5}{87.1} & \score{85.18}{96.3} & \score{75.43}{96.3} & 94.5 & 3.43 & \tblGood{1.063} & \tblGood{2.14} \\
\textbf{Ansight + RCGD} & \bestscore{85.33}{97.5} & \score{83.89}{97.1} & \score{59.75}{97.2} & \bestscore{2143.4}{92.5} & \secondscore{85.72}{96.9} & \score{75.73}{96.7} & \cellcolor{winbg}\textbf{\textcolor{wingreen}{96.3}} & 3.43 & \tblGood{1.055} & \tblGood{3.11} \\
\bottomrule
\end{tabular}
\end{adjustbox}
\end{threeparttable}
\end{table*}

\begin{table*}[!htbp]
\centering
\caption{\textbf{LLaVA-NeXT-7B results}, in the format of Table~\ref{tab:ext-bench-llava}. All baselines are our ports. Table~\ref{tab:released-code} compares with the released code of each baseline.}
\label{tab:backbone-llava-next}
\begin{threeparttable}
\setlength{\tabcolsep}{2.6pt}
\renewcommand{\arraystretch}{1.18}
\scriptsize
\begin{adjustbox}{max width=\textwidth}
\begin{tabular}{lccccccc;{2pt/2pt}ccc}
\toprule
\textbf{Method} & \textbf{MMB $\uparrow$} & \textbf{POPE F1 $\uparrow$} & \textbf{GQA $\uparrow$} & \textbf{MME $\uparrow$} & \makecell{\textbf{SQA-IMG}\\$\uparrow$} & \makecell{\textbf{TextVQA}\\$\uparrow$} & \makecell{\textbf{Avg. rel.}\\\textbf{(\%)} $\uparrow$} & \makecell{\textbf{FLOPs}\\\textbf{(T)} $\downarrow$} & \makecell{\textbf{E2E speed}\\\textbf{($\times$)} $\uparrow$} & \makecell{\textbf{Selector}\\\textbf{(ms)} $\downarrow$} \\
\midrule
\textbf{Full} & \score{\textbf{75.74}}{100.0} & \score{\textbf{85.77}}{100.0} & \score{\textbf{65.00}}{100.0} & \score{\textbf{1777.1}}{100.0} & \score{\textbf{70.70}}{100.0} & \score{\textbf{59.78}}{100.0} & \textbf{100.0} & 33.22 & 1.000 & -- \\
\midrule
\rowcolor{sectionbg}\multicolumn{11}{l}{\textbf{5\% retention} (median 115 of 2,298 visual tokens)} \\
Random & \score{70.27}{92.8} & \score{71.31}{83.1} & \score{56.38}{86.7} & \score{1450.7}{81.6} & \score{66.88}{94.6} & \score{43.74}{73.2} & 85.3 & 3.84 & -- & -- \\
\mname{FastV}{ECCV'24} & \score{63.96}{84.4} & \score{43.35}{50.5} & \score{51.00}{78.5} & \score{1326.4}{74.6} & \score{67.18}{95.0} & \score{51.62}{86.3} & 78.2 & 9.53 & \tblMid{2.115} & \tblMid{13.02} \\
\mname{DivPrune}{CVPR'25} & \score{71.75}{94.7} & \score{81.56}{95.1} & \score{57.63}{88.7} & \score{1549.2}{87.2} & \bestscore{68.42}{96.8} & \score{52.70}{88.1} & 91.8 & 3.87 & \tblGood{2.563} & \tblGood{8.51} \\
\mname{CDPruner}{NeurIPS'25} & \score{71.22}{94.0} & \score{61.91}{72.2} & \score{52.50}{80.8} & \score{1493.0}{84.0} & \score{67.33}{95.2} & \score{52.31}{87.5} & 85.6 & 3.87 & \tblPoor{1.019} & \tblPoor{156.13} \\
\mname{ZOO-Prune}{CVPR'26} & \score{69.79}{92.1} & \score{79.10}{92.2} & \score{53.63}{82.5} & \score{1486.0}{83.6} & \score{67.77}{95.9} & \score{49.29}{82.4} & 88.1 & 19.31 & \tblWorst{0.411} & \tblWorst{513.35} \\
\mname{MMTok}{ICLR'26} & \score{73.55}{97.1} & \bestscore{84.71}{98.8} & \score{60.38}{92.9} & \score{1609.5}{90.6} & \score{67.72}{95.8} & \score{53.34}{89.2} & 94.1 & 3.84 & \tblMid{2.442} & \tblMid{13.46} \\
\mname{SCOPE}{NeurIPS'25} & \score{73.67}{97.3} & \score{80.73}{94.1} & \secondscore{60.62}{93.3} & \bestscore{1684.5}{94.8} & \score{67.48}{95.4} & \secondscore{55.52}{92.9} & \cellcolor{secbg}\textbf{\textcolor{secfg}{94.6}} & 3.84 & \tblMid{1.806} & \tblMid{24.73} \\
\cmidrule[0.6pt](lr){1-11}
Ansight top-$k$ & \score{73.25}{96.7} & \score{81.95}{95.5} & \score{59.38}{91.4} & \score{1640.6}{92.3} & \secondscore{68.37}{96.7} & \bestscore{55.67}{93.1} & 94.3 & 3.86 & \tblBest{2.737} & \tblBest{2.38} \\
Ansight + RA & \bestscore{74.17}{97.9} & \score{82.33}{96.0} & \bestscore{61.12}{94.0} & \secondscore{1650.6}{92.9} & \secondscore{68.37}{96.7} & \score{54.95}{91.9} & \cellcolor{winbg}\textbf{\textcolor{wingreen}{94.9}} & 3.86 & \tblGood{2.716} & \tblGood{3.20} \\
\textbf{Ansight + RCGD} & \secondscore{73.94}{97.6} & \secondscore{82.56}{96.3} & \score{60.50}{93.1} & \score{1611.5}{90.7} & \score{68.07}{96.3} & \score{54.26}{90.8} & 94.1 & 3.90 & \tblGood{2.565} & \tblGood{7.82} \\
\midrule
\rowcolor{sectionbg}\multicolumn{11}{l}{\textbf{11\% retention} (median 252 of 2,298)} \\
Random & \score{72.88}{96.2} & \score{78.98}{92.1} & \score{61.12}{94.0} & \score{1539.1}{86.6} & \score{66.19}{93.6} & \score{46.79}{78.3} & 90.1 & 5.57 & -- & -- \\
\mname{FastV}{ECCV'24} & \score{71.77}{94.8} & \score{72.52}{84.6} & \score{58.13}{89.4} & \score{1571.2}{88.4} & \score{68.27}{96.6} & \score{56.85}{95.1} & 91.5 & 12.78 & \tblMid{1.996} & \tblGood{12.92} \\
\mname{DivPrune}{CVPR'25} & \score{73.16}{96.6} & \score{84.47}{98.5} & \score{59.75}{91.9} & \score{1629.5}{91.7} & \score{68.22}{96.5} & \score{53.90}{90.2} & 94.2 & 5.61 & \tblGood{2.238} & \tblMid{18.27} \\
\mname{CDPruner}{NeurIPS'25} & \score{72.46}{95.7} & \score{71.66}{83.5} & \score{56.63}{87.1} & \score{1646.6}{92.7} & \score{67.67}{95.7} & \score{54.54}{91.2} & 91.0 & 5.61 & \tblPoor{0.972} & \tblPoor{157.26} \\
\mname{ZOO-Prune}{CVPR'26} & \score{72.49}{95.7} & \secondscore{86.85}{101.3} & \score{60.00}{92.3} & \score{1605.5}{90.3} & \score{67.67}{95.7} & \score{54.26}{90.8} & 94.3 & 21.04 & \tblWorst{0.394} & \tblWorst{531.61} \\
\mname{MMTok}{ICLR'26} & \score{73.37}{96.9} & \score{86.24}{100.5} & \bestscore{62.38}{96.0} & \bestscore{1724.2}{97.0} & \secondscore{68.42}{96.8} & \score{56.41}{94.4} & \cellcolor{secbg}\textbf{\textcolor{secfg}{96.9}} & 5.57 & \tblMid{2.120} & \tblMid{24.71} \\
\mname{SCOPE}{NeurIPS'25} & \score{74.29}{98.1} & \score{84.77}{98.8} & \score{60.12}{92.5} & \secondscore{1712.2}{96.3} & \score{67.08}{94.9} & \secondscore{58.01}{97.0} & 96.3 & 5.57 & \tblMid{1.459} & \tblMid{51.46} \\
\cmidrule[0.6pt](lr){1-11}
Ansight top-$k$ & \secondscore{74.66}{98.6} & \score{85.53}{99.7} & \score{61.00}{93.8} & \score{1671.6}{94.1} & \score{67.82}{95.9} & \bestscore{58.14}{97.3} & 96.6 & 5.60 & \tblBest{2.633} & \tblBest{2.34} \\
Ansight + RA & \score{74.52}{98.4} & \score{86.05}{100.3} & \bestscore{62.38}{96.0} & \score{1697.2}{95.5} & \score{67.82}{95.9} & \score{57.59}{96.3} & \cellcolor{winbg}\textbf{\textcolor{wingreen}{97.1}} & 5.60 & \tblGood{2.612} & \tblGood{3.12} \\
\textbf{Ansight + RCGD} & \bestscore{74.68}{98.6} & \bestscore{87.40}{101.9} & \secondscore{61.63}{94.8} & \score{1676.5}{94.3} & \bestscore{68.57}{97.0} & \score{56.48}{94.5} & \cellcolor{secbg}\textbf{\textcolor{secfg}{96.9}} & 5.63 & \tblGood{2.419} & \tblGood{9.03} \\
\midrule
\rowcolor{sectionbg}\multicolumn{11}{l}{\textbf{22\% retention} (median 506 of 2,298)} \\
Random & \score{74.29}{98.1} & \score{82.83}{96.6} & \score{62.75}{96.5} & \score{1605.8}{90.4} & \score{66.44}{94.0} & \score{50.69}{84.8} & 93.4 & 8.78 & -- & -- \\
\mname{FastV}{ECCV'24} & \score{74.64}{98.5} & \score{82.32}{96.0} & \score{62.63}{96.4} & \score{1700.2}{95.7} & \bestscore{69.11}{97.8} & \score{58.90}{98.5} & 97.1 & 18.81 & \tblMid{1.584} & \tblGood{12.95} \\
\mname{DivPrune}{CVPR'25} & \score{74.41}{98.2} & \score{86.33}{100.7} & \score{62.00}{95.4} & \score{1701.7}{95.8} & \score{67.58}{95.6} & \score{55.24}{92.4} & 96.3 & 8.82 & \tblGood{1.714} & \tblMid{36.31} \\
\mname{CDPruner}{NeurIPS'25} & \score{73.34}{96.8} & \score{77.40}{90.2} & \score{57.13}{87.9} & \score{1681.2}{94.6} & \score{67.33}{95.2} & \score{55.94}{93.6} & 93.1 & 8.82 & \tblPoor{0.831} & \tblPoor{188.62} \\
\mname{ZOO-Prune}{CVPR'26} & \score{74.17}{97.9} & \secondscore{87.57}{102.1} & \score{63.75}{98.1} & \score{1756.2}{98.8} & \score{67.23}{95.1} & \score{56.44}{94.4} & 97.7 & 24.25 & \tblWorst{0.366} & \tblWorst{566.04} \\
\mname{MMTok}{ICLR'26} & \score{73.43}{97.0} & \score{86.83}{101.2} & \score{62.75}{96.5} & \score{1726.1}{97.1} & \score{67.77}{95.9} & \score{57.69}{96.5} & 97.4 & 8.78 & \tblMid{1.625} & \tblMid{44.43} \\
\mname{SCOPE}{NeurIPS'25} & \score{74.45}{98.3} & \score{85.83}{100.1} & \score{62.13}{95.6} & \score{1754.4}{98.7} & \score{67.28}{95.2} & \score{58.63}{98.1} & 97.6 & 8.78 & \tblMid{1.053} & \tblMid{99.90} \\
\cmidrule[0.6pt](lr){1-11}
Ansight top-$k$ & \score{74.84}{98.8} & \score{86.74}{101.1} & \bestscore{64.25}{98.8} & \bestscore{1803.3}{101.5} & \score{67.87}{96.0} & \bestscore{59.32}{99.2} & \cellcolor{winbg}\textbf{\textcolor{wingreen}{99.2}} & 8.81 & \tblBest{2.246} & \tblBest{2.37} \\
Ansight + RA & \bestscore{75.19}{99.3} & \score{86.93}{101.4} & \score{63.38}{97.5} & \secondscore{1787.0}{100.6} & \score{68.42}{96.8} & \secondscore{59.05}{98.8} & \cellcolor{secbg}\textbf{\textcolor{secfg}{99.0}} & 8.81 & \tblGood{2.233} & \tblGood{3.16} \\
\textbf{Ansight + RCGD} & \secondscore{74.96}{99.0} & \bestscore{87.65}{102.2} & \secondscore{64.13}{98.7} & \score{1746.9}{98.3} & \secondscore{68.47}{96.8} & \score{58.04}{97.1} & 98.7 & 8.85 & \tblGood{2.050} & \tblGood{11.89} \\
\bottomrule
\end{tabular}
\end{adjustbox}
\end{threeparttable}
\end{table*}

\begin{table}[!htbp]
\centering
\small
\setlength{\tabcolsep}{4pt}
\caption{\textbf{Comparison inside the released code of each baseline.} Average relative score (\%) over the six benchmarks at 5\% retention, with both methods run in the pipeline of the baseline and no rescaling. Each release has its own preprocessing and full-model score, so the score of Ansight varies between rows. Differences can deviate by 0.1 from the rounded scores. Bold marks the better method in each row.}
\label{tab:released-code}
\begin{tabular}{llccc}
\toprule
Backbone & Released code & Baseline & Ansight + RCGD & Difference (pp) \\
\midrule
\multirow{8}{*}{LLaVA-1.5} & FastV & 74.8 & \textbf{94.8} & $+20.0$ \\
 & VisionZip & 87.2 & \textbf{94.0} & $+6.9$ \\
 & DivPrune & 92.7 & \textbf{94.0} & $+1.4$ \\
 & PruneSID & 91.6 & \textbf{95.5} & $+3.8$ \\
 & ZOO-Prune & 93.5 & \textbf{94.0} & $+0.6$ \\
 & SCOPE & \textbf{93.0} & 92.6 & $-0.4$ \\
 & CDPruner & \textbf{95.5} & 94.5 & $-0.9$ \\
 & MMTok & \textbf{93.4} & 92.7 & $-0.7$ \\
\midrule
\multirow{7}{*}{LLaVA-NeXT} & VisionZip & 87.3 & \textbf{92.4} & $+5.0$ \\
 & DivPrune & 91.1 & \textbf{92.4} & $+1.4$ \\
 & PruneSID & 89.9 & \textbf{92.4} & $+2.4$ \\
 & ZOO-Prune & 90.0 & \textbf{92.3} & $+2.4$ \\
 & SCOPE & \textbf{92.9} & 92.6 & $-0.4$ \\
 & CDPruner & 97.6 & \textbf{97.9} & $+0.4$ \\
 & MMTok & \textbf{92.6} & 92.4 & $-0.3$ \\
\midrule
\multirow{3}{*}{Qwen2.5-VL} & VisionZip & 79.4 & \textbf{85.5} & $+6.1$ \\
 & DivPrune & 78.9 & \textbf{86.3} & $+7.4$ \\
 & MMTok & 80.5 & \textbf{85.9} & $+5.4$ \\
\bottomrule
\end{tabular}
\end{table}

\FloatBarrier

\section{Efficiency Measurements}
\label{app:systems-results}

\paragraph{Where the time goes.}
Pruning visual tokens shortens only the language-model prefill. Vision
encoding, input preparation, and decoding stay the same
(Table~\ref{tab:phase-decomposition}). Prefill is 26--42\% of a query on
LLaVA-1.5 and the Qwen models but about 62--64\% on LLaVA-NeXT and
OneVision, which is why the end-to-end gains are much larger on the
high-resolution backbones. We report the widest timing boundary. With
narrower ones, the same 5\% runs on LLaVA-1.5, Qwen3-VL, and Qwen2.5-VL give
$1.110\times$, $0.955\times$, and $0.969\times$ in time to first token and
$1.279\times$, $1.006\times$, and $1.060\times$ in prefill alone, compared
with $1.075\times$, $0.970\times$, and $0.981\times$ end to end. Every
baseline is charged its own selection cost in the same way, which is why
methods with expensive selection fall below $1\times$.

All six benchmarks have short answers, so two output tokens are close to their
natural length. Longer outputs dilute the gain because the added decoding
steps shrink only slightly with a shorter visual prefix. On LLaVA-1.5 at 5\%
retention on the L40S, forcing 64 or 256 output tokens lowers the speedup of
RA to $1.03\times$ and $1.02\times$. For long generations
the main benefit is the smaller KV cache and the larger batch it allows.

\paragraph{Offline cost.}
Building the target and selector inputs for one training pair (answer
generation, one backward pass, and feature extraction) takes about 1.5
GPU-seconds on an H100 for Qwen3-VL-2B, so its 855-pair pool takes about 20
GPU-minutes.
Training a selector for 40 epochs on the default training set then takes 2.7 minutes on one GPU for LLaVA-1.5, 7.1 for Qwen3-VL, 7.5 for Qwen2.5-VL, 16.7 for LLaVA-NeXT, and 23.1 for LLaVA-OneVision.

\begin{table}[!htbp]
\centering
\scriptsize
\setlength{\tabcolsep}{3.5pt}
\caption{\textbf{Where a query's time goes.} Median wall time per phase (ms) on an H100 for the full model and Ansight + RA at 5\% retention (64 POPE images). Only the language-model prefill shrinks when tokens are removed. The prunable share is the prefill fraction of the full query, and the ceiling is the speedup if prefill took no time. Phase medians need not sum to the end-to-end median.}
\label{tab:phase-decomposition}
\begin{tabular}{lcccccccccc}
\toprule
 & \multicolumn{2}{c}{Qwen3-VL-2B} & \multicolumn{2}{c}{Qwen2.5-VL-7B} & \multicolumn{2}{c}{LLaVA-1.5-7B} & \multicolumn{2}{c}{LLaVA-NeXT-7B} & \multicolumn{2}{c}{LLaVA-OV-7B} \\
\cmidrule(lr){2-3}\cmidrule(lr){4-5}\cmidrule(lr){6-7}\cmidrule(lr){8-9}\cmidrule(lr){10-11}
Median visual tokens & \multicolumn{2}{c}{260} & \multicolumn{2}{c}{345} & \multicolumn{2}{c}{576} & \multicolumn{2}{c}{2,298} & \multicolumn{2}{c}{2,709} \\
\midrule
Phase & Full & Ours & Full & Ours & Full & Ours & Full & Ours & Full & Ours \\
\midrule
Input preparation (CPU) & 13.33 & 13.29 & 13.93 & 14.04 & 7.12 & 7.01 & 12.69 & 12.66 & 15.65 & 15.48 \\
Vision encoder & 12.71 & 12.64 & 23.39 & 23.28 & 7.28 & 7.30 & 8.16 & 8.07 & 13.03 & 12.96 \\
Selector (scoring + selection) & 0.02 & 1.68 & 0.02 & 1.95 & 0.03 & 1.48 & 0.02 & 2.49 & 0.02 & 2.75 \\
Prompt packing & 1.22 & 1.22 & 1.33 & 1.35 & 0.41 & 0.58 & 0.65 & 0.65 & 0.72 & 0.67 \\
\textbf{LM prefill} & \textbf{18.37} & \textbf{18.24} & \textbf{20.03} & \textbf{18.96} & \textbf{24.89} & \textbf{19.33} & \textbf{77.34} & \textbf{20.53} & \textbf{83.38} & \textbf{19.42} \\
Decode step & 17.67 & 17.39 & 18.46 & 18.14 & 19.13 & 19.03 & 20.57 & 20.27 & 19.15 & 18.77 \\
\midrule
End-to-end & 63.70 & 65.40 & 77.17 & 78.95 & 58.99 & 54.73 & 120.03 & 65.10 & 134.61 & 70.32 \\
Examples & \multicolumn{2}{c}{64} & \multicolumn{2}{c}{64} & \multicolumn{2}{c}{64} & \multicolumn{2}{c}{64} & \multicolumn{2}{c}{64} \\
\midrule
Prunable share & \multicolumn{2}{c}{28.8\%} & \multicolumn{2}{c}{26.0\%} & \multicolumn{2}{c}{42.2\%} & \multicolumn{2}{c}{64.4\%} & \multicolumn{2}{c}{61.9\%} \\
Ceiling if prefill $\to 0$ & \multicolumn{2}{c}{$1.41\times$} & \multicolumn{2}{c}{$1.35\times$} & \multicolumn{2}{c}{$1.73\times$} & \multicolumn{2}{c}{$2.81\times$} & \multicolumn{2}{c}{$2.63\times$} \\
\bottomrule
\end{tabular}
\end{table}

\paragraph{Speed of every method.}
Table~\ref{tab:cross-hardware-methods} reports the end-to-end speedup of all
methods on both GPUs. Speedups are larger on the L40S for nearly every
method, and the ordering of methods is similar on both GPUs. At matched budgets, the 
MMTok and SCOPE selectors take 0.3--4.5\,ms and 1.4--11.2\,ms longer than RA,
while their language-model prefill time is the same.

\begin{table*}[!htbp]
\centering
\caption{\textbf{End-to-end speedup of every method on H100 and L40S.} Paired full/method ratios on the 64 POPE timing images (batch size one, two output tokens). The first row is the full-model time in ms.}
\label{tab:cross-hardware-methods}
\scriptsize
\setlength{\tabcolsep}{3pt}
\begin{adjustbox}{max width=\textwidth}
\begin{tabular}{lrrrrrrrrrr}
\toprule
 & \multicolumn{2}{c}{LLaVA-1.5} & \multicolumn{2}{c}{Qwen3-VL} & \multicolumn{2}{c}{Qwen2.5-VL} & \multicolumn{2}{c}{LLaVA-NeXT} & \multicolumn{2}{c}{LLaVA-OV} \\
\cmidrule(lr){2-3}\cmidrule(lr){4-5}\cmidrule(lr){6-7}\cmidrule(lr){8-9}\cmidrule(lr){10-11}
Method & H100 & L40S & H100 & L40S & H100 & L40S & H100 & L40S & H100 & L40S \\
\midrule
Full E2E (ms) & 59.0 & 99.8 & 63.7 & 96.3 & 77.2 & 129.3 & 120.0 & 247.3 & 134.6 & 294.1 \\
\midrule
\multicolumn{11}{l}{\textbf{5\% retention}} \\
FastV & 1.221 & 1.245 & 0.999 & 0.984 & 1.007 & 1.011 & 1.825 & 2.115 & 1.891 & 2.127 \\
VisionZip & 1.101 & 1.392 & 0.972 & 0.976 & 0.982 & 1.062 & 1.749 & 2.613 & 1.791 & 2.683 \\
DivPrune & 1.089 & 1.371 & 0.986 & 0.992 & 0.993 & 1.070 & 1.735 & 2.563 & 1.755 & 2.629 \\
CDPruner & 0.958 & 1.156 & 0.714 & 0.743 & 0.746 & 0.822 & 0.606 & 1.019 & 0.563 & 1.059 \\
ZOO-Prune & 0.471 & 0.585 & 0.600 & 0.680 & 0.456 & 0.546 & 0.327 & 0.411 & 0.357 & 0.492 \\
MMTok & 1.074 & 1.353 & 0.969 & 0.977 & 0.981 & 1.054 & 1.644 & 2.442 & 1.676 & 2.512 \\
SCOPE & 1.057 & 1.261 & 0.960 & 0.962 & 0.961 & 1.036 & 1.356 & 1.806 & 1.295 & 1.661 \\
Ansight top-$k$ & 1.094 & 1.394 & 0.976 & 0.987 & 0.985 & 1.067 & 1.818 & 2.737 & 1.857 & 2.834 \\
Ansight + RA & 1.075 & 1.385 & 0.970 & 0.983 & 0.981 & 1.063 & 1.808 & 2.716 & 1.844 & 2.811 \\
Ansight + RCGD & 1.076 & 1.367 & 0.971 & 0.978 & 0.980 & 1.059 & 1.749 & 2.565 & 1.788 & 2.635 \\
\midrule
\multicolumn{11}{l}{\textbf{11\% retention}} \\
FastV & 1.225 & 1.182 & 0.990 & 0.986 & 1.009 & 1.015 & 1.828 & 1.996 & 1.840 & 1.964 \\
SparseVLM & 1.081 & 1.225 & 0.919 & 0.922 & 0.934 & 1.014 & 1.592 & 1.985 & 1.615 & 1.968 \\
VisionZip & 1.100 & 1.347 & 0.968 & 0.978 & 0.981 & 1.065 & 1.740 & 2.513 & 1.765 & 2.580 \\
DivPrune & 1.070 & 1.290 & 0.974 & 0.982 & 0.976 & 1.060 & 1.606 & 2.238 & 1.589 & 2.314 \\
CDPruner & 0.886 & 1.008 & 0.708 & 0.738 & 0.740 & 0.817 & 0.586 & 0.972 & 0.536 & 1.006 \\
ZOO-Prune & 0.464 & 0.564 & 0.595 & 0.654 & 0.453 & 0.540 & 0.318 & 0.394 & 0.345 & 0.472 \\
MMTok & 1.048 & 1.276 & 0.965 & 0.967 & 0.959 & 1.044 & 1.517 & 2.120 & 1.516 & 2.214 \\
SCOPE & 0.995 & 1.135 & 0.941 & 0.937 & 0.933 & 1.009 & 1.156 & 1.459 & 1.097 & 1.399 \\
Ansight top-$k$ & 1.098 & 1.347 & 0.979 & 0.990 & 0.982 & 1.072 & 1.819 & 2.633 & 1.836 & 2.702 \\
Ansight + RA & 1.084 & 1.338 & 0.972 & 0.986 & 0.975 & 1.067 & 1.796 & 2.612 & 1.812 & 2.686 \\
Ansight + RCGD & 1.064 & 1.319 & 0.967 & 0.978 & 0.975 & 1.061 & 1.716 & 2.419 & 1.719 & 2.412 \\
\midrule
\multicolumn{11}{l}{\textbf{22\% retention}} \\
FastV & 1.214 & 1.103 & 0.992 & 0.988 & 1.008 & 1.008 & 1.663 & 1.584 & 1.596 & 1.556 \\
SparseVLM & 1.087 & 1.179 & 0.919 & 0.920 & 0.933 & 1.006 & 1.602 & 1.911 & 1.614 & 1.909 \\
VisionZip & 1.085 & 1.286 & 0.974 & 0.980 & 0.986 & 1.061 & 1.659 & 2.163 & 1.647 & 2.189 \\
DivPrune & 1.021 & 1.169 & 0.962 & 0.965 & 0.969 & 1.035 & 1.358 & 1.714 & 1.336 & 1.754 \\
CDPruner & 0.773 & 0.821 & 0.703 & 0.729 & 0.732 & 0.804 & 0.535 & 0.831 & 0.480 & 0.833 \\
ZOO-Prune & 0.448 & 0.524 & 0.582 & 0.638 & 0.445 & 0.531 & 0.301 & 0.366 & 0.322 & 0.432 \\
MMTok & 1.002 & 1.163 & 0.940 & 0.947 & 0.948 & 1.018 & 1.275 & 1.625 & 1.247 & 1.681 \\
SCOPE & 0.903 & 0.964 & 0.898 & 0.890 & 0.892 & 0.954 & 0.900 & 1.053 & 0.837 & 1.027 \\
Ansight top-$k$ & 1.089 & 1.291 & 0.974 & 0.990 & 0.983 & 1.067 & 1.721 & 2.246 & 1.709 & 2.278 \\
Ansight + RA & 1.076 & 1.281 & 0.971 & 0.986 & 0.979 & 1.063 & 1.715 & 2.233 & 1.699 & 2.261 \\
Ansight + RCGD & 1.054 & 1.256 & 0.957 & 0.978 & 0.971 & 1.055 & 1.583 & 2.050 & 1.554 & 2.023 \\
\bottomrule
\end{tabular}
\end{adjustbox}
\end{table*}

\paragraph{Memory and batching.}
Table~\ref{tab:systems-full-timings} gives single-query latency and memory at
5\% retention. Counted FLOPs for the other backbones are in
Tables~\ref{tab:ext-bench-llava}--\ref{tab:backbone-llava-next}; on
LLaVA-OneVision they fall from 44.98 to 5.62 TFLOPs at 5\% retention. The KV cache includes text and generated tokens, so it shrinks
less than the visual-token count. With 11\% retention, LLaVA-1.5 fits a batch
of at least 256 on both GPUs, compared with 118 on the H100 and 63 on the
L40S for the full model (Table~\ref{tab:capacity}).

\begin{table}[!htbp]
\centering
\small
\setlength{\tabcolsep}{2pt}
\caption{\textbf{Single-query latency and memory on an H100} at 5\% retention (Ansight + RA, 64 POPE images). Times are medians (ms), speed is the paired full/compact ratio with a 95\% interval, and memory reductions are measured above the loaded model. Bold marks the lower latency.}
\label{tab:systems-full-timings}
\begin{tabular}{lccccc}
\toprule
Model & Full & Compact & Speed [95\% CI] & KV reduction & Peak reduction \\
\midrule
LLaVA & 58.99 & \textbf{54.73} & 1.075 [1.066,1.084] & 90.4\% & 81.6\% \\
Qwen3-VL & \textbf{63.70} & 65.40 & 0.970 [0.962,0.977] & 86.4\% & 59.0\% \\
Qwen2.5-VL & \textbf{77.17} & 78.95 & 0.981 [0.975,0.988] & 85.9\% & 51.4\% \\
LLaVA-NeXT & 120.03 & \textbf{65.10} & 1.808 [1.775,1.841] & 93.8\% & 80.1\% \\
LLaVA-OneVision & 134.61 & \textbf{70.32} & 1.844 [1.800,1.886] & 94.1\% & 67.8\% \\
\bottomrule
\end{tabular}
\end{table}

\begin{table}[!htbp]
\centering
\small
\setlength{\tabcolsep}{3pt}
\caption{\textbf{Batch capacity and throughput for LLaVA-1.5} at 11\% retention (two output tokens). Capacity is the largest batch that fits, up to a search limit of 256, and throughput is compared at batch size 32 with 95\% intervals.}
\label{tab:capacity-detail}
\label{tab:capacity}
\begin{tabular}{llccc}
\toprule
GPU & Path & Max.\ batch & Capacity gain & Throughput [95\% CI] \\
\midrule
H100 80GB & Full & 118 & 1.00$\times$ & 1.000 \\
 & Ansight & $\geq\mathbf{256}$ & $\geq2.17\times$ & 1.648 [1.570,1.726] \\
\midrule
L40S 48GB & Full & 63 & 1.00$\times$ & 1.000 \\
 & Ansight & $\geq\mathbf{256}$ & $\geq4.06\times$ & 2.392 [2.216,2.484] \\
\bottomrule
\end{tabular}
\end{table}

\paragraph{Cost of RCGD.}
Table~\ref{tab:region-constrained-global-diversity-scaling} gives the cost of
the exact greedy rule. Allocation stays under 9\,ms up to 4,104 tokens. The
distance matrix grows quadratically and reaches 257\,MB at 8,200 tokens, so
the dense implementation suits sequences of up to a few thousand tokens.

\begin{table}[!htbp]
\centering
\scriptsize
\setlength{\tabcolsep}{2.5pt}
\caption{\textbf{RCGD cost on Qwen2.5-VL features.} Median milliseconds over 16 images. $N$ is the number of visual tokens, $B$ the budget, and $N^2$ MB the size of the distance matrix. Build computes the distances, select runs the greedy rule, and GPU total covers the whole allocation. Peak is added GPU memory (MB).}
\label{tab:region-constrained-global-diversity-scaling}
\begin{tabular}{rrrrrrr}
\toprule
$N$ & $B$ & $N^2$ MB & Build & Select & GPU total [p95] & Peak \\
\midrule
345 & 38 & 0.5 & 0.13 & 0.40 & 0.79 [0.87] & 10 \\
345 & 17 & 0.5 & 0.13 & 0.21 & 0.59 [0.63] & 10 \\
1,024 & 113 & 4.0 & 0.26 & 1.09 & 1.58 [1.78] & 36 \\
1,024 & 51 & 4.0 & 0.26 & 0.52 & 1.03 [1.22] & 36 \\
1,024 & 512 & 4.0 & 0.27 & 4.58 & 5.20 [5.78] & 36 \\
2,048 & 225 & 16.0 & 0.69 & 2.12 & 3.16 [3.36] & 88 \\
2,048 & 102 & 16.0 & 0.69 & 0.99 & 2.00 [2.21] & 88 \\
2,048 & 512 & 16.0 & 0.70 & 4.77 & 5.82 [6.06] & 88 \\
4,104 & 451 & 64.3 & 3.06 & 4.54 & 8.09 [8.31] & 241 \\
4,104 & 205 & 64.3 & 3.06 & 2.10 & 5.58 [5.77] & 241 \\
4,104 & 512 & 64.3 & 3.06 & 5.15 & 8.75 [8.95] & 241 \\
8,200 & 902 & 256.5 & 9.94 & 9.85 & 20.49 [20.67] & 737 \\
8,200 & 410 & 256.5 & 9.94 & 4.51 & 15.11 [15.31] & 737 \\
8,200 & 512 & 256.5 & 9.95 & 5.61 & 16.22 [16.39] & 737 \\
\bottomrule
\end{tabular}
\end{table}

\FloatBarrier

\section{Supervision Ablations}
\label{app:supervision-results}

\paragraph{Signal definitions.}
All signals score each visual token $v_i$ of the frozen model. With
$g_i=\partial\mathcal J/\partial v_i$ the gradient of the answer
log-probability (Eq.~\ref{eq:gxa}), $G\times A$ scores
$\lVert g_i\odot v_i\rVert_1$, the Gradient$\times$Input attribution of
\citet{shrikumar2017deeplift}. $G\times\mathrm{LN}(A)$ replaces $v_i$ by its
layer-normalized value. Gradient saliency scores
$\lVert g_i\rVert_1$~\citep{simonyan2014saliency}, the size of the gradient
alone, and activation norm scores $\lVert v_i\rVert_1$, which uses no answer
or question.

Integrated gradients~\citep{sundararajan2017ig} accumulate gradients along a
straight path from a baseline input $V^0$ to $V$ instead of taking the
gradient at $V$ only. A token scores
$\lVert (v_i-v_i^0)\odot\bar g_i\rVert_1$, where $\bar g_i$ averages the
gradient at 16 evenly spaced points on the path. With the usual all-zero
baseline the ranking changed with the number of steps, because all-zero
tokens lie far from the inputs the language model sees. We therefore use the
tokens of an all-black image as $V^0$, for which 16 and 128 steps give the
same ranking.

Attention rollout multiplies gradient-weighted attention maps through all
layers~\citep{abnar2020rollout,chefer2021generic} and averages the result over
answer tokens, following \citet{explainability_token_compression}. Prompt
attention averages the attention that prompt tokens pay to each visual
token, the signal used by FastV and SparseVLM. Answer attention does the same
from the positions of the GT answer. CLIP question similarity is CDPruner's
instruction relevance, the negated cosine between each CLIP patch embedding
and the CLIP embedding of the question. Local occlusion scores the drop in
answer log-probability when the $2\times2$ window around a token is removed.
Rows marked (GT) compute the target from the GT answer instead of the
model's own answer. Method names in parentheses refer to methods that prune
with a related signal. We reproduce the signal, not the full method.

\paragraph{Teacher comparison.}
Table~\ref{tab:teacher-gqa-full} lists every signal on GQA, including the
rows omitted from Table~\ref{tab:teacher-summary}, and
Table~\ref{tab:teacher-matrix} repeats the comparison on MMBench. The ordering
of signal families is the same on both benchmarks, although gradient saliency is slightly ahead of $G\times A$ at
5\% and 11\%. Table~\ref{tab:deployed-teacher-comparison} checks whether this
holds on other backbones. After Holm correction, gradient saliency is
significantly worse than $G\times A$ on all three Qwen3-VL benchmarks and on
Qwen2.5-VL POPE, and never significantly better, so we keep $G\times A$.
On MMBench at 5\%, $G\times A$ preserves 3.6 pp more answers than attention
rollout after Holm correction, and it wins in each of five training seeds by
2.3--5.5 pp (Table~\ref{tab:teacher-seeds}).
$G\times A$ also highlights the visual evidence for the answer better than attention rollout.
On the DeFacto evaluation set with LLaVA-1.5, it separates the tokens inside the annotated supporting region from those outside with an AUROC of 0.815, against 0.777 for attention rollout.

The closest learned selector distills attention rollout into a small
convolutional network that reads first-layer attention
\citep{explainability_token_compression}.
As its official code is not available, we reimplement this selector following the architecture, the attribution procedure, and the training objective described by \citeauthor{explainability_token_compression}, and train it on our pairs.
Averaged over the six benchmarks, Ansight retains more of the full model's score at every budget, even with global top-$k$ (Table~\ref{tab:lei-six-benchmarks}).
On MMBench at 5\%, the selector of \citeauthor{explainability_token_compression} preserves
70.84\% of the answers, against 81.27\% for Ansight with global
top-$k$ (Table~\ref{tab:teacher-matrix}). Both the architecture and the teacher contribute to this gap. With the
rollout teacher, our MLP reaches 77.65\%, and switching the teacher to
$G\times A$ adds another 3.6 pp.

\begin{table}[!htbp]
\centering
\small
\setlength{\tabcolsep}{3pt}
\caption{\textbf{All supervision signals on LLaVA-1.5 GQA} (800 questions, global top-$k$). Entries are preservation / relative accuracy (\%), averaged over three seeds; this is the complete version of Table~\ref{tab:teacher-summary}. Bold marks the best value in each column.}
\label{tab:teacher-gqa-full}
\begin{tabular}{llccc}
\toprule
Kind & Supervision signal & 5\% & 11\% & 22\% \\
\midrule
Answer gradient & $G\times A$ (self) & \textbf{74.92} / \textbf{89.30} & 78.46 / \textbf{93.43} & 82.25 / 95.93 \\
& Gradient saliency & 72.46 / 87.27 & 78.21 / 92.34 & \textbf{82.92} / 96.00 \\
& Integrated gradients & 73.04 / 87.40 & \textbf{78.96} / 92.62 & 81.83 / 95.25 \\
& $G\times A$ (GT) & 71.17 / 85.84 & 78.33 / 92.75 & 82.50 / \textbf{96.47} \\
\midrule
Attention & Attention rollout & 71.71 / 86.52 & 76.42 / 90.18 & 82.00 / 94.99 \\
& Answer attention (GT) & 63.71 / 79.67 & 70.96 / 85.77 & 77.33 / 90.59 \\
& Prompt attention & 61.33 / 78.18 & 70.29 / 85.71 & 76.96 / 92.41 \\
\midrule
Perturbation & Local $2\times2$ occlusion & 66.25 / 80.49 & 70.12 / 84.62 & 75.29 / 88.89 \\
Feature magnitude & Activation norm & 50.67 / 67.35 & 50.83 / 67.76 & 57.46 / 75.27 \\
Similarity & CLIP question similarity & 71.67 / 87.93 & 76.42 / 93.02 & 80.25 / 95.33 \\
\bottomrule
\end{tabular}
\end{table}

\begin{table}[!htbp]
\centering
\small
\setlength{\tabcolsep}{3pt}
\caption{\textbf{Supervision targets on LLaVA-1.5 MMBench} (4,329 questions, global top-$k$). Entries are preservation / accuracy (\%), averaged over three seeds. The last row is the selector of \citet{explainability_token_compression}, a convolutional network over first-layer attention trained on attention rollout. Bold marks the best value in each column.}
\label{tab:teacher-matrix}
\begin{tabular}{lccc}
\toprule
Teacher & 5\% & 11\% & 22\% \\
\midrule
$G\times A$ (ours) & 81.27 / 68.06 & 86.02 / 70.76 & 89.40 / 72.56 \\
Attention rollout & 77.65 / 64.94 & 85.44 / 70.28 & 88.90 / 71.53 \\
Gradient saliency & \textbf{82.11} / 68.61 & \textbf{86.49} / \textbf{71.30} & 89.32 / \textbf{72.60} \\
$G\times\mathrm{LN}(A)$ & 81.77 / 68.62 & 86.31 / 71.29 & 89.37 / 72.56 \\
Integrated Gradients & 82.10 / 68.79 & 86.25 / 71.07 & \textbf{89.53} / 71.86 \\
Activation norm & 45.07 / 37.68 & 44.48 / 36.94 & 52.82 / 44.11 \\
Local $2\times2$ occlusion & 72.81 / 61.51 & 77.93 / 64.97 & 81.48 / 67.10 \\
GT-answer $G \times A$ & 79.65 / 66.38 & 86.09 / 71.15 & 89.17 / 72.19 \\
Answer-token attention, GT answer & 70.16 / 58.64 & 81.17 / 67.11 & 87.33 / 70.89 \\
Prompt attention & 66.25 / 56.05 & 79.95 / 66.88 & 87.10 / 70.86 \\
CLIP question similarity & 80.33 / \textbf{69.01} & 84.80 / 70.78 & 88.23 / 71.70 \\
\midrule
Lei et al. & 70.84 / 60.31 & 78.77 / 65.23 & 85.56 / 68.97 \\
\bottomrule
\end{tabular}
\end{table}

\begin{table}[!htbp]
\centering
\small
\setlength{\tabcolsep}{4pt}
\caption{\textbf{Comparison with \citet{explainability_token_compression}} on LLaVA-1.5. Average relative score (\%) over the six benchmarks, with 600 questions from each. Bold marks the best value in each column.}
\label{tab:lei-six-benchmarks}
\begin{tabular}{lccc}
\toprule
Method & 5\% & 11\% & 22\% \\
\midrule
Lei et al. (our reimplementation) & 74.6 & 79.1 & 86.4 \\
Ansight top-$k$ & 89.6 & 95.2 & 96.4 \\
Ansight + RCGD & \textbf{94.4} & \textbf{97.0} & \textbf{98.0} \\
\bottomrule
\end{tabular}
\end{table}

\begin{table}[!htbp]
\centering
\small
\setlength{\tabcolsep}{3pt}
\caption{\textbf{$G\times A$ versus gradient saliency} as the teacher of Ansight + RA. Entries are preservation / correctness (\%), where correctness is accuracy on MMBench and GQA and F1 on POPE. Bold marks the better teacher in each column.}
\label{tab:deployed-teacher-comparison}
\begin{tabular}{llccc}
\toprule
Benchmark & Teacher & 5\% & 11\% & 22\% \\
\midrule
\multicolumn{5}{l}{\textbf{LLaVA-1.5-7B}} \\
MMBench & $G\times A$ & 83.90 / 70.13 & 86.88 / 70.92 & \textbf{89.56} / \textbf{72.21} \\
 & Gradient saliency & \textbf{84.25} / \textbf{70.57} & \textbf{87.13} / \textbf{71.66} & 89.05 / 72.12 \\
POPE & $G\times A$ & 91.56 / 82.50 & 93.72 / 84.89 & 94.87 / 85.64 \\
 & Gradient saliency & \textbf{92.19} / \textbf{83.01} & \textbf{93.96} / \textbf{85.48} & \textbf{94.92} / \textbf{86.04} \\
GQA & $G\times A$ & \textbf{76.50} / 55.50 & \textbf{80.12} / 56.88 & 82.75 / 58.13 \\
 & Gradient saliency & 76.38 / \textbf{56.38} & \textbf{80.12} / \textbf{57.50} & \textbf{83.00} / \textbf{59.25} \\
\midrule
\multicolumn{5}{l}{\textbf{Qwen3-VL-2B}} \\
MMBench & $G\times A$ & \textbf{81.89} / \textbf{76.09} & \textbf{87.92} / \textbf{80.90} & \textbf{91.61} / \textbf{83.02} \\
 & Gradient saliency & 72.72 / 68.03 & 80.80 / 75.44 & 86.93 / 79.97 \\
POPE & $G\times A$ & \textbf{88.33} / \textbf{80.68} & \textbf{94.00} / \textbf{86.90} & \textbf{97.09} / \textbf{88.73} \\
 & Gradient saliency & 79.98 / 67.90 & 86.96 / 78.31 & 93.37 / 86.23 \\
GQA & $G\times A$ & \textbf{73.12} / \textbf{54.62} & \textbf{79.12} / \textbf{58.13} & \textbf{86.88} / \textbf{60.75} \\
 & Gradient saliency & 66.88 / 50.12 & 75.12 / 56.00 & 83.25 / 59.00 \\
\midrule
\multicolumn{5}{l}{\textbf{Qwen2.5-VL-7B}} \\
MMBench & $G\times A$ & 75.79 / 73.30 & 83.34 / 79.30 & \textbf{90.30} / \textbf{84.57} \\
 & Gradient saliency & \textbf{77.99} / \textbf{74.54} & \textbf{84.11} / \textbf{80.04} & 89.19 / 83.92 \\
POPE & $G\times A$ & \textbf{84.23} / \textbf{69.02} & \textbf{90.87} / \textbf{78.00} & \textbf{94.40} / \textbf{82.89} \\
 & Gradient saliency & 81.03 / 63.71 & 87.66 / 73.41 & 92.44 / 80.05 \\
GQA & $G\times A$ & \textbf{64.75} / \textbf{52.75} & \textbf{74.38} / \textbf{55.75} & \textbf{81.00} / \textbf{58.25} \\
 & Gradient saliency & 62.75 / 50.88 & 70.75 / 53.62 & 78.62 / 57.88 \\
\bottomrule
\end{tabular}
\end{table}

\begin{table}[!htbp]
\centering
\small
\setlength{\tabcolsep}{4pt}
\caption{\textbf{$G\times A$ minus attention rollout for each training seed} on LLaVA-1.5 MMBench (4,329 questions, global top-$k$). Entries are differences in answer preservation (pp) with 95\% image-clustered bootstrap intervals. Seeds 13, 17, and 43 are averaged in Table~\ref{tab:teacher-matrix}.}
\label{tab:teacher-seeds}
\begin{tabular}{lccc}
\toprule
Seed & 5\% & 11\% & 22\% \\
\midrule
13  & +3.12 [+1.86, +4.41] & +0.21 [$-$0.75, +1.17] & +0.32 [$-$0.40, +1.05] \\
17  & +5.45 [+4.12, +6.81] & +1.13 [+0.09, +2.20] & +0.92 [+0.16, +1.70] \\
43  & +2.26 [+1.13, +3.42] & +0.39 [$-$0.58, +1.35] & +0.25 [$-$0.53, +1.04] \\
67  & +3.60 [+2.31, +4.92] & +0.97 [+0.00, +1.94] & +0.28 [$-$0.45, +1.00] \\
101 & +5.34 [+3.87, +6.85] & +1.55 [+0.44, +2.67] & +0.99 [+0.16, +1.84] \\
\bottomrule
\end{tabular}
\end{table}

\paragraph{Answer source and training-data robustness.}
Attribution maps derived from self-generated and ground-truth
answers have a mean Spearman correlation of 0.92, and the
two answers agree on 97.6\% of examples. The resulting
selectors show no detectable difference in preservation,
supporting supervision from the frozen model's own answers
without human answer labels.

\paragraph{Training data.}
\label{app:training-data}
Our default training pool is small and filtered using
LLaVA-1.5 (Appendix~\ref{app:selector-details}).
We examine whether the main image-QA selector depends on
this filtering or the original DeFacto training distribution
by retraining Qwen3-VL on three alternative pools
(Table~\ref{tab:training-pools}): all 6,717 unfiltered
DeFacto pairs, a mixed pool of 19,129 pairs combining
DeFacto with seven additional VQA datasets, and a
size-matched sample of the mixed pool. All targets come
from the model's own answers, training images matching
evaluation images are excluded, and all selectors are
decoded in one process.

Both the unfiltered DeFacto and full mixed pools match
or exceed the default in every reported setting, while
the size-matched mixed pool remains within 0.4 pp.
The gains from the full mixed pool extend to
MMBench, POPE, GQA, and MME, whose training splits are
absent from all pools. On LLaVA-OneVision, removing the
DeFacto filter significantly improves preservation in
11 of 54 benchmark--rule--budget settings and reduces
it in only one.
Without this filter, we use neither GT answers nor annotated regions, so Ansight can be trained without any annotations.

We also perform an additional training without DeFacto.
The dialog selector in Section~\ref{sec:exp-dialog} is
trained exclusively on Visual Dialog, using self-generated
answer-attribution targets and no DeFacto examples.
On 200 held-out dialogs, current-question selection
preserves 86.50/88.60/91.00\% of full-model answers
at 5/11/22\% retention, compared with
77.90/82.55/87.15\% for random selection
(Table~\ref{tab:dialog}). Together, these results show that answer-attribution
supervision remains effective beyond specific training data.

\begin{table}[!htbp]
\centering
\small
\setlength{\tabcolsep}{3pt}
\caption{\textbf{Training pools for the Qwen3-VL selector.} Mean answer preservation (\%) over the six benchmarks. The last column averages MMBench, POPE, GQA, and MME, whose training splits are in no pool. All targets come from the model's own answers, and all selectors are decoded in one process. Bold marks the best pool in each column.}
\label{tab:training-pools}
\begin{tabular}{lrcccccc}
\toprule
& & \multicolumn{3}{c}{5\%} & \multicolumn{2}{c}{RCGD} & RCGD 5\% \\
\cmidrule(lr){3-5}\cmidrule(lr){6-7}
Pool & Pairs & Top-$k$ & RA & RCGD & 11\% & 22\% & four bench. \\
\midrule
Default (filtered DeFacto) & 684 & 76.14 & 78.06 & 79.43 & 86.16 & 90.77 & 82.24 \\
All DeFacto & 6,717 & 76.73 & 78.09 & 79.60 & 86.50 & 91.11 & 82.56 \\
Mixed, size-matched & 6,718 & 75.87 & 77.71 & 80.02 & 86.64 & \textbf{91.15} & 82.46 \\
Mixed & 19,129 & \textbf{77.41} & \textbf{78.57} & \textbf{80.23} & \textbf{87.04} & 91.04 & \textbf{83.38} \\
\bottomrule
\end{tabular}
\end{table}

\paragraph{Selector inputs and capacity.}
Table~\ref{tab:feature-ablation} removes one input group at a time. On
single-question MMBench, visual and position features carry most of the
signal, and question features matter mainly when one image receives several
questions (Appendix~\ref{app:dialog-results}).
Removing the question features lowers answer preservation by 4.08 pp [2.08, 6.10] on GQA and by 3.05 pp [2.30, 3.80] on POPE, with RA at 5\% retention on LLaVA-1.5.
Both benchmarks ask several questions about the same image.
For the test in Section~\ref{sec:exp-ablations}, we build the question pairs from GQA validation scene graphs, and use RCGD with three training seeds for both selectors.
The question features raise answer preservation by 12.50 pp [10.00, 15.04] and task accuracy by 7.12 pp [4.79, 9.50].
Table~\ref{tab:architectures} varies the scorer. Wider or deeper MLPs, a
low-rank bilinear scorer, and pooled cross-attention do not improve 5\%
preservation by a point or more with a positive lower bound, so we keep the
default MLP. Table~\ref{tab:hidden-features} replaces the pre-LM inputs with
final-layer hidden states. They help LLaVA-1.5 on POPE (+4.2 F1 at 5\%), hurt
Qwen3-VL ($-7.1$ F1), and make no significant difference on Qwen2.5-VL, and
they require a full language-model pass before selection.

\paragraph{Token-wise scores.}
$G\times A$ is a first-order score computed with every token present, while
pruning removes many tokens at once, so the effect of dropping a token depends
on which others remain. Local occlusion measures removal directly, one
$2\times2$ region at a time, and trains a weaker selector than $G\times A$
(66.25 vs.\ 74.92\% preservation on GQA and 72.81 vs.\ 81.27\% on MMBench at
5\%). When the same evidence is spread over several tokens, removing any one of
them changes little, so single-removal scores underrate all of them.

\begin{table}[!htbp]
\centering
\small
\setlength{\tabcolsep}{3pt}
\caption{\textbf{Selector-input ablation} on LLaVA-1.5 MMBench. Entries are preservation / accuracy (\%), averaged over three seeds that are trained separately from the main checkpoint. Bold marks the best variant in each column.}
\label{tab:feature-ablation}
\begin{tabular}{lccc}
\toprule
Selector input & 5\% & 11\% & 22\% \\
\midrule
\multicolumn{4}{l}{\textit{Global top-$k$}} \\
Complete input & 81.42 / 67.98 & 86.47 / 71.21 & 89.27 / 72.10 \\
No position & 81.39 / 68.15 & 86.09 / 70.96 & 89.04 / 72.04 \\
No interaction & 80.77 / 67.54 & 86.42 / 71.16 & \textbf{89.28} / \textbf{72.55} \\
Interaction only, no position & 80.18 / 67.54 & 85.86 / 70.73 & 88.91 / 71.89 \\
Visual + question only & 81.00 / 67.60 & 86.05 / 70.95 & 89.10 / 72.35 \\
Visual + position only & \textbf{81.66} / \textbf{68.48} & \textbf{86.66} / \textbf{71.39} & 89.14 / 72.46 \\
\midrule
\multicolumn{4}{l}{\textit{Regional Allocation}} \\
Complete input & 84.19 / 69.79 & 86.84 / 71.24 & 89.23 / 72.11 \\
No position & 83.98 / 69.69 & 86.71 / 71.28 & 89.04 / 71.84 \\
No interaction & 83.85 / 69.71 & 87.06 / 71.26 & \textbf{89.31} / 72.20 \\
Interaction only, no position & 83.38 / 69.62 & 86.26 / 71.01 & 88.83 / 71.81 \\
Visual + question only & 83.60 / 70.09 & 87.09 / 71.48 & 89.10 / \textbf{72.34} \\
Visual + position only & \textbf{84.42} / \textbf{70.42} & \textbf{87.36} / \textbf{71.79} & 89.12 / 72.29 \\
\bottomrule
\end{tabular}
\end{table}

\begin{table}[!htbp]
\centering
\small
\setlength{\tabcolsep}{3pt}
\caption{\textbf{Scorer architecture} on LLaVA-1.5, evaluated on the 171 held-out DeFacto validation pairs. Val.\ Spearman is the correlation with the teacher on validation, head time is the scorer forward pass plus top-$k$ (ms), and the last three columns give preservation (\%). The default is MLP $[512,128]$. Bold marks the best value in each column.}
\label{tab:architectures}
\begin{tabular}{lccccc}
\toprule
Scorer & Val. Spearman & Head ms & 5\% & 11\% & 22\% \\
\midrule
MLP $[256,64]$ & .8148 & .332 & 80.1 & \textbf{88.3} & \textbf{90.1} \\
MLP $[512,128]$ & .8164 & .456 & 83.0 & 87.7 & \textbf{90.1} \\
MLP $[1024,512,128]$ & .8201 & .676 & 81.9 & 85.4 & 87.7 \\
MLP $[512,512,256,128]$ & .8193 & .478 & 75.4 & 86.0 & 87.7 \\
Low-rank bilinear & \textbf{.8246} & \textbf{.315} & \textbf{83.6} & 86.0 & 87.7 \\
Pooled cross-attention & .8215 & .538 & 77.2 & 86.0 & 88.9 \\
\bottomrule
\end{tabular}
\end{table}

\begin{table}[!htbp]
\centering
\small
\setlength{\tabcolsep}{3pt}
\caption{\textbf{Pre-LM inputs versus final-layer hidden states} on POPE (9,000 questions, global top-$k$). Entries are F1 / preservation (\%); the full model reaches 84.62, 89.13, and 86.43 F1 on LLaVA-1.5, Qwen3-VL, and Qwen2.5-VL. Bold marks the better input in each pair.}
\label{tab:hidden-features}
\begin{tabular}{llccc}
\toprule
Model & Features & 5\% & 11\% & 22\% \\
\midrule
LLaVA-1.5 & Pre-LM & 80.60 / 89.94 & 83.97 / 93.33 & 85.22 / 94.89 \\
& Hidden & \textbf{84.83} / \textbf{92.34} & \textbf{86.19} / \textbf{93.96} & \textbf{86.15} / \textbf{95.21} \\
Qwen3-VL & Pre-LM & \textbf{75.66} / \textbf{84.50} & \textbf{86.32} / \textbf{93.52} & \textbf{88.68} / \textbf{96.27} \\
& Hidden & 68.55 / 79.80 & 84.58 / 92.12 & 87.98 / 95.58 \\
Qwen2.5-VL & Pre-LM & 57.37 / 78.26 & 76.80 / 89.28 & 82.79 / 94.17 \\
& Hidden & \textbf{59.00} / \textbf{78.86} & \textbf{77.46} / \textbf{89.56} & \textbf{82.94} / \textbf{94.68} \\
\bottomrule
\end{tabular}
\end{table}

\FloatBarrier

\section{Selection-Rule Ablations}
\label{app:allocation-results}

\paragraph{Relevance, region, and diversity.}
Table~\ref{tab:region-constrained-global-diversity-ablation-appendix} extends
Table~\ref{tab:region-constrained-global-diversity-ablation} to all budgets
and three benchmarks. Global Diversity accounts for most of the diversity
gain, and RCGD adds the regional constraint. Neither diversity rule wins
everywhere. Global Diversity is higher in some Qwen POPE cells, and RCGD is
higher on Qwen2.5-VL MMBench.

\paragraph{When diversity helps.}
The value of diversity depends on the backbone. Across the 45 backbone,
benchmark, and budget cells of
Table~\ref{tab:region-constrained-global-diversity-ablation-appendix}, whether
RCGD beats RA agrees with whether region-free Global Diversity beats RA in 38,
and both gains are largest on Qwen2.5-VL ($+3.0$ and $+3.2$ pp on average). One comparison of
Global Diversity against RA on held-out data therefore decides the rule for a
new backbone, and RCGD is the safer choice at high resolution, where RA falls
below top-$k$ (Appendix~\ref{app:highres-fixedb}).

\begin{table}[!htbp]
\centering
\scriptsize
\setlength{\tabcolsep}{2.5pt}
\caption{\textbf{Selection rules with identical Ansight scores.} Answer preservation (\%) on MMBench (4,329 questions), POPE (9,000), and GQA (800). Global Diversity is the RCGD greedy rule without regional quotas.}
\label{tab:region-constrained-global-diversity-ablation-appendix}
\begin{tabular}{@{}l*{9}{c}@{}}
\toprule
& \multicolumn{3}{c}{MMBench} & \multicolumn{3}{c}{POPE} & \multicolumn{3}{c}{GQA} \\
\cmidrule(lr){2-4}\cmidrule(lr){5-7}\cmidrule(lr){8-10}
Allocation & 5\% & 11\% & 22\% & 5\% & 11\% & 22\% & 5\% & 11\% & 22\% \\
\midrule
\multicolumn{10}{l}{\textbf{LLaVA}} \\
Global top-$k$ & 80.55 & 86.67 & 89.19 & 89.94 & 93.33 & 94.89 & 74.75 & 79.88 & 82.88 \\
Regional Allocation & 83.90 & 86.88 & 89.56 & 91.56 & 93.72 & 94.87 & 76.50 & 80.12 & 82.75 \\
Global Diversity & 85.03 & 87.99 & 89.72 & 91.62 & 93.77 & 94.33 & 76.00 & 80.62 & 83.25 \\
RCGD & 85.08 & 87.73 & 89.97 & 92.74 & 94.01 & 94.38 & 76.88 & 80.50 & 83.25 \\
\midrule
\multicolumn{10}{l}{\textbf{Qwen3-VL}} \\
Global top-$k$ & 79.26 & 86.72 & 91.25 & 84.71 & 93.87 & 96.99 & 68.12 & 77.88 & 87.12 \\
Regional Allocation & 81.89 & 87.92 & 91.61 & 88.33 & 94.00 & 97.09 & 73.12 & 79.12 & 86.88 \\
Global Diversity & 81.59 & 88.20 & 92.56 & 92.37 & 95.53 & 97.13 & 73.62 & 81.12 & 86.75 \\
RCGD & 81.03 & 88.08 & 91.98 & 91.37 & 95.39 & 97.21 & 73.00 & 80.62 & 87.62 \\
\midrule
\multicolumn{10}{l}{\textbf{Qwen2.5-VL}} \\
Global top-$k$ & 72.14 & 82.47 & 89.26 & 78.26 & 89.28 & 94.17 & 58.38 & 71.75 & 79.75 \\
Regional Allocation & 75.79 & 83.34 & 90.30 & 84.23 & 90.87 & 94.40 & 64.75 & 74.38 & 81.00 \\
Global Diversity & 80.71 & 86.79 & 91.50 & 89.18 & 93.81 & 95.88 & 69.25 & 76.25 & 84.38 \\
RCGD & 81.34 & 87.48 & 91.61 & 87.98 & 92.63 & 95.23 & 69.00 & 77.00 & 83.38 \\
\midrule
\multicolumn{10}{l}{\textbf{LLaVA-NeXT}} \\
Global top-$k$ & 87.62 & 89.74 & 91.91 & 92.22 & 94.27 & 96.00 & 75.50 & 80.25 & 86.63 \\
Regional Allocation & 89.91 & 90.46 & 91.96 & 93.71 & 95.22 & 96.27 & 80.25 & 82.25 & 87.38 \\
Global Diversity & 89.77 & 90.92 & 91.64 & 93.39 & 94.84 & 95.98 & 81.63 & 84.00 & 84.88 \\
RCGD & 89.56 & 90.46 & 92.35 & 93.39 & 95.27 & 95.70 & 81.25 & 84.13 & 87.75 \\
\midrule
\multicolumn{10}{l}{\textbf{LLaVA-OneVision}} \\
Global top-$k$ & 89.51 & 92.47 & 95.06 & 93.43 & 96.04 & 97.34 & 75.75 & 81.63 & 85.75 \\
Regional Allocation & 91.38 & 93.44 & 95.10 & 94.76 & 96.20 & 97.42 & 80.50 & 83.75 & 85.25 \\
Global Diversity & 88.91 & 91.45 & 93.39 & 94.13 & 95.58 & 96.27 & 76.75 & 81.00 & 83.63 \\
RCGD & 90.37 & 92.33 & 94.06 & 94.76 & 95.93 & 96.64 & 79.13 & 81.88 & 85.25 \\
\bottomrule
\end{tabular}
\end{table}

\paragraph{Relevance-weighted versus uniform allocation.}
To separate spatial coverage from relevance weighting, we also tested uniform
allocation, which gives every $4\times4$ cell the same share of the budget and
ranks tokens within each cell by the same Ansight scores. At 5\% retention,
uniform allocation already improves on global top-$k$ for every backbone we
tested. The gain is large on LLaVA-1.5 (80.6 to 83.1\% MMBench preservation)
and Qwen2.5-VL (72.1 to 74.5\% on MMBench and 78.3 to 85.6\% on POPE), and
small on Qwen3-VL (0.6 and 0.8 pp). Weighting cells by relevance helps most
where coverage alone helps least. On Qwen3-VL, RA adds 2.1 pp on MMBench and
2.9 pp on POPE over uniform allocation. On Qwen2.5-VL it adds 1.3 pp on MMBench
but loses 1.3 pp on POPE, and on LLaVA-1.5 the 0.8 pp difference is not
significant. Most of RA's gain on LLaVA-1.5 and Qwen2.5-VL therefore comes from
spreading the budget over the image, while on Qwen3-VL it comes from placing
the budget where relevance is concentrated. POPE asks whether an object is present anywhere in the image, which favors even coverage and may explain why uniform allocation beats RA on Qwen2.5-VL POPE.

\paragraph{Comparison with DivPrune and PosPrune.}
RCGD shares diversity with DivPrune~\citep{divprune} and regional budgets with PosPrune~\citep{posprune}.
To measure what the predicted relevance adds, we replace parts of RCGD with theirs in two comparisons, both at the same token budget.
We report the mean answer preservation over 600 questions from each of the six benchmarks.

DivPrune selects tokens by max-min diversity alone, without the question or any relevance score.
With this rule in place of RCGD, preservation at 5\% retention drops by 1.9 to 8.9 pp across the five backbones, and every 95\% interval excludes zero.

In its vision stage, PosPrune measures importance by [CLS] attention.
With regional budgets computed from this attention in place of the predicted relevance, preservation drops by 1.39 pp [0.39, 2.42] on Qwen3-VL and by 0.86 pp [$-$0.08, 1.83] on LLaVA-1.5, where the difference is not significant.
Qwen3-VL has no [CLS] token, so we use the average attention that each patch receives.

\paragraph{Other selection rules.}
On LLaVA-1.5 GQA at 5\%, a determinantal point process (DPP) allocator that trades relevance against similarity on the same scores improves
preservation by 1.0 pp (interval $[-1.4,3.5]$) at 4.7 times the selection
cost. Reserving 20--30\% of the budget for unconstrained top-$k$ gives no
gain over RA. Neither farthest-point sampling in feature space nor
$k$-means cluster representatives (the token nearest each center) beat RA
significantly. RA lowers the largest number of
tokens in any cell from about 11 to 7 while keeping 87--88\% of top-$k$'s
relevance mass.

\paragraph{Cell size and temperature.}
\label{app:ra-sensitivity}

We sweep cell sizes of $2\times2$, $4\times4$, and $8\times8$ tokens and allocation temperatures $\tau\in\{0.5,1,2\}$ while holding relevance scores fixed (Table~\ref{tab:ra-sensitivity}). None of the 80 alternative configurations significantly outperforms the default for either rule. 
RCGD is also less sensitive to these choices and only 3 configurations significantly reduce its performance, compared with 13 for RA, primarily at $\tau=0.5$, where the budget becomes concentrated in fewer cells. 
This distinction is particularly pronounced on high-resolution Qwen2.5-VL DocVQA with 512 retained tokens. While RA alone can underperform global top-$k$ at 2,048 and 4,104 input tokens, adding global diversity allows RCGD to match or exceed top-$k$ in 26 of 27 configurations. These results highlight the importance of selecting complementary evidence within the allocated regional budgets, particularly under aggressive compression of high-resolution inputs.

\begin{table*}[!htbp]
\centering
\scriptsize
\setlength{\tabcolsep}{2.6pt}
\caption{\textbf{Cell size and temperature on GQA} (800 questions). Entries are answer preservation (\%) with fixed Ansight scores, and the default ($4\times4$, $\tau{=}1$) is shaded. $^{\downarrow}$ marks settings significantly below the default (paired bootstrap, Holm over eight settings). Spread is the range over the nine settings.}
\label{tab:ra-sensitivity}
\begin{tabular}{@{}ll r ccc ccc ccc r@{}}
\toprule
& & & \multicolumn{3}{c}{$2\times2$ cells} & \multicolumn{3}{c}{$4\times4$ cells} & \multicolumn{3}{c}{$8\times8$ cells} & \\
\cmidrule(lr){4-6}\cmidrule(lr){7-9}\cmidrule(lr){10-12}
Backbone & Ret. & Top-$k$ & $\tau{=}0.5$ & $\tau{=}1$ & $\tau{=}2$ & $\tau{=}0.5$ & $\tau{=}1$ & $\tau{=}2$ & $\tau{=}0.5$ & $\tau{=}1$ & $\tau{=}2$ & Spread \\
\midrule
\multicolumn{13}{l}{\textit{Regional allocation}} \\
LLaVA-1.5 & 5\% & 74.75 & 75.38 & 77.00 & 77.12 & 74.88 & \cellcolor{gray!15}76.50 & 75.00 & 76.50 & 75.00 & 75.62 & 2.25 \\
 & 11\% & 79.88 & 79.62 & 79.38 & 79.62 & 79.62 & \cellcolor{gray!15}80.12 & 78.38 & 81.25 & 80.25 & 80.12 & 2.88 \\
Qwen3-VL & 5\% & 68.25 & 68.38$^{\downarrow}$ & 69.25$^{\downarrow}$ & 71.12 & 69.38$^{\downarrow}$ & \cellcolor{gray!15}73.25 & 73.12 & 71.00 & 71.25 & 71.38 & 4.88 \\
 & 11\% & 78.00 & 76.75 & 79.62 & 79.75 & 79.00 & \cellcolor{gray!15}79.25 & 80.12 & 77.75 & 79.00 & 79.62 & 3.38 \\
Qwen2.5-VL & 5\% & 58.38 & 56.25$^{\downarrow}$ & 63.50 & 63.75 & 60.12$^{\downarrow}$ & \cellcolor{gray!15}64.75 & 66.00 & 59.38$^{\downarrow}$ & 61.25 & 60.12$^{\downarrow}$ & 9.75 \\
 & 11\% & 71.75 & 72.50 & 73.75 & 73.88 & 70.62$^{\downarrow}$ & \cellcolor{gray!15}74.38 & 73.88 & 69.00$^{\downarrow}$ & 72.50 & 74.25 & 5.38 \\
LLaVA-NeXT & 5\% & 75.50 & 75.50$^{\downarrow}$ & 77.50 & 79.50 & 76.75$^{\downarrow}$ & \cellcolor{gray!15}80.25 & 80.25 & 77.25 & 78.50 & 77.38 & 4.75 \\
 & 11\% & 80.25 & 81.62 & 82.38 & 84.50 & 81.12 & \cellcolor{gray!15}82.25 & 82.62 & 79.38$^{\downarrow}$ & 80.38 & 81.38 & 5.12 \\
LLaVA-OV & 5\% & 75.75 & 77.50 & 79.62 & 80.38 & 78.38 & \cellcolor{gray!15}80.50 & 79.88 & 76.50$^{\downarrow}$ & 78.50 & 78.25 & 4.00 \\
 & 11\% & 81.62 & 83.62 & 84.12 & 85.12 & 82.25 & \cellcolor{gray!15}83.75 & 82.62 & 82.00 & 82.75 & 82.88 & 3.12 \\
\midrule
\multicolumn{13}{l}{\textit{RCGD}} \\
LLaVA-1.5 & 5\% & 74.75 & 76.88 & 77.38 & 76.38 & 77.88 & \cellcolor{gray!15}76.88 & 78.38 & 78.38 & 77.00 & 75.75 & 2.62 \\
 & 11\% & 79.88 & 79.62 & 81.12 & 80.50 & 80.25 & \cellcolor{gray!15}80.50 & 79.88 & 81.50 & 80.00 & 79.88 & 1.88 \\
Qwen3-VL & 5\% & 68.25 & 69.88 & 70.50 & 70.62 & 70.88 & \cellcolor{gray!15}72.88 & 73.38 & 72.62 & 72.88 & 72.75 & 3.50 \\
 & 11\% & 78.00 & 77.25 & 80.75 & 81.62 & 79.75 & \cellcolor{gray!15}80.50 & 79.50 & 80.12 & 80.62 & 80.88 & 4.38 \\
Qwen2.5-VL & 5\% & 58.38 & 59.38$^{\downarrow}$ & 67.25 & 68.12 & 62.88$^{\downarrow}$ & \cellcolor{gray!15}69.12 & 70.00 & 65.50 & 71.62 & 72.12 & 12.75 \\
 & 11\% & 71.75 & 74.88 & 77.25 & 77.88 & 74.75 & \cellcolor{gray!15}77.00 & 77.75 & 75.25 & 77.75 & 79.25 & 4.50 \\
LLaVA-NeXT & 5\% & 75.50 & 78.25 & 80.75 & 81.00 & 79.75 & \cellcolor{gray!15}81.25 & 79.88 & 79.50 & 81.12 & 80.38 & 3.00 \\
 & 11\% & 80.25 & 82.38 & 84.25 & 84.25 & 83.12 & \cellcolor{gray!15}84.12 & 83.38 & 82.62 & 82.88 & 82.50 & 1.88 \\
LLaVA-OV & 5\% & 75.75 & 78.88 & 79.38 & 79.38 & 78.00 & \cellcolor{gray!15}79.12 & 77.00 & 77.88 & 76.38$^{\downarrow}$ & 76.50 & 3.00 \\
 & 11\% & 81.62 & 82.00 & 81.75 & 83.25 & 81.38 & \cellcolor{gray!15}81.88 & 82.38 & 81.00 & 82.12 & 82.12 & 2.25 \\
\bottomrule
\end{tabular}
\end{table*}

\FloatBarrier

\section{Broader Applications}

\subsection{Multi-Turn Dialog}
\label{app:dialog-results}
\label{app:dialog-history}

\paragraph{Dialog selector.}
The dialog selector splits relevance into an image score $b_i$ that is shared
across turns and corrections for the current question and the dialog history.
Each visual token and its position encoding are projected to 128 dimensions,
and an MLP maps them to $b_i$. The current question and the history are
mean-pooled from frozen input embeddings and projected to $\tilde q_t$ and
$\tilde h_t$. Two residual MLPs score
$[\tilde v_i,\tilde q_t,\tilde v_i\odot\tilde q_t]$ and
$[\tilde v_i,\tilde h_t,\tilde v_i\odot\tilde h_t]$ to give corrections
$d_i^{(t)}$ and $e_i^{(t)}$, each centered over tokens. All MLPs have hidden
widths $[128,64]$.

For a dialog of $M$ turns with attribution targets $a^{(t)}$, let
$\bar a=M^{-1}\sum_t a^{(t)}$, let $\mathcal D(s,a)$ be
Eq.~\ref{eq:distill-loss} with $\lambda=0.25$, and let $s^{(t)}=b+d^{(t)}$.
With $H$ the Smooth-L1 loss, $z_D$ per-example standardization,
$\hat a^{(t)}=z_D(\log(1+a^{(t)}))$, and
$\hat a_{\mathrm{img}}=z_D(\log(1+\bar a))$, we minimize
\begin{align*}
\mathcal L_{\mathrm{dialog}}
={}&\mathcal D(b,\bar a)
+\frac{1}{M}\sum_t\mathcal D(s^{(t)},a^{(t)})
+\frac{0.5}{M}\sum_t H\!\left(z_D(d^{(t)}),\hat a^{(t)}-\hat a_{\mathrm{img}}\right)\\
&+\frac{0.25}{M-1}\sum_{t=1}^{M-1}
H\!\left(z_D(s^{(t+1)})-z_D(s^{(t)}),\hat a^{(t+1)}-\hat a^{(t)}\right)\\
&+\frac{0.25}{M}\sum_t\mathcal D(s^{(t)}+e^{(t)},a^{(t)})
+\frac{0.01}{MN}\sum_{t,i}(e_i^{(t)})^2 .
\end{align*}
The image-only, current-question, and history-conditioned variants use $b$,
$b+d^{(t)}$, and $b+d^{(t)}+e^{(t)}$ from the same model. A shared core of
$\operatorname{round}(\rho k)$ tokens is chosen once per image by $b_i$, and
each turn fills the remaining budget by $s^{(t)}$ from outside the core.

\paragraph{Setup and results.}
We use 200 held-out Visual Dialog dialogs (2,000 turns) on LLaVA-1.5, with a
400-dialog training split that shares no images with them. The language model
always sees the same caption and reference-answer history, and only the
visual-token selection changes (Table~\ref{tab:dialog}). Adding history to
the selector gives no benefit beyond the current question. The 25\% core
passes a one-point non-inferiority test at every budget, while a 50\% core
fails at 5\% (lower bound $-1.1$ pp).

\begin{table}[!htbp]
\centering
\small
\setlength{\tabcolsep}{3pt}
\caption{\textbf{Multi-turn dialog on LLaVA-1.5.} Answer preservation (\%) on 200 held-out Visual Dialog dialogs of ten turns. Core percentages refer to the retained budget.}
\label{tab:dialog}
\begin{tabular}{lccc}
\toprule
Selection & 5\% & 11\% & 22\% \\
\midrule
Random & 77.90 & 82.55 & 87.15 \\
Image-only & 79.75 & 84.35 & 87.65 \\
Current question & 86.50 & 88.60 & 91.00 \\
Current question + history & 86.90 & 88.40 & 91.20 \\
25\% shared image core & 86.80 & 89.10 & 91.05 \\
\bottomrule
\end{tabular}
\end{table}

Without the image, the full model still gives its original answer on 1,411 of
the 2,000 turns. On the remaining 589, question-conditioned selection beats
image-only selection by 20.6, 11.6, and 9.8 pp at 5\%, 11\%, and 22\%, and the
25\% core stays on par with full question conditioning. Maps for different
questions about the same image are only moderately correlated (mean Spearman
0.55), and using another question's map for the same image costs 13.8, 10.4,
and 6.2 pp. Shared image structure therefore does not make token subsets
interchangeable between questions. With the dialog history re-prefilled each
turn, question-conditioned selection speeds up each turn by
$1.23$--$1.26\times$.

\subsection{Long Video}
\label{app:video-results}

We use the long-duration Video-MME subset (30--60 minute videos, no
subtitles), with 300 videos and 900 questions, and apply the Qwen3-VL
selector without retraining. Each video is encoded once per frame count, and
all methods for a question are decoded in one process against the same
full-token reference. Uniform temporal selection spreads the budget evenly
over frames. DivPrune, CDPruner, FastV, and ZOO-Prune are ports to the
Qwen3-VL video interface. Two reduced-input settings give the unpruned model a
comparable budget directly, either with fewer frames (4--18) or with all 128
frames at lower resolution. All video selections use global top-$k$, since
dense RCGD would need a distance matrix over more than 40,000 tokens
(Table~\ref{tab:region-constrained-global-diversity-scaling}).

Conditioning on the current question makes no detectable difference. It is
0.1 pp above a fixed query and 0.8 pp above a different question about the
same video, with both intervals containing zero. Even with a fixed query, Ansight preserves 81.67\% of answers, against 75.78\%
for uniform temporal selection and at most 78.89\% for the ported baselines, so
the gain comes from the learned answer-sensitive relevance.
Across a video's three
questions, the selected sets overlap with a median Jaccard index of 0.48, but
their distribution over frames barely changes (median histogram overlap
0.90). Selection changes which patches are kept within frames rather than
which frames are kept. The 2.9 pp gain over DivPrune is not significant, and
the gains over the reduced-input settings and the other ports are, after Holm
correction (Table~\ref{tab:video-quality}).

\begin{table}[!htbp]
\centering
\small
\setlength{\tabcolsep}{4pt}
\caption{\textbf{Long-video quality on Video-MME} (Qwen3-VL-2B, 128 frames, 900 questions). Entries are accuracy / preservation (\%) at absolute token budgets; the full model uses 42,565 tokens on average and reaches 51.22\% accuracy. The mean-of-three-questions row assumes all questions are known in advance. Reduced-input settings shrink the input instead of pruning it and are run only near 2,048 tokens. Bold marks the best value in each column.}
\label{tab:video-quality}
\begin{tabular}{lcc}
\toprule
Selection & 2,048 tokens & 1,024 tokens \\
\midrule
Ansight (current question) & \textbf{48.78} / 81.78 & 47.44 / 77.22 \\
Ansight (fixed query, question-independent) & 47.89 / 81.67 & 47.67 / 77.33 \\
Ansight (different question, control) & 48.67 / 81.00 & 46.83 / 77.89 \\
Ansight (mean of three questions, oracle) & 48.56 / \textbf{82.00} & \textbf{48.11} / \textbf{79.00} \\
\midrule
Uniform temporal & 45.33 / 75.78 & 44.11 / 71.78 \\
DivPrune & 45.78 / 78.89 & 45.56 / 74.67 \\
CDPruner & 44.22 / 75.11 & 45.22 / 72.67 \\
FastV & 46.00 / 72.56 & 40.89 / 65.56 \\
ZOO-Prune & 44.44 / 74.56 & 42.89 / 72.11 \\
\midrule
Full model, fewer frames & 40.44 / 63.00 & -- \\
Full model, lower resolution & 45.89 / 75.44 & -- \\
\bottomrule
\end{tabular}
\end{table}

For cost (Table~\ref{tab:video-session}), both methods reuse one decoded and
encoded video and hold the same cached features, and each measurement runs
from the tokenized question to the first answer token. Peak memory above the
cached state falls from 7.88 to 1.09\,GB at 128 frames. Scoring all cached
tokens in one batch instead of 64-token chunks cuts per-question time to 49,
66, and 103\,ms at 64, 128, and 256 frames, at the cost of more peak memory.

\begin{table}[!htbp]
\centering
\small
\setlength{\tabcolsep}{4pt}
\caption{\textbf{Per-question cost on long video} (64 videos, 192 questions). Both methods start from the same encoded video and cached features. Values are medians over questions, and speedups are paired per-question ratios (128-frame interval $[4.27,4.36]$). Bold marks the lower value.}
\label{tab:video-session}
\begin{tabular}{llccc}
\toprule
Frames & Method & Visual tokens & Latency (ms) & KV cache (GB) \\
\midrule
64 & Full & 23,040 & 335.4 & 2.51 \\
 & Compact (Ansight) & 2,048 & \textbf{114.0} ($2.89\times\downarrow$) & \textbf{0.26} ($9.5\times\downarrow$) \\
128 & Full & 46,080 & 864.1 & 5.00 \\
 & Compact (Ansight) & 2,048 & \textbf{196.2} ($4.34\times$) & \textbf{0.30} ($16.6\times\downarrow$) \\
256 & Full & 92,160 & 2{,}633.7 & 10.00 \\
 & Compact (Ansight) & 2,048 & \textbf{361.3} ($7.19\times$) & \textbf{0.37} ($26.8\times\downarrow$) \\
\bottomrule
\end{tabular}
\end{table}

\subsection{High-Resolution Documents}
\label{app:highres-fixedb}
\label{app:highres-baselines}

We take native-resolution DocVQA validation images that support 1,024,
2,048, and 4,104 visual tokens on Qwen2.5-VL without upsampling, and keep 512
tokens at every size. Table~\ref{tab:highres-region-constrained-global-diversity}
times the full model, RA, and RCGD on the first 128 images. Prefill speeds up
by $1.45\times$, $2.62\times$, and $5.18\times$, and cached-vision latency by
$1.30\times$ to $4.22\times$ for RA. From the raw image the speedups are
$1.03$--$1.20\times$, because the fixed shared vision encoder grows with resolution. RCGD costs 5--8\,ms more than RA but recovers much of the lost
preservation.

\begin{table*}[!htbp]
\centering
\scriptsize
\setlength{\tabcolsep}{4pt}
\caption{\textbf{Timing at high resolution} (Qwen2.5-VL, 128 DocVQA images, 512 tokens kept). Prefill is language-model time, cached is time to the first token from cached vision features (speedup in parentheses), and raw is end-to-end time from the image, all in ms. Allocator is the RA or RCGD selection time, KV is in MiB, and ANLS (average normalized Levenshtein similarity) measures agreement with the GT answer. The $B{=}1024$ rows are untimed quality references.}
\label{tab:highres-region-constrained-global-diversity}
\begin{tabular}{rlrrrrrrr}
\toprule
Full tokens & Selection & Prefill & Cached & Raw & Allocator & KV & ANLS & Preservation \\
\midrule
1,024 & Full & 31.92 & 33.07 & 171.04 & -- & 58.1 & 0.957 & 1.000 \\
 & RA & 21.97 & 25.35 ($1.30\times$) & 163.56 & 0.37 & 30.1 & 0.840 & 0.789 \\
 & RCGD & 21.96 & 30.18 ($1.10\times$) & 167.73 & 5.20 & 30.1 & 0.897 & 0.859 \\
 & RA, $B{=}1024$ & -- & -- & -- & -- & -- & 0.957 & 1.000 \\
\midrule
2,048 & Full & 58.75 & 59.88 & 288.55 & -- & 114.1 & 0.943 & 1.000 \\
 & RA & 22.29 & 26.45 ($2.27\times$) & 256.71 & 0.52 & 30.1 & 0.760 & 0.633 \\
 & RCGD & 22.27 & 32.05 ($1.87\times$) & 261.95 & 5.87 & 30.1 & 0.844 & 0.773 \\
 & RA, $B{=}1024$ & -- & -- & -- & -- & -- & 0.898 & 0.867 \\
\midrule
4,104 & Full & 117.86 & 118.76 & 529.58 & -- & 226.5 & 0.946 & 1.000 \\
 & RA & 22.67 & 28.07 ($4.22\times$) & 441.07 & 0.97 & 30.1 & 0.717 & 0.586 \\
 & RCGD & 22.68 & 36.49 ($3.25\times$) & 449.34 & 8.73 & 30.1 & 0.785 & 0.680 \\
 & RA, $B{=}1024$ & -- & -- & -- & -- & -- & 0.826 & 0.750 \\
\bottomrule
\end{tabular}
\end{table*}

Table~\ref{tab:highres-baselines-cohorts} adds the pre-LM baselines on 384
images, all decoded in one process with the full-context reference. RCGD
preserves significantly more answers than RA, CDPruner, ZOO-Prune, and random
selection at every resolution. It is also ahead of DivPrune at every resolution, by 2.1--4.4 pp.

\begin{table}[!htbp]
\centering
\scriptsize
\setlength{\tabcolsep}{3pt}
\caption{\textbf{Pre-LM baselines at high resolution} (Qwen2.5-VL, 384 DocVQA images, 512 tokens kept). Entries are preservation (\%) and ANLS ($\times100$). All methods are decoded in one process with the full-context reference. Bold marks the best pruned value in each column.}
\label{tab:highres-baselines-cohorts}
\begin{tabular}{l@{\hspace{6pt}}cc@{\hspace{8pt}}cc@{\hspace{8pt}}cc}
\toprule
& \multicolumn{2}{c}{\textbf{1,024 full tokens}} & \multicolumn{2}{c}{\textbf{2,048 full tokens}} & \multicolumn{2}{c}{\textbf{4,104 full tokens}} \\
\cmidrule(lr){2-3}\cmidrule(lr){4-5}\cmidrule(lr){6-7}
Selection & Pres. & ANLS & Pres. & ANLS & Pres. & ANLS \\
\midrule
\rowcolor{tablereference}
Full context & 100.0 & 94.4 & 100.0 & 95.0 & 100.0 & 95.4 \\
Random & 66.9 & 81.1 & 49.0 & 68.0 & 40.6 & 59.4 \\
DivPrune & 85.4 & \textbf{91.2} & 76.0 & 85.3 & 65.1 & 79.7 \\
CDPruner & 62.5 & 75.7 & 47.1 & 64.4 & 34.1 & 52.5 \\
ZOO-Prune & 71.4 & 83.3 & 55.5 & 71.8 & 31.8 & 50.1 \\
\rowcolor{tableours}
Ansight + RA & 79.9 & 86.0 & 63.8 & 75.4 & 55.7 & 70.9 \\
\rowcolor{tableours}
Ansight + RCGD & \textbf{87.8} & 90.6 & \textbf{78.1} & \textbf{85.4} & \textbf{69.5} & \textbf{81.8} \\
\bottomrule
\end{tabular}
\end{table}

\FloatBarrier

\section{Limitations and Future Work}
\label{app:limitations}

Ansight already outperforms prior pruning methods at matched budgets, and
several directions could extend its gains. It scores tokens after the vision
encoder, so the encoder still processes every patch. At 4,104 visual tokens
this limits the raw-image speedup to $1.20\times$, against $4.22\times$ from
cached features (Appendix~\ref{app:highres-fixedb}). Predicting relevance
inside or before the encoder would remove much of this cost. Integration with
serving systems, such as fused selection kernels and batched prefill, could
also turn more of the saved computation into lower latency on short visual
sequences. Finally, adaptive budgets and a single selector shared across
backbones are natural next steps.

\end{document}

%% file: math_commands.tex
\usepackage{amsmath,amsfonts,bm}

\def\eqref#1{equation~\ref{#1}}
\def\1{\bm{1}}

\DeclareMathAlphabet{\mathsfit}{\encodingdefault}{\sfdefault}{m}{sl}
\SetMathAlphabet{\mathsfit}{bold}{\encodingdefault}{\sfdefault}{bx}{n}